\pdfoutput=1   % arXiv compiles with pdfLaTeX only if this is in the first 5 lines
\documentclass[10pt]{article}
\usepackage[preprint]{tmlr}
\usepackage[utf8]{inputenc}
\usepackage{amsmath,amssymb}
\usepackage{bm}
\usepackage{graphicx}
\usepackage{hyperref}
\usepackage{url}

\makeatletter
\providecommand*{\V}[1]{\@ifundefined{pcv@#1}{\PackageError{numbers}{Undefined value `#1'}{paper/numbers_spec.tsv has no such key: add it and run paper/make_numbers.R}\textbf{??}}{\@nameuse{pcv@#1}}}

\@namedef{pcv@n.texts}{1847}% M1,M2,M4
\@namedef{pcv@n.sagawa}{1000}% M1
\@namedef{pcv@n.ours}{688}% M1
\@namedef{pcv@n.chatgpt}{159}% M1
\@namedef{pcv@n.causal}{917}% M1
\@namedef{pcv@n.noncausal}{930}% M1
\@namedef{pcv@n.sagawa.per}{100}% M1
\@namedef{pcv@n.ours.causal}{338}% M1
\@namedef{pcv@n.ours.noncausal}{350}% M1
\@namedef{pcv@n.ours.claude}{346}% M1
\@namedef{pcv@n.ours.gemini}{342}% M1
\@namedef{pcv@n.chatgpt.causal}{79}% M1
\@namedef{pcv@n.chatgpt.noncausal}{80}% M1
\@namedef{pcv@ar.n.models}{5}% M2
\@namedef{pcv@blk.n.models}{3}% M4
\@namedef{pcv@set.n.texts}{847}% M5,C7
\@namedef{pcv@set.n.models}{5}% M5,C7
\@namedef{pcv@set.n.2B.qwen}{1847}% M5
\@namedef{pcv@spca.pc1.pct.min}{51}% C9a
\@namedef{pcv@spca.pc1.pct.max}{63}% C9a
\@namedef{pcv@spca.pc1.const.LLaDA}{0.9999}% C9a
\@namedef{pcv@spca.pc1.const.iLLaDA}{0.9997}% C9a
\@namedef{pcv@spca.pc1.const.bert}{0.9996}% C9a
\@namedef{pcv@spca.pc4.cor.max}{0.008}% C9a
\@namedef{pcv@spca.best.cor.min}{0.70}% C9a
\@namedef{pcv@spca.best.cor.max}{0.98}% C9a
\@namedef{pcv@spca.best.pct.max}{1.4}% C9a
\@namedef{pcv@spca.best.auc.min}{0.499}% C9a
\@namedef{pcv@spca.best.auc.max}{0.526}% C9a
\@namedef{pcv@id.dim}{12}% C1
\@namedef{pcv@id.algebra.dev}{0}% C1
\@namedef{pcv@id.n.texts}{1847}% C1,C2
\@namedef{pcv@id.recon.max}{\ensuremath{1\times10^{-15}}}% C1
\@namedef{pcv@id.inner.max}{\ensuremath{2\times10^{-18}}}% C1
\@namedef{pcv@id.rank}{24}% C2
\@namedef{pcv@id.kernel.dev}{0}% C2
\@namedef{pcv@id.ma.max}{\ensuremath{4\times10^{-16}}}% C2
\@namedef{pcv@id.sa.max}{0}% C2
\@namedef{pcv@id.kappa.lim}{\ensuremath{1\times10^{-12}}}% C17
\@namedef{pcv@id.shuffle.mixed}{23}% D3
\@namedef{pcv@id.delta.pca.max}{\ensuremath{5\times10^{-11}}}% C2
\@namedef{pcv@pc4.cor.min}{0.82}% C5
\@namedef{pcv@pc4.cor.max}{0.99}% C5
\@namedef{pcv@pc4.cor.bert}{0.02}% C5
\@namedef{pcv@pc4.cor.2B.min}{0.24}% C5
\@namedef{pcv@pc4.cor.2B.max}{0.60}% C5
\@namedef{pcv@pc4.best.2B}{5}% C5
\@namedef{pcv@pc4.best.2B.cor.min}{0.75}% C5
\@namedef{pcv@pc4.best.2B.cor.max}{0.92}% C5
\@namedef{pcv@pc4.best.bert}{7}% C5
\@namedef{pcv@pc4.best.bert.cor}{0.90}% C5
\@namedef{pcv@cyc.auc.gpt2}{0.609}% C6
\@namedef{pcv@cyc.lo.gpt2}{0.584}% C6
\@namedef{pcv@cyc.hi.gpt2}{0.636}% C6
\@namedef{pcv@cyc.auc.gpt2-medium}{0.677}% C6
\@namedef{pcv@cyc.lo.gpt2-medium}{0.652}% C6
\@namedef{pcv@cyc.hi.gpt2-medium}{0.702}% C6
\@namedef{pcv@cyc.auc.gpt2-large}{0.686}% C6
\@namedef{pcv@cyc.lo.gpt2-large}{0.662}% C6
\@namedef{pcv@cyc.hi.gpt2-large}{0.711}% C6
\@namedef{pcv@cyc.auc.gpt2-xl}{0.685}% C6
\@namedef{pcv@cyc.lo.gpt2-xl}{0.661}% C6
\@namedef{pcv@cyc.hi.gpt2-xl}{0.709}% C6
\@namedef{pcv@cyc.auc.Qwen3-4B}{0.736}% C6
\@namedef{pcv@cyc.lo.Qwen3-4B}{0.714}% C6
\@namedef{pcv@cyc.hi.Qwen3-4B}{0.758}% C6
\@namedef{pcv@cyc.auc.LLaDA}{0.734}% C6
\@namedef{pcv@cyc.lo.LLaDA}{0.710}% C6
\@namedef{pcv@cyc.hi.LLaDA}{0.757}% C6
\@namedef{pcv@cyc.auc.iLLaDA}{0.736}% C6
\@namedef{pcv@cyc.lo.iLLaDA}{0.712}% C6
\@namedef{pcv@cyc.hi.iLLaDA}{0.759}% C6
\@namedef{pcv@cyc.auc.bert}{0.535}% C6
\@namedef{pcv@cyc.lo.bert}{0.510}% C6
\@namedef{pcv@cyc.hi.bert}{0.561}% C6
\@namedef{pcv@cyc.lo.min}{0.510}% C6
\@namedef{pcv@cyc.auc.ar.min}{0.609}% C6
\@namedef{pcv@cyc.auc.ar.max}{0.736}% C6
\@namedef{pcv@set.spread.max}{0.040}% C7
\@namedef{pcv@set.spread.over.halfwidth}{0.69}% C7
\@namedef{pcv@set.mid.2A.min}{+0.31}% C7
\@namedef{pcv@set.mid.2A.max}{+0.40}% C7
\@namedef{pcv@set.mid.1.min}{\ensuremath{-}0.06}% C7
\@namedef{pcv@set.mid.1.max}{+0.10}% C7
\@namedef{pcv@iso.211.cv.Qwen3-4B}{0.746}% C8
\@namedef{pcv@iso.31.cv.Qwen3-4B}{0.599}% C8
\@namedef{pcv@iso.full.cv.Qwen3-4B}{0.758}% C8
\@namedef{pcv@iso.sigma.dshare.4.31.min}{0.95}% C8
\@namedef{pcv@iso.delta.n}{8}% C8
\@namedef{pcv@iso.delta.211gt31.n}{7}% C8
\@namedef{pcv@iso.delta.var31.min}{0.85}% C8
\@namedef{pcv@iso.delta.var31.max}{0.93}% C8
\@namedef{pcv@iso.delta.d31.min}{0.52}% C8
\@namedef{pcv@iso.delta.d31.max}{0.98}% C8
\@namedef{pcv@iso.sigma.best.n}{3}% C8
\@namedef{pcv@iso.sigma.211.cv.illada}{0.568}% C8
\@namedef{pcv@iso.sigma.31.cv.illada}{0.571}% C8
\@namedef{pcv@iso.sigma.cv.4.31.max}{0.657}% C8
\@namedef{pcv@iso.t3.gpt2.var31}{0.90}% C8
\@namedef{pcv@iso.t3.gpt2.d31}{0.83}% C8
\@namedef{pcv@iso.t3.gpt2.D31}{0.34}% C8
\@namedef{pcv@iso.t3.gpt2.D211}{0.41}% C8
\@namedef{pcv@iso.t3.gpt2.cv31}{0.585}% C8
\@namedef{pcv@iso.t3.gpt2.cv211}{0.602}% C8
\@namedef{pcv@iso.t3.gpt2.cvfull}{0.626}% C8
\@namedef{pcv@iso.t3.gpt2-medium.var31}{0.89}% C8
\@namedef{pcv@iso.t3.gpt2-medium.d31}{0.77}% C8
\@namedef{pcv@iso.t3.gpt2-medium.D31}{0.48}% C8
\@namedef{pcv@iso.t3.gpt2-medium.D211}{0.66}% C8
\@namedef{pcv@iso.t3.gpt2-medium.cv31}{0.622}% C8
\@namedef{pcv@iso.t3.gpt2-medium.cv211}{0.674}% C8
\@namedef{pcv@iso.t3.gpt2-medium.cvfull}{0.701}% C8
\@namedef{pcv@iso.t3.gpt2-large.var31}{0.89}% C8
\@namedef{pcv@iso.t3.gpt2-large.d31}{0.81}% C8
\@namedef{pcv@iso.t3.gpt2-large.D31}{0.49}% C8
\@namedef{pcv@iso.t3.gpt2-large.D211}{0.67}% C8
\@namedef{pcv@iso.t3.gpt2-large.cv31}{0.629}% C8
\@namedef{pcv@iso.t3.gpt2-large.cv211}{0.684}% C8
\@namedef{pcv@iso.t3.gpt2-large.cvfull}{0.705}% C8
\@namedef{pcv@iso.t3.gpt2-xl.var31}{0.89}% C8
\@namedef{pcv@iso.t3.gpt2-xl.d31}{0.71}% C8
\@namedef{pcv@iso.t3.gpt2-xl.D31}{0.42}% C8
\@namedef{pcv@iso.t3.gpt2-xl.D211}{0.71}% C8
\@namedef{pcv@iso.t3.gpt2-xl.cv31}{0.615}% C8
\@namedef{pcv@iso.t3.gpt2-xl.cv211}{0.688}% C8
\@namedef{pcv@iso.t3.gpt2-xl.cvfull}{0.706}% C8
\@namedef{pcv@iso.t3.Qwen3-4B.var31}{0.90}% C8
\@namedef{pcv@iso.t3.Qwen3-4B.d31}{0.54}% C8
\@namedef{pcv@iso.t3.Qwen3-4B.D31}{0.39}% C8
\@namedef{pcv@iso.t3.Qwen3-4B.D211}{0.95}% C8
\@namedef{pcv@iso.t3.Qwen3-4B.cv31}{0.599}% C8
\@namedef{pcv@iso.t3.Qwen3-4B.cv211}{0.746}% C8
\@namedef{pcv@iso.t3.Qwen3-4B.cvfull}{0.758}% C8
\@namedef{pcv@iso.t3.LLaDA.var31}{0.85}% C8
\@namedef{pcv@iso.t3.LLaDA.d31}{0.65}% C8
\@namedef{pcv@iso.t3.LLaDA.D31}{0.56}% C8
\@namedef{pcv@iso.t3.LLaDA.D211}{0.90}% C8
\@namedef{pcv@iso.t3.LLaDA.cv31}{0.648}% C8
\@namedef{pcv@iso.t3.LLaDA.cv211}{0.735}% C8
\@namedef{pcv@iso.t3.LLaDA.cvfull}{0.762}% C8
\@namedef{pcv@iso.t3.iLLaDA.var31}{0.86}% C8
\@namedef{pcv@iso.t3.iLLaDA.d31}{0.52}% C8
\@namedef{pcv@iso.t3.iLLaDA.D31}{0.43}% C8
\@namedef{pcv@iso.t3.iLLaDA.D211}{0.92}% C8
\@namedef{pcv@iso.t3.iLLaDA.cv31}{0.611}% C8
\@namedef{pcv@iso.t3.iLLaDA.cv211}{0.742}% C8
\@namedef{pcv@iso.t3.iLLaDA.cvfull}{0.756}% C8
\@namedef{pcv@iso.t3.bert.var31}{0.93}% C8
\@namedef{pcv@iso.t3.bert.d31}{0.98}% C8
\@namedef{pcv@iso.t3.bert.D31}{0.26}% C8
\@namedef{pcv@iso.t3.bert.D211}{0.15}% C8
\@namedef{pcv@iso.t3.bert.cv31}{0.563}% C8
\@namedef{pcv@iso.t3.bert.cv211}{0.525}% C8
\@namedef{pcv@iso.t3.bert.cvfull}{0.566}% C8
\@namedef{pcv@iso.t4.LLaDA.4.d}{0.30}% C8
\@namedef{pcv@iso.t4.LLaDA.4.cv}{0.506}% C8
\@namedef{pcv@iso.t4.LLaDA.31.d}{0.65}% C8
\@namedef{pcv@iso.t4.LLaDA.31.cv}{0.582}% C8
\@namedef{pcv@iso.t4.LLaDA.22.d}{0.01}% C8
\@namedef{pcv@iso.t4.LLaDA.22.cv}{0.524}% C8
\@namedef{pcv@iso.t4.LLaDA.211.d}{0.04}% C8
\@namedef{pcv@iso.t4.LLaDA.211.cv}{0.535}% C8
\@namedef{pcv@iso.t4.LLaDA.1111.d}{0.00}% C8
\@namedef{pcv@iso.t4.LLaDA.1111.cv}{0.471}% C8
\@namedef{pcv@iso.t4.LLaDA.full}{0.593}% C8
\@namedef{pcv@iso.t4.iLLaDA.4.d}{0.80}% C8
\@namedef{pcv@iso.t4.iLLaDA.4.cv}{0.549}% C8
\@namedef{pcv@iso.t4.iLLaDA.31.d}{0.18}% C8
\@namedef{pcv@iso.t4.iLLaDA.31.cv}{0.571}% C8
\@namedef{pcv@iso.t4.iLLaDA.22.d}{0.00}% C8
\@namedef{pcv@iso.t4.iLLaDA.22.cv}{0.531}% C8
\@namedef{pcv@iso.t4.iLLaDA.211.d}{0.02}% C8
\@namedef{pcv@iso.t4.iLLaDA.211.cv}{0.568}% C8
\@namedef{pcv@iso.t4.iLLaDA.1111.d}{0.00}% C8
\@namedef{pcv@iso.t4.iLLaDA.1111.cv}{0.470}% C8
\@namedef{pcv@iso.t4.iLLaDA.full}{0.613}% C8
\@namedef{pcv@iso.t4.bert.4.d}{0.97}% C8
\@namedef{pcv@iso.t4.bert.4.cv}{0.657}% C8
\@namedef{pcv@iso.t4.bert.31.d}{0.03}% C8
\@namedef{pcv@iso.t4.bert.31.cv}{0.595}% C8
\@namedef{pcv@iso.t4.bert.22.d}{0.00}% C8
\@namedef{pcv@iso.t4.bert.22.cv}{0.518}% C8
\@namedef{pcv@iso.t4.bert.211.d}{0.00}% C8
\@namedef{pcv@iso.t4.bert.211.cv}{0.529}% C8
\@namedef{pcv@iso.t4.bert.1111.d}{0.00}% C8
\@namedef{pcv@iso.t4.bert.1111.cv}{0.490}% C8
\@namedef{pcv@iso.t4.bert.full}{0.676}% C8
\@namedef{pcv@cbd.auc.llada.l2r}{0.734}% C9
\@namedef{pcv@cbd.auc.llada.r2l}{0.697}% C9
\@namedef{pcv@cbd.auc.llada.sigma}{0.519}% C9
\@namedef{pcv@cbd.auc.llada.mean}{0.774}% C9,C10
\@namedef{pcv@cbd.auc.illada.l2r}{0.736}% C9
\@namedef{pcv@cbd.auc.illada.r2l}{0.724}% C9
\@namedef{pcv@cbd.auc.illada.sigma}{0.501}% C9
\@namedef{pcv@cbd.auc.illada.mean}{0.798}% C9,C10
\@namedef{pcv@cbd.meancausal.llada.l2r}{+0.181}% C9
\@namedef{pcv@cbd.meancausal.llada.r2l}{+0.182}% C9
\@namedef{pcv@mvl.diff.llada}{+0.040}% C10
\@namedef{pcv@mvl.ci_lo.llada}{0.021}% C10
\@namedef{pcv@mvl.ci_hi.llada}{0.059}% C10
\@namedef{pcv@mvl.diff.illada}{+0.062}% C10
\@namedef{pcv@mvl.ci_lo.illada}{0.043}% C10
\@namedef{pcv@mvl.ci_hi.illada}{0.080}% C10
\@namedef{pcv@mvl.ci_lo.sets.min}{0.002}% C10
\@namedef{pcv@ho.t.level.s2o.llada.auc}{0.475}% C11
\@namedef{pcv@ho.t.level.s2o.llada.p}{0.873}% C11
\@namedef{pcv@ho.t.level.s2o.illada.auc}{0.575}% C11
\@namedef{pcv@ho.t.level.s2o.illada.p}{\ensuremath{3\times10^{-4}}}% C11
\@namedef{pcv@ho.t.level.s2o.bert.auc}{0.577}% C11
\@namedef{pcv@ho.t.level.s2o.bert.p}{\ensuremath{3\times10^{-4}}}% C11
\@namedef{pcv@ho.t.level.o2s.llada.auc}{0.458}% C11
\@namedef{pcv@ho.t.level.o2s.llada.p}{0.989}% C11
\@namedef{pcv@ho.t.level.o2s.illada.auc}{0.523}% C11
\@namedef{pcv@ho.t.level.o2s.illada.p}{0.108}% C11
\@namedef{pcv@ho.t.level.o2s.bert.auc}{0.752}% C11
\@namedef{pcv@ho.t.level.o2s.bert.p}{\ensuremath{1\times10^{-43}}}% C11
\@namedef{pcv@ho.t.level.s2c.llada.auc}{0.521}% C11
\@namedef{pcv@ho.t.level.s2c.llada.p}{0.322}% C11
\@namedef{pcv@ho.t.level.s2c.illada.auc}{0.609}% C11
\@namedef{pcv@ho.t.level.s2c.illada.p}{0.009}% C11
\@namedef{pcv@ho.t.level.s2c.bert.auc}{0.344}% C11
\@namedef{pcv@ho.t.level.s2c.bert.p}{1.000}% C11
\@namedef{pcv@ho.t.level.o2c.llada.auc}{0.479}% C11
\@namedef{pcv@ho.t.level.o2c.llada.p}{0.680}% C11
\@namedef{pcv@ho.t.level.o2c.illada.auc}{0.609}% C11
\@namedef{pcv@ho.t.level.o2c.illada.p}{0.009}% C11
\@namedef{pcv@ho.t.level.o2c.bert.auc}{0.344}% C11
\@namedef{pcv@ho.t.level.o2c.bert.p}{1.000}% C11
\@namedef{pcv@ho.t.11.s2o.llada.auc}{0.573}% C11
\@namedef{pcv@ho.t.11.s2o.llada.p}{\ensuremath{4\times10^{-4}}}% C11
\@namedef{pcv@ho.t.11.s2o.illada.auc}{0.582}% C11
\@namedef{pcv@ho.t.11.s2o.illada.p}{\ensuremath{9\times10^{-5}}}% C11
\@namedef{pcv@ho.t.11.s2o.bert.auc}{0.556}% C11
\@namedef{pcv@ho.t.11.s2o.bert.p}{0.006}% C11
\@namedef{pcv@ho.t.11.o2s.llada.auc}{0.564}% C11
\@namedef{pcv@ho.t.11.o2s.llada.p}{\ensuremath{3\times10^{-4}}}% C11
\@namedef{pcv@ho.t.11.o2s.illada.auc}{0.581}% C11
\@namedef{pcv@ho.t.11.o2s.illada.p}{\ensuremath{5\times10^{-6}}}% C11
\@namedef{pcv@ho.t.11.o2s.bert.auc}{0.541}% C11
\@namedef{pcv@ho.t.11.o2s.bert.p}{0.013}% C11
\@namedef{pcv@ho.t.11.s2c.llada.auc}{0.564}% C11
\@namedef{pcv@ho.t.11.s2c.llada.p}{0.083}% C11
\@namedef{pcv@ho.t.11.s2c.illada.auc}{0.640}% C11
\@namedef{pcv@ho.t.11.s2c.illada.p}{0.001}% C11
\@namedef{pcv@ho.t.11.s2c.bert.auc}{0.553}% C11
\@namedef{pcv@ho.t.11.s2c.bert.p}{0.122}% C11
\@namedef{pcv@ho.t.11.o2c.llada.auc}{0.552}% C11
\@namedef{pcv@ho.t.11.o2c.llada.p}{0.127}% C11
\@namedef{pcv@ho.t.11.o2c.illada.auc}{0.573}% C11
\@namedef{pcv@ho.t.11.o2c.illada.p}{0.056}% C11
\@namedef{pcv@ho.t.11.o2c.bert.auc}{0.680}% C11
\@namedef{pcv@ho.t.11.o2c.bert.p}{\ensuremath{4\times10^{-5}}}% C11
\@namedef{pcv@ho.t.anti.s2o.llada.auc}{0.534}% C11
\@namedef{pcv@ho.t.anti.s2o.llada.p}{0.062}% C11
\@namedef{pcv@ho.t.anti.s2o.illada.auc}{0.475}% C11
\@namedef{pcv@ho.t.anti.s2o.illada.p}{0.876}% C11
\@namedef{pcv@ho.t.anti.s2o.bert.auc}{0.512}% C11
\@namedef{pcv@ho.t.anti.s2o.bert.p}{0.288}% C11
\@namedef{pcv@ho.t.anti.o2s.llada.auc}{0.527}% C11
\@namedef{pcv@ho.t.anti.o2s.llada.p}{0.069}% C11
\@namedef{pcv@ho.t.anti.o2s.illada.auc}{0.492}% C11
\@namedef{pcv@ho.t.anti.o2s.illada.p}{0.672}% C11
\@namedef{pcv@ho.t.anti.o2s.bert.auc}{0.520}% C11
\@namedef{pcv@ho.t.anti.o2s.bert.p}{0.132}% C11
\@namedef{pcv@ho.t.anti.s2c.llada.auc}{0.636}% C11
\@namedef{pcv@ho.t.anti.s2c.llada.p}{0.002}% C11
\@namedef{pcv@ho.t.anti.s2c.illada.auc}{0.480}% C11
\@namedef{pcv@ho.t.anti.s2c.illada.p}{0.667}% C11
\@namedef{pcv@ho.t.anti.s2c.bert.auc}{0.506}% C11
\@namedef{pcv@ho.t.anti.s2c.bert.p}{0.447}% C11
\@namedef{pcv@ho.t.anti.o2c.llada.auc}{0.571}% C11
\@namedef{pcv@ho.t.anti.o2c.llada.p}{0.061}% C11
\@namedef{pcv@ho.t.anti.o2c.illada.auc}{0.525}% C11
\@namedef{pcv@ho.t.anti.o2c.illada.p}{0.297}% C11
\@namedef{pcv@ho.t.anti.o2c.bert.auc}{0.603}% C11
\@namedef{pcv@ho.t.anti.o2c.bert.p}{0.013}% C11
\@namedef{pcv@ho.11.p.max}{0.013}% C11
\@namedef{pcv@ho.sc.n}{6}% C11
\@namedef{pcv@ho.ch.nsig.11}{2}% C11
\@namedef{pcv@ho.sc.nsig.level}{3}% C11
\@namedef{pcv@ho.ch.nsig.level}{2}% C11
\@namedef{pcv@ho.ch.nsig.anti}{2}% C11
\@namedef{pcv@ho.ch.n}{6}% C11
\@namedef{pcv@ho.anti.sc.pmin}{0.062}% C11
\@namedef{pcv@ho.level.bert.sag2chatgpt}{0.344}% C11
\@namedef{pcv@se.A.diff.llada}{\ensuremath{-}0.011}% C12
\@namedef{pcv@se.A.t.llada}{\ensuremath{-}4.0}% C12
\@namedef{pcv@lc.causal.t.llada}{\ensuremath{-}4.0}% C12
\@namedef{pcv@se.A.diff.illada}{\ensuremath{-}0.015}% C12
\@namedef{pcv@se.A.t.illada}{\ensuremath{-}5.8}% C12
\@namedef{pcv@lc.causal.t.illada}{\ensuremath{-}5.7}% C12
\@namedef{pcv@se.A.diff.bert}{\ensuremath{-}0.027}% C12,C23
\@namedef{pcv@se.A.t.bert}{\ensuremath{-}5.6}% C12,C23
\@namedef{pcv@lc.causal.t.bert}{\ensuremath{-}5.6}% C12
\@namedef{pcv@se.C.diff.llada}{+0.009}% C12
\@namedef{pcv@se.C.t.llada}{3.4}% C12
\@namedef{pcv@se.C.diff.illada}{+0.010}% C12
\@namedef{pcv@se.C.t.illada}{4.0}% C12
\@namedef{pcv@se.C.diff.bert}{+0.015}% C12
\@namedef{pcv@se.C.t.bert}{3.0}% C12
\@namedef{pcv@se.A.sets.nneg}{9}% C12
\@namedef{pcv@se.A.gen.n}{24}% C12
\@namedef{pcv@se.A.gen.nneg}{22}% C12
\@namedef{pcv@de.r2l.diff.llada}{+0.012}% C13
\@namedef{pcv@de.r2l.t.llada}{5.4}% C13
\@namedef{pcv@de.l2r.diff.llada}{+0.001}% C13
\@namedef{pcv@de.l2r.t.llada}{0.6}% C13
\@namedef{pcv@de.r2l.diff.illada}{+0.017}% C13
\@namedef{pcv@de.r2l.t.illada}{8.6}% C13
\@namedef{pcv@de.l2r.diff.illada}{+0.003}% C13
\@namedef{pcv@de.l2r.t.illada}{1.5}% C13
\@namedef{pcv@de.r2l.diff.bert}{+0.018}% C13
\@namedef{pcv@de.r2l.t.bert}{4.8}% C13
\@namedef{pcv@de.l2r.diff.bert}{\ensuremath{-}0.009}% C13
\@namedef{pcv@de.l2r.t.bert}{\ensuremath{-}2.6}% C13
\@namedef{pcv@de.r2l.sets.npos}{9}% C13
\@namedef{pcv@de.r2l.sets.tmin}{2.9}% C13
\@namedef{pcv@de.r2l.sets.tmax}{6.4}% C13
\@namedef{pcv@dc.others.diff.llada}{\ensuremath{-}0.022}% C14
\@namedef{pcv@dc.others.t.llada}{\ensuremath{-}10.0}% C14
\@namedef{pcv@dc.A.diff.llada}{+0.011}% C14
\@namedef{pcv@dc.A.t.llada}{4.4}% C14
\@namedef{pcv@dc.total.diff.llada}{\ensuremath{-}0.011}% C14
\@namedef{pcv@dc.total.t.llada}{\ensuremath{-}4.1}% C14
\@namedef{pcv@dc.others.diff.illada}{\ensuremath{-}0.025}% C14
\@namedef{pcv@dc.others.t.illada}{\ensuremath{-}13.2}% C14
\@namedef{pcv@dc.A.diff.illada}{+0.010}% C14
\@namedef{pcv@dc.A.t.illada}{4.6}% C14
\@namedef{pcv@dc.total.diff.illada}{\ensuremath{-}0.015}% C14
\@namedef{pcv@dc.total.t.illada}{\ensuremath{-}5.8}% C14
\@namedef{pcv@dc.others.diff.bert}{\ensuremath{-}0.075}% C14,C23
\@namedef{pcv@dc.others.t.bert}{\ensuremath{-}17.9}% C14,C23
\@namedef{pcv@dc.A.diff.bert}{+0.048}% C14
\@namedef{pcv@dc.A.t.bert}{10.7}% C14
\@namedef{pcv@dc.total.diff.bert}{\ensuremath{-}0.027}% C14
\@namedef{pcv@dc.total.t.bert}{\ensuremath{-}5.6}% C14
\@namedef{pcv@dc.others.sets.nneg}{9}% C14
\@namedef{pcv@dc.others.sets.tweak}{\ensuremath{-}2.8}% C14
\@namedef{pcv@dc.others.sets.tstrong}{\ensuremath{-}15.0}% C14
\@namedef{pcv@dc.lv.llada.l2r.oth.c}{+0.218}% C14
\@namedef{pcv@dc.lv.llada.l2r.oth.n}{+0.220}% C14
\@namedef{pcv@dc.lv.llada.l2r.oth.diff}{\ensuremath{-}0.002}% C14
\@namedef{pcv@dc.lv.llada.l2r.oth.t}{\ensuremath{-}0.7}% C14
\@namedef{pcv@dc.lv.llada.l2r.A.c}{\ensuremath{-}0.214}% C14
\@namedef{pcv@dc.lv.llada.l2r.A.n}{\ensuremath{-}0.217}% C14
\@namedef{pcv@dc.lv.llada.l2r.A.diff}{+0.002}% C14
\@namedef{pcv@dc.lv.llada.l2r.A.t}{0.9}% C14
\@namedef{pcv@dc.lv.llada.r2l.oth.c}{+0.227}% C14
\@namedef{pcv@dc.lv.llada.r2l.oth.n}{+0.206}% C14
\@namedef{pcv@dc.lv.llada.r2l.oth.diff}{+0.020}% C14
\@namedef{pcv@dc.lv.llada.r2l.oth.t}{7.9}% C14
\@namedef{pcv@dc.lv.llada.r2l.A.c}{\ensuremath{-}0.218}% C14
\@namedef{pcv@dc.lv.llada.r2l.A.n}{\ensuremath{-}0.210}% C14
\@namedef{pcv@dc.lv.llada.r2l.A.diff}{\ensuremath{-}0.008}% C14
\@namedef{pcv@dc.lv.llada.r2l.A.t}{\ensuremath{-}2.9}% C14
\@namedef{pcv@dc.lv.illada.l2r.oth.c}{+0.230}% C14
\@namedef{pcv@dc.lv.illada.l2r.oth.n}{+0.236}% C14
\@namedef{pcv@dc.lv.illada.l2r.oth.diff}{\ensuremath{-}0.006}% C14
\@namedef{pcv@dc.lv.illada.l2r.oth.t}{\ensuremath{-}2.1}% C14
\@namedef{pcv@dc.lv.illada.l2r.A.c}{\ensuremath{-}0.227}% C14
\@namedef{pcv@dc.lv.illada.l2r.A.n}{\ensuremath{-}0.235}% C14
\@namedef{pcv@dc.lv.illada.l2r.A.diff}{+0.008}% C14
\@namedef{pcv@dc.lv.illada.l2r.A.t}{3.0}% C14
\@namedef{pcv@dc.lv.illada.r2l.oth.c}{+0.262}% C14
\@namedef{pcv@dc.lv.illada.r2l.oth.n}{+0.243}% C14
\@namedef{pcv@dc.lv.illada.r2l.oth.diff}{+0.019}% C14
\@namedef{pcv@dc.lv.illada.r2l.oth.t}{6.8}% C14
\@namedef{pcv@dc.lv.illada.r2l.A.c}{\ensuremath{-}0.249}% C14
\@namedef{pcv@dc.lv.illada.r2l.A.n}{\ensuremath{-}0.247}% C14
\@namedef{pcv@dc.lv.illada.r2l.A.diff}{\ensuremath{-}0.002}% C14
\@namedef{pcv@dc.lv.illada.r2l.A.t}{\ensuremath{-}0.5}% C14
\@namedef{pcv@dc.lv.bert.l2r.oth.c}{+0.110}% C14
\@namedef{pcv@dc.lv.bert.l2r.oth.n}{+0.140}% C14
\@namedef{pcv@dc.lv.bert.l2r.oth.diff}{\ensuremath{-}0.030}% C14
\@namedef{pcv@dc.lv.bert.l2r.oth.t}{\ensuremath{-}9.1}% C14
\@namedef{pcv@dc.lv.bert.l2r.A.c}{\ensuremath{-}0.124}% C14
\@namedef{pcv@dc.lv.bert.l2r.A.n}{\ensuremath{-}0.145}% C14
\@namedef{pcv@dc.lv.bert.l2r.A.diff}{+0.021}% C14
\@namedef{pcv@dc.lv.bert.l2r.A.t}{6.3}% C14
\@namedef{pcv@dc.lv.bert.r2l.oth.c}{+0.198}% C14
\@namedef{pcv@dc.lv.bert.r2l.oth.n}{+0.153}% C14
\@namedef{pcv@dc.lv.bert.r2l.oth.diff}{+0.045}% C14
\@namedef{pcv@dc.lv.bert.r2l.oth.t}{14.3}% C14
\@namedef{pcv@dc.lv.bert.r2l.A.c}{\ensuremath{-}0.190}% C14
\@namedef{pcv@dc.lv.bert.r2l.A.n}{\ensuremath{-}0.163}% C14
\@namedef{pcv@dc.lv.bert.r2l.A.diff}{\ensuremath{-}0.027}% C14
\@namedef{pcv@dc.lv.bert.r2l.A.t}{\ensuremath{-}7.0}% C14
\@namedef{pcv@dc.lv.oth.min}{+0.110}% C14
\@namedef{pcv@dc.lv.oth.max}{+0.262}% C14
\@namedef{pcv@dc.lv.A.min}{\ensuremath{-}0.249}% C14
\@namedef{pcv@dc.lv.A.max}{\ensuremath{-}0.124}% C14
\@namedef{pcv@dc.lv.cancel.max}{0.014}% C14
\@namedef{pcv@dc.A.tmin}{\ensuremath{-}0.3}% C14
\@namedef{pcv@blk.l2r.median.llada}{\ensuremath{6\times10^{-3}}}% C14a
\@namedef{pcv@blk.l2r.median.illada}{\ensuremath{5\times10^{-4}}}% C14a
\@namedef{pcv@blk.l2r.median.bert}{\ensuremath{1.7\times10^{-6}}}% C14a
\@namedef{pcv@blk.endsA.cor.min}{0.996}% C14a
\@namedef{pcv@blk.endsA.cor.max}{1.000}% C14a
\@namedef{pcv@msa.full.cv.llada}{0.851}% C15
\@namedef{pcv@msa.sym_no_level.cv.llada}{0.748}% C15
\@namedef{pcv@msa.antisymmetric.cv.llada}{0.813}% C15
\@namedef{pcv@msa.full.cv.illada}{0.875}% C15
\@namedef{pcv@msa.sym_no_level.cv.illada}{0.826}% C15
\@namedef{pcv@msa.antisymmetric.cv.illada}{0.827}% C15
\@namedef{pcv@mho.11.min}{0.730}% C15
\@namedef{pcv@mho.11.max}{0.901}% C15
\@namedef{pcv@madj.diff.llada}{+0.020}% C16
\@namedef{pcv@madj.t.llada}{18.3}% C16
\@namedef{pcv@madj.auc.llada}{0.734}% C16,C18
\@namedef{pcv@madj.so.diff.llada}{+0.014}% C16,C17
\@namedef{pcv@madj.so.t.llada}{15.5}% C16,C17
\@namedef{pcv@madj.gen.n.llada}{8}% C16
\@namedef{pcv@madj.gen.npos.llada}{8}% C16
\@namedef{pcv@madj.sigma.auc.llada}{0.480}% C18
\@namedef{pcv@madj.l2r.auc.llada}{0.684}% C18
\@namedef{pcv@madj.diff.illada}{+0.024}% C16
\@namedef{pcv@madj.t.illada}{23.9}% C16
\@namedef{pcv@madj.auc.illada}{0.795}% C16,C18
\@namedef{pcv@madj.so.diff.illada}{+0.016}% C16,C17
\@namedef{pcv@madj.so.t.illada}{20.2}% C16,C17
\@namedef{pcv@madj.sigma.auc.illada}{0.475}% C18
\@namedef{pcv@madj.l2r.auc.illada}{0.728}% C18
\@namedef{pcv@madj.sets.npos}{6}% C16
\@namedef{pcv@mpc.c11.c.llada}{+0.040}% C10a
\@namedef{pcv@mpc.c11.n.llada}{+0.007}% C10a
\@namedef{pcv@mpc.c11.diff.llada}{+0.034}% C10a
\@namedef{pcv@mpc.c11.t.llada}{16.3}% C10a
\@namedef{pcv@mpc.c11.c.illada}{+0.030}% C10a
\@namedef{pcv@mpc.c11.n.illada}{+0.004}% C10a
\@namedef{pcv@mpc.c11.diff.illada}{+0.026}% C10a
\@namedef{pcv@mpc.c11.t.illada}{14.8}% C10a
\@namedef{pcv@mpc.c11.sets.npos}{6}% C10a
\@namedef{pcv@mpc.c11.sets.tmin}{5.7}% C10a
\@namedef{pcv@mho.t.11.s2o.llada.auc}{0.742}% C15
\@namedef{pcv@mho.t.11.s2o.llada.p}{\ensuremath{2\times10^{-28}}}% C15
\@namedef{pcv@mho.t.11.s2o.illada.auc}{0.850}% C15
\@namedef{pcv@mho.t.11.s2o.illada.p}{\ensuremath{5\times10^{-57}}}% C15
\@namedef{pcv@mho.t.11.o2s.llada.auc}{0.730}% C15
\@namedef{pcv@mho.t.11.o2s.llada.p}{\ensuremath{2\times10^{-36}}}% C15
\@namedef{pcv@mho.t.11.o2s.illada.auc}{0.803}% C15
\@namedef{pcv@mho.t.11.o2s.illada.p}{\ensuremath{5\times10^{-62}}}% C15
\@namedef{pcv@mho.t.11.s2c.llada.auc}{0.828}% C15
\@namedef{pcv@mho.t.11.s2c.llada.p}{\ensuremath{5\times10^{-13}}}% C15
\@namedef{pcv@mho.t.11.s2c.illada.auc}{0.901}% C15
\@namedef{pcv@mho.t.11.s2c.illada.p}{\ensuremath{1\times10^{-18}}}% C15
\@namedef{pcv@mho.t.11.o2c.llada.auc}{0.832}% C15
\@namedef{pcv@mho.t.11.o2c.llada.p}{\ensuremath{2\times10^{-13}}}% C15
\@namedef{pcv@mho.t.11.o2c.illada.auc}{0.884}% C15
\@namedef{pcv@mho.t.11.o2c.illada.p}{\ensuremath{3\times10^{-17}}}% C15
\@namedef{pcv@mho.t.anti.s2o.llada.auc}{0.749}% C15
\@namedef{pcv@mho.t.anti.s2o.llada.p}{\ensuremath{6\times10^{-30}}}% C15
\@namedef{pcv@mho.t.anti.s2o.illada.auc}{0.815}% C15
\@namedef{pcv@mho.t.anti.s2o.illada.p}{\ensuremath{1\times10^{-46}}}% C15
\@namedef{pcv@mho.t.anti.o2s.llada.auc}{0.807}% C15
\@namedef{pcv@mho.t.anti.o2s.llada.p}{\ensuremath{9\times10^{-64}}}% C15
\@namedef{pcv@mho.t.anti.o2s.illada.auc}{0.812}% C15
\@namedef{pcv@mho.t.anti.o2s.illada.p}{\ensuremath{1\times10^{-65}}}% C15
\@namedef{pcv@mho.t.anti.s2c.llada.auc}{0.912}% C15
\@namedef{pcv@mho.t.anti.s2c.llada.p}{\ensuremath{2\times10^{-19}}}% C15
\@namedef{pcv@mho.t.anti.s2c.illada.auc}{0.913}% C15
\@namedef{pcv@mho.t.anti.s2c.illada.p}{\ensuremath{1\times10^{-19}}}% C15
\@namedef{pcv@mho.t.anti.o2c.llada.auc}{0.925}% C15
\@namedef{pcv@mho.t.anti.o2c.llada.p}{\ensuremath{1\times10^{-20}}}% C15
\@namedef{pcv@mho.t.anti.o2c.illada.auc}{0.916}% C15
\@namedef{pcv@mho.t.anti.o2c.illada.p}{\ensuremath{6\times10^{-20}}}% C15
\@namedef{pcv@mho.11.pmax}{\ensuremath{5\times10^{-13}}}% C15
\@namedef{pcv@madj.tab.m.llada.c}{+0.020}% C16
\@namedef{pcv@madj.tab.m.llada.n}{0.000}% C16
\@namedef{pcv@madj.tab.m.llada.diff}{+0.020}% C16
\@namedef{pcv@madj.tab.m.llada.t}{18.3}% C16
\@namedef{pcv@madj.tab.m.llada.auc}{0.734}% C16
\@namedef{pcv@madj.tab.so.llada.c}{+0.013}% C17
\@namedef{pcv@madj.tab.so.llada.n}{\ensuremath{-}0.001}% C17
\@namedef{pcv@madj.tab.so.llada.diff}{+0.014}% C17
\@namedef{pcv@madj.tab.so.llada.t}{15.5}% C17
\@namedef{pcv@madj.tab.so.llada.auc}{0.703}% C17
\@namedef{pcv@madj.tab.l2r.llada.c}{+0.020}% C18
\@namedef{pcv@madj.tab.l2r.llada.n}{+0.001}% C18
\@namedef{pcv@madj.tab.l2r.llada.diff}{+0.019}% C18
\@namedef{pcv@madj.tab.l2r.llada.t}{14.2}% C18
\@namedef{pcv@madj.tab.l2r.llada.auc}{0.684}% C18
\@namedef{pcv@madj.tab.sig.llada.c}{\ensuremath{-}0.001}% C18
\@namedef{pcv@madj.tab.sig.llada.n}{+0.002}% C18
\@namedef{pcv@madj.tab.sig.llada.diff}{\ensuremath{-}0.003}% C18
\@namedef{pcv@madj.tab.sig.llada.t}{\ensuremath{-}1.8}% C18
\@namedef{pcv@madj.tab.sig.llada.auc}{0.480}% C18
\@namedef{pcv@madj.tab.fo.llada.c}{+0.007}% C17
\@namedef{pcv@madj.tab.fo.llada.n}{+0.001}% C17
\@namedef{pcv@madj.tab.fo.llada.diff}{+0.006}% C17
\@namedef{pcv@madj.tab.fo.llada.t}{10.5}% C17
\@namedef{pcv@madj.share.fo.llada}{0.31}% C17
\@namedef{pcv@madj.share.so.llada}{0.69}% C17
\@namedef{pcv@madj.r2l.diff.llada}{+0.022}% C18
\@namedef{pcv@madj.tab.m.illada.c}{+0.023}% C16
\@namedef{pcv@madj.tab.m.illada.n}{0.000}% C16
\@namedef{pcv@madj.tab.m.illada.diff}{+0.024}% C16
\@namedef{pcv@madj.tab.m.illada.t}{23.9}% C16
\@namedef{pcv@madj.tab.m.illada.auc}{0.795}% C16
\@namedef{pcv@madj.tab.so.illada.c}{+0.016}% C17
\@namedef{pcv@madj.tab.so.illada.n}{0.000}% C17
\@namedef{pcv@madj.tab.so.illada.diff}{+0.016}% C17
\@namedef{pcv@madj.tab.so.illada.t}{20.2}% C17
\@namedef{pcv@madj.tab.so.illada.auc}{0.757}% C17
\@namedef{pcv@madj.tab.l2r.illada.c}{+0.023}% C18
\@namedef{pcv@madj.tab.l2r.illada.n}{+0.001}% C18
\@namedef{pcv@madj.tab.l2r.illada.diff}{+0.022}% C18
\@namedef{pcv@madj.tab.l2r.illada.t}{18.1}% C18
\@namedef{pcv@madj.tab.l2r.illada.auc}{0.728}% C18
\@namedef{pcv@madj.tab.sig.illada.c}{0.000}% C18
\@namedef{pcv@madj.tab.sig.illada.n}{+0.003}% C18
\@namedef{pcv@madj.tab.sig.illada.diff}{\ensuremath{-}0.003}% C18
\@namedef{pcv@madj.tab.sig.illada.t}{\ensuremath{-}2.1}% C18
\@namedef{pcv@madj.tab.sig.illada.auc}{0.475}% C18
\@namedef{pcv@madj.tab.fo.illada.c}{+0.008}% C17
\@namedef{pcv@madj.tab.fo.illada.n}{0.000}% C17
\@namedef{pcv@madj.tab.fo.illada.diff}{+0.007}% C17
\@namedef{pcv@madj.tab.fo.illada.t}{14.0}% C17
\@namedef{pcv@madj.share.fo.illada}{0.32}% C17
\@namedef{pcv@madj.share.so.illada}{0.68}% C17
\@namedef{pcv@madj.r2l.diff.illada}{+0.025}% C18
\@namedef{pcv@madj.nc.absmax}{0.0003}% C16
\@namedef{pcv@madj.pair.cons.tmin}{6.2}% C16
\@namedef{pcv@madj.pair.oth.tmax}{\ensuremath{-}6.9}% C16
\@namedef{pcv@madj.pair.cons.cmin}{+0.008}% C16
\@namedef{pcv@madj.pair.oth.cmax}{\ensuremath{-}0.008}% C16
\@namedef{pcv@asa.11.cv.min}{0.616}% C19
\@namedef{pcv@asa.11.cv.max}{0.705}% C19
\@namedef{pcv@aho.11.min}{0.563}% C19
\@namedef{pcv@aho.11.max}{0.732}% C19
\@namedef{pcv@aho.11.pmax}{0.042}% C19
\@namedef{pcv@aadj.diff.min}{+0.008}% C20
\@namedef{pcv@aadj.diff.max}{+0.017}% C20
\@namedef{pcv@aadj.t.min}{8.7}% C20
\@namedef{pcv@aadj.t.max}{12.3}% C20
\@namedef{pcv@aadj.sets.npos}{15}% C20
\@namedef{pcv@aadj.so.sets.npos}{15}% C20
\@namedef{pcv@aadj.gen.n}{40}% C20
\@namedef{pcv@aadj.gen.npos}{40}% C20
\@namedef{pcv@asa.full.cv.min}{0.719}% C21
\@namedef{pcv@asa.full.cv.max}{0.832}% C21
\@namedef{pcv@asa.anti.cv.min}{0.626}% C21
\@namedef{pcv@asa.anti.cv.max}{0.758}% C21
\@namedef{pcv@acmp.median.min}{\ensuremath{5\times10^{-7}}}% C22
\@namedef{pcv@acmp.median.max}{\ensuremath{3\times10^{-6}}}% C22
\@namedef{pcv@asa.t.gpt2.full}{0.719}% C21
\@namedef{pcv@asa.t.gpt2.11}{0.616}% C19
\@namedef{pcv@asa.t.gpt2.anti}{0.626}% C21
\@namedef{pcv@aho.t.gpt2.min}{0.563}% C19
\@namedef{pcv@aho.t.gpt2.pmax}{0.042}% C19
\@namedef{pcv@aadj.t.gpt2.c}{+0.007}% C20
\@namedef{pcv@aadj.t.gpt2.n}{\ensuremath{-}0.002}% C20
\@namedef{pcv@aadj.t.gpt2.diff}{+0.008}% C20
\@namedef{pcv@aadj.t.gpt2.t}{8.7}% C20
\@namedef{pcv@aadj.t.gpt2.auc}{0.613}% C20
\@namedef{pcv@aadj.t.gpt2.soshare}{0.62}% C20
\@namedef{pcv@asa.t.gpt2m.full}{0.779}% C21
\@namedef{pcv@asa.t.gpt2m.11}{0.667}% C19
\@namedef{pcv@asa.t.gpt2m.anti}{0.701}% C21
\@namedef{pcv@aho.t.gpt2m.min}{0.614}% C19
\@namedef{pcv@aho.t.gpt2m.pmax}{\ensuremath{5\times10^{-4}}}% C19
\@namedef{pcv@aadj.t.gpt2m.c}{+0.011}% C20
\@namedef{pcv@aadj.t.gpt2m.n}{\ensuremath{-}0.001}% C20
\@namedef{pcv@aadj.t.gpt2m.diff}{+0.012}% C20
\@namedef{pcv@aadj.t.gpt2m.t}{12.3}% C20
\@namedef{pcv@aadj.t.gpt2m.auc}{0.658}% C20
\@namedef{pcv@aadj.t.gpt2m.soshare}{0.70}% C20
\@namedef{pcv@asa.t.gpt2l.full}{0.782}% C21
\@namedef{pcv@asa.t.gpt2l.11}{0.654}% C19
\@namedef{pcv@asa.t.gpt2l.anti}{0.705}% C21
\@namedef{pcv@aho.t.gpt2l.min}{0.598}% C19
\@namedef{pcv@aho.t.gpt2l.pmax}{\ensuremath{3\times10^{-4}}}% C19
\@namedef{pcv@aadj.t.gpt2l.c}{+0.011}% C20
\@namedef{pcv@aadj.t.gpt2l.n}{\ensuremath{-}0.001}% C20
\@namedef{pcv@aadj.t.gpt2l.diff}{+0.012}% C20
\@namedef{pcv@aadj.t.gpt2l.t}{10.8}% C20
\@namedef{pcv@aadj.t.gpt2l.auc}{0.638}% C20
\@namedef{pcv@aadj.t.gpt2l.soshare}{0.71}% C20
\@namedef{pcv@asa.t.gpt2xl.full}{0.792}% C21
\@namedef{pcv@asa.t.gpt2xl.11}{0.680}% C19
\@namedef{pcv@asa.t.gpt2xl.anti}{0.706}% C21
\@namedef{pcv@aho.t.gpt2xl.min}{0.641}% C19
\@namedef{pcv@aho.t.gpt2xl.pmax}{0.001}% C19
\@namedef{pcv@aadj.t.gpt2xl.c}{+0.012}% C20
\@namedef{pcv@aadj.t.gpt2xl.n}{\ensuremath{-}0.001}% C20
\@namedef{pcv@aadj.t.gpt2xl.diff}{+0.014}% C20
\@namedef{pcv@aadj.t.gpt2xl.t}{12.1}% C20
\@namedef{pcv@aadj.t.gpt2xl.auc}{0.660}% C20
\@namedef{pcv@aadj.t.gpt2xl.soshare}{0.76}% C20
\@namedef{pcv@asa.t.qwen.full}{0.832}% C21
\@namedef{pcv@asa.t.qwen.11}{0.705}% C19
\@namedef{pcv@asa.t.qwen.anti}{0.758}% C21
\@namedef{pcv@aho.t.qwen.min}{0.631}% C19
\@namedef{pcv@aho.t.qwen.pmax}{0.002}% C19
\@namedef{pcv@aadj.t.qwen.c}{+0.018}% C20
\@namedef{pcv@aadj.t.qwen.n}{+0.001}% C20
\@namedef{pcv@aadj.t.qwen.diff}{+0.017}% C20
\@namedef{pcv@aadj.t.qwen.t}{10.0}% C20
\@namedef{pcv@aadj.t.qwen.auc}{0.633}% C20
\@namedef{pcv@aadj.t.qwen.soshare}{0.75}% C20
\@namedef{pcv@aadj.nc.absmax}{0.0015}% C20
\@namedef{pcv@aadj.c.min}{+0.007}% C20
\@namedef{pcv@aadj.c.max}{+0.018}% C20
\@namedef{pcv@aadj.pair.cons.tmin}{2.5}% C20
\@namedef{pcv@aadj.pair.cons.tmax}{7.1}% C20
\@namedef{pcv@aadj.pair.oth.tmin}{\ensuremath{-}5.9}% C20
\@namedef{pcv@aadj.pair.oth.tmax}{\ensuremath{-}1.4}% C20
\@namedef{pcv@aadj.soshare.min}{0.62}% C20
\@namedef{pcv@aadj.soshare.max}{0.76}% C20
\@namedef{pcv@apc.c11.npos}{5}% C10a
\@namedef{pcv@apc.c11.tmin}{6.1}% C10a
\@namedef{pcv@apc.c11.tmax}{10.3}% C10a
\@namedef{pcv@cbd.auc.bert.min}{0.500}% C23
\@namedef{pcv@cbd.auc.bert.max}{0.535}% C23
\@namedef{pcv@cbd.t5.llada.l2r.lo}{0.710}% C9
\@namedef{pcv@cbd.t5.llada.l2r.hi}{0.757}% C9
\@namedef{pcv@cbd.t5.llada.l2r.mc}{+0.181}% C9
\@namedef{pcv@cbd.t5.llada.l2r.mn}{\ensuremath{-}0.007}% C9
\@namedef{pcv@cbd.t5.llada.r2l.lo}{0.672}% C9
\@namedef{pcv@cbd.t5.llada.r2l.hi}{0.721}% C9
\@namedef{pcv@cbd.t5.llada.r2l.mc}{+0.182}% C9
\@namedef{pcv@cbd.t5.llada.r2l.mn}{+0.009}% C9
\@namedef{pcv@cbd.t5.llada.sigma.lo}{0.493}% C9
\@namedef{pcv@cbd.t5.llada.sigma.hi}{0.547}% C9
\@namedef{pcv@cbd.t5.llada.sigma.mc}{\ensuremath{-}0.001}% C9
\@namedef{pcv@cbd.t5.llada.sigma.mn}{\ensuremath{-}0.016}% C9
\@namedef{pcv@cbd.t5.llada.mean.lo}{0.752}% C9
\@namedef{pcv@cbd.t5.llada.mean.hi}{0.794}% C9
\@namedef{pcv@cbd.t5.llada.mean.mc}{+0.182}% C9
\@namedef{pcv@cbd.t5.llada.mean.mn}{+0.001}% C9
\@namedef{pcv@cbd.t5.illada.l2r.lo}{0.712}% C9
\@namedef{pcv@cbd.t5.illada.l2r.hi}{0.759}% C9
\@namedef{pcv@cbd.t5.illada.l2r.mc}{+0.160}% C9
\@namedef{pcv@cbd.t5.illada.l2r.mn}{\ensuremath{-}0.005}% C9
\@namedef{pcv@cbd.t5.illada.r2l.lo}{0.702}% C9
\@namedef{pcv@cbd.t5.illada.r2l.hi}{0.747}% C9
\@namedef{pcv@cbd.t5.illada.r2l.mc}{+0.181}% C9
\@namedef{pcv@cbd.t5.illada.r2l.mn}{+0.014}% C9
\@namedef{pcv@cbd.t5.illada.sigma.lo}{0.476}% C9
\@namedef{pcv@cbd.t5.illada.sigma.hi}{0.527}% C9
\@namedef{pcv@cbd.t5.illada.sigma.mc}{\ensuremath{-}0.022}% C9
\@namedef{pcv@cbd.t5.illada.sigma.mn}{\ensuremath{-}0.019}% C9
\@namedef{pcv@cbd.t5.illada.mean.lo}{0.778}% C9
\@namedef{pcv@cbd.t5.illada.mean.hi}{0.817}% C9
\@namedef{pcv@cbd.t5.illada.mean.mc}{+0.171}% C9
\@namedef{pcv@cbd.t5.illada.mean.mn}{+0.004}% C9
\@namedef{pcv@msa.sym_no_level.cv.bert}{0.549}% C23
\@namedef{pcv@madj.diff.bert}{+0.005}% C23
\@namedef{pcv@madj.t.bert}{3.5}% C23
\@namedef{pcv@madj.auc.bert}{0.546}% C23
\@namedef{pcv@msa.antisymmetric.cv.bert}{0.482}% C23
\@namedef{pcv@mho.bert.11.min}{0.532}% C23
\@namedef{pcv@mho.bert.11.max}{0.586}% C23
\@namedef{pcv@ov.auc.all}{0.657}% C24
\@namedef{pcv@ov.auc.chatgpt}{0.987}% C24
\@namedef{pcv@ov.auc.gen.claude}{0.794}% C24
\@namedef{pcv@ov.auc.gen.GPT54}{0.505}% C24,C26
\@namedef{pcv@vl.removed.llada}{0.696}% C25
\@namedef{pcv@vl.z_lm.llada}{14.6}% C25
\@namedef{pcv@vl.z_overlap.llada}{9.3}% C25
\@namedef{pcv@vl.chatgpt.removed.llada}{0.591}% C27
\@namedef{pcv@vl.chatgpt.z_lm.llada}{2.9}% C27
\@namedef{pcv@vl.cyc.removed.llada}{0.723}% C28
\@namedef{pcv@vl.removed.illada}{0.759}% C25
\@namedef{pcv@vl.z_lm.illada}{17.7}% C25
\@namedef{pcv@vl.z_overlap.illada}{8.9}% C25
\@namedef{pcv@vl.chatgpt.removed.illada}{0.626}% C27
\@namedef{pcv@vl.chatgpt.z_lm.illada}{2.5}% C27
\@namedef{pcv@vl.cyc.removed.illada}{0.748}% C28
\@namedef{pcv@vl.ar.cor.min}{\ensuremath{-}0.12}% C25
\@namedef{pcv@vl.ar.cor.max}{0.06}% C25
\@namedef{pcv@vl.ar.removed.min}{0.594}% C25
\@namedef{pcv@vl.ar.removed.max}{0.645}% C25
\@namedef{pcv@vl.ar.z_lm.min}{7.6}% C25
\@namedef{pcv@vl.ar.z_lm.max}{10.7}% C25
\@namedef{pcv@vl.ar.chatgpt.removed.min}{0.499}% C27
\@namedef{pcv@vl.ar.chatgpt.removed.max}{0.550}% C27
\@namedef{pcv@vl.ar.chatgpt.z_lm.min}{\ensuremath{-}1.0}% C27
\@namedef{pcv@vl.ar.chatgpt.z_lm.max}{1.2}% C27
\@namedef{pcv@vl.ar.cyc.removed.min}{0.587}% C28
\@namedef{pcv@vl.ar.cyc.removed.max}{0.702}% C28
\@namedef{pcv@ov.c.all}{+0.023}% C24
\@namedef{pcv@ov.n.all}{\ensuremath{-}0.0006}% C24
\@namedef{pcv@ov.c.chatgpt}{+0.102}% C24
\@namedef{pcv@ov.c.gen.min}{\ensuremath{-}0.002}% C24
\@namedef{pcv@ov.c.gen.max}{+0.039}% C24
\@namedef{pcv@ov.stem.auc.all}{0.658}% C24
\@namedef{pcv@ov.stem.auc.chatgpt}{0.993}% C24
\@namedef{pcv@ov.stem.maxdiff}{0.023}% C24
\@namedef{pcv@vl.stem.maxdiff}{0.020}% C24,C25
\@namedef{pcv@vl.cor.absmax}{0.08}% C25
\@namedef{pcv@vl.weak.min}{0.691}% C26
\@namedef{pcv@vl.weak.max}{0.793}% C26
\@namedef{pcv@vl.ar.weak.min}{0.534}% C26
\@namedef{pcv@vl.ar.weak.max}{0.699}% C26
\@namedef{pcv@ov.tab.all.auc}{0.657}% C24
\@namedef{pcv@vl.tab.all.llada.lm}{0.734}% C25
\@namedef{pcv@vl.tab.all.llada.rem}{0.696}% C25
\@namedef{pcv@vl.tab.all.illada.lm}{0.795}% C25
\@namedef{pcv@vl.tab.all.illada.rem}{0.759}% C25
\@namedef{pcv@ov.tab.sagawa.auc}{0.579}% C24
\@namedef{pcv@vl.tab.sagawa.llada.lm}{0.727}% C25
\@namedef{pcv@vl.tab.sagawa.llada.rem}{0.718}% C25
\@namedef{pcv@vl.tab.sagawa.illada.lm}{0.779}% C25
\@namedef{pcv@vl.tab.sagawa.illada.rem}{0.770}% C25
\@namedef{pcv@ov.tab.ours.auc}{0.687}% C24
\@namedef{pcv@vl.tab.ours.llada.lm}{0.733}% C25
\@namedef{pcv@vl.tab.ours.llada.rem}{0.685}% C25
\@namedef{pcv@vl.tab.ours.illada.lm}{0.821}% C25
\@namedef{pcv@vl.tab.ours.illada.rem}{0.775}% C25
\@namedef{pcv@ov.tab.chatgpt.auc}{0.987}% C24
\@namedef{pcv@vl.tab.chatgpt.llada.lm}{0.819}% C25
\@namedef{pcv@vl.tab.chatgpt.llada.rem}{0.591}% C25
\@namedef{pcv@vl.tab.chatgpt.illada.lm}{0.837}% C25
\@namedef{pcv@vl.tab.chatgpt.illada.rem}{0.626}% C25
\@namedef{pcv@ov.tab.Fable5.auc}{0.557}% C24
\@namedef{pcv@vl.tab.Fable5.llada.lm}{0.750}% C25
\@namedef{pcv@vl.tab.Fable5.llada.rem}{0.739}% C25
\@namedef{pcv@vl.tab.Fable5.illada.lm}{0.746}% C25
\@namedef{pcv@vl.tab.Fable5.illada.rem}{0.734}% C25
\@namedef{pcv@ov.tab.GPT54.auc}{0.505}% C24
\@namedef{pcv@vl.tab.GPT54.llada.lm}{0.712}% C25
\@namedef{pcv@vl.tab.GPT54.llada.rem}{0.712}% C25
\@namedef{pcv@vl.tab.GPT54.illada.lm}{0.741}% C25
\@namedef{pcv@vl.tab.GPT54.illada.rem}{0.741}% C25
\@namedef{pcv@ov.tab.GPT56.auc}{0.648}% C24
\@namedef{pcv@vl.tab.GPT56.llada.lm}{0.698}% C25
\@namedef{pcv@vl.tab.GPT56.llada.rem}{0.675}% C25
\@namedef{pcv@vl.tab.GPT56.illada.lm}{0.761}% C25
\@namedef{pcv@vl.tab.GPT56.illada.rem}{0.736}% C25
\@namedef{pcv@ov.tab.Gemini31.auc}{0.576}% C24
\@namedef{pcv@vl.tab.Gemini31.llada.lm}{0.729}% C25
\@namedef{pcv@vl.tab.Gemini31.llada.rem}{0.727}% C25
\@namedef{pcv@vl.tab.Gemini31.illada.lm}{0.748}% C25
\@namedef{pcv@vl.tab.Gemini31.illada.rem}{0.744}% C25
\@namedef{pcv@ov.tab.Opus46.auc}{0.652}% C24
\@namedef{pcv@vl.tab.Opus46.llada.lm}{0.749}% C25
\@namedef{pcv@vl.tab.Opus46.llada.rem}{0.739}% C25
\@namedef{pcv@vl.tab.Opus46.illada.lm}{0.897}% C25
\@namedef{pcv@vl.tab.Opus46.illada.rem}{0.894}% C25
\@namedef{pcv@ov.tab.claude.auc}{0.794}% C24
\@namedef{pcv@vl.tab.claude.llada.lm}{0.773}% C25
\@namedef{pcv@vl.tab.claude.llada.rem}{0.688}% C25
\@namedef{pcv@vl.tab.claude.illada.lm}{0.845}% C25
\@namedef{pcv@vl.tab.claude.illada.rem}{0.766}% C25
\@namedef{pcv@ov.tab.gemini.auc}{0.572}% C24
\@namedef{pcv@vl.tab.gemini.llada.lm}{0.691}% C25
\@namedef{pcv@vl.tab.gemini.llada.rem}{0.681}% C25
\@namedef{pcv@vl.tab.gemini.illada.lm}{0.793}% C25
\@namedef{pcv@vl.tab.gemini.illada.rem}{0.785}% C25
\@namedef{pcv@st.folds}{10}% M6
\@namedef{pcv@st.reps}{5}% M6
\@namedef{pcv@st.boot.B}{2000}% M6
\makeatother

\providecommand*{\buildfooter}{}\renewcommand*{\buildfooter}{commit d034062 / numbers fresh / checks passed / 2026-12-16}
{not built with paper/build.R}}
\title{What the block-level entropy production of language models leaves out: the reversal-symmetric part of arrangement profiles}
\author{\name Y.-H. Taguchi \email tag@granular.com \\
      \addr Bioinformatics Center, Institute for Chemical Research, Kyoto University\\
      Gokasho, Uji, Kyoto 611-0011, Japan\\
      Permanent address: Department of Physics, Chuo University, Tokyo 112-8551, Japan
      \AND
      \name Turki Turki \\
      \addr Department of Computer Science, King Abdulaziz University\\
      Jeddah 21589, Saudi Arabia}

\begin{document}
\maketitle
% sec_abstract.tex -- the abstract (paper/outline.md, 要旨): no numbers (decided 2026-12-14).
% Every paragraph carries  % claim: <ids> @<fingerprint>  (or  % claim: -); see paper/paper_lib.R.
\begin{abstract}
% para: abs
% claim: C1 @238770ac, C4, C6 @859fe687, C16 @b11837a4, C24 @72ad84ef, D1, D2, D4, D5
Sagawa's block-level entropy production of a language model reverses the order of the sentences of a text, and it tends to be larger for causal texts than for non-causal texts.
Like the quantity $\sigma$, which compares two unmasking orders of a masked language model, it uses only part of the values that a model gives for a text.
We treat the log-probabilities per token of all 24 arrangements of the four sentences A, B, C and D of a written text as an arrangement profile, and split the profiles of autoregressive and masked language models into four parts by the exchange of the unmasking order and by the reversal of the arrangement.
Every quantity made from the block-level entropy production uses only the reversal-antisymmetric parts, and the reversal-symmetric parts correspond to the frenesy of stochastic thermodynamics.
In the reversal-antisymmetric parts, the cyclic contrast, which measures directed adjacency of the sentences, carried most of the separation of causal texts from non-causal texts.
The reversal-symmetric parts separated them nearly as well, also across corpus groups, through the adjacency of consecutive sentences and the splitting of sentences B, C and D by sentence A.
Separating causal texts from non-causal texts is therefore not specific to the part that the entropy production uses.
Word overlap between sentences did not explain the adjacency of consecutive sentences, but it alone separated the causal and the non-causal texts of one of the corpora almost perfectly, so that such a control without a language model should accompany any quantity proposed to separate causal texts from non-causal texts.
\end{abstract}

% sec_intro.tex -- 1 序論 (paper/outline.md): announces C1-C4, D2, D4, D5.
% Every paragraph carries  % claim: <ids> @<fingerprint>  (or  % claim: -); see paper/paper_lib.R.
\section{Introduction}
\label{sec:intro}

% para: intro.sagawa
% claim: -
\citet{sagawa2026} developed stochastic thermodynamics for autoregressive generative models and, as a proof of concept, evaluated the entropy production of GPT-2~\citep{gpt2} on texts prepared by large language models.
Reversing a text token by token gave an entropy production dominated by a syntactic artifact, whereas the block-level entropy production, which reverses the order of the sentences, tended to be larger for causal texts than for non-causal texts~\citep{sagawa2026}.

% para: intro.ref1
% claim: -
\citet{taguchi2026} examined the block-level entropy production over all 24 arrangements of the sentences and found that whether it separates causal texts from non-causal texts depends on whether a leading space is added before tokenization.
It also introduced, for masked language models, the quantity $\sigma$, which compares the log-probability of one token sequence under left-to-right unmasking with that under right-to-left unmasking; $\sigma$ is zero for every token sequence when the conditional probabilities come from one joint distribution, but it separated causal texts from non-causal texts only weakly.
\citet{taguchi2026} concluded that separating causal texts from non-causal texts is not evidence that a quantity is an entropy production.

% para: intro.gap
% claim: -
Both quantities use only part of the values that a language model gives for a written text.
The block-level entropy production compares the written arrangement of the sentences with the reversed arrangement, and $\sigma$ compares the two unmasking orders of one arrangement, whereas a model gives a log-probability for each of the 24 arrangements of four sentences, and a masked language model gives one for each of the two unmasking orders, 48 values in all.
Earlier uses of rearranged sentences, such as the shuffle test~\citep{barzilay2008,laban2021}, also compare the written text with one other arrangement of its sentences (Section~\ref{sec:discussion}).

% para: intro.this
% claim: C1 @238770ac, C2 @031b1767, C3, C4, M1 @152c4c7b, M2 @9afca17b, M4 @6293bb70
Here we use all these values.
For the \V{n.texts} written texts of \citet{sagawa2026} and \citet{taguchi2026}, \V{ar.n.models} autoregressive models and \V{blk.n.models} masked language models, we treat the log-probabilities per token of the 24 arrangements of a written text as an arrangement profile, and split the profiles by two operations: the exchange of the unmasking order and the reversal of the arrangement.
For a masked language model, the first splits the 48 values into the mean over the two unmasking orders, $\bm{m}$, and $\bm{\sigma}$, and the second splits each of them into a reversal-symmetric part and a reversal-antisymmetric part; the four parts together hold all the 48 values (Section~\ref{sec:parts}).
Every quantity made from $\bm{\Delta}_{\mathrm{block}}$ uses only the reversal-antisymmetric parts, and for an autoregressive model, whose arrangement profile $\bm{\ell}$ splits in the same way, $\bm{\ell}^{\mathrm{a}} = \bm{\Delta}_{\mathrm{block}}/2$.
In stochastic thermodynamics, the path-space action relative to a reference process splits likewise into a part that changes sign under time reversal and a part that does not, the frenesy~\citep{maes2020}, and the block-level entropy production uses only the former (Section~\ref{sec:discussion}).

% para: intro.find
% claim: D2, D4, D5
In the reversal-antisymmetric part, the cyclic contrast, which measures directed adjacency of the sentences, carried most of the separation of causal texts from non-causal texts by $\bm{\Delta}_{\mathrm{block}}$ (Sections~\ref{sec:res-cyclic} and \ref{sec:res-iso}).
The reversal-symmetric parts, which no quantity made from $\bm{\Delta}_{\mathrm{block}}$ uses, separated them nearly as well, through the adjacency of consecutive sentences and the splitting of sentences B, C and D by sentence A (Sections~\ref{sec:res-ends}, \ref{sec:res-msym} and \ref{sec:res-ar}), so that separating causal texts from non-causal texts is not specific to the part that the entropy production uses.
A control that uses no language model, the word overlap between sentences, did not explain the adjacency of consecutive sentences, but it separated the causal and the non-causal texts of the ChatGPT corpus almost perfectly (Section~\ref{sec:res-ov}); such a control should be shown together with any quantity proposed to separate causal texts from non-causal texts.
Section~\ref{sec:methods} describes the methods, Section~\ref{sec:results} the results, Section~\ref{sec:discussion} discusses them, Section~\ref{sec:limitations} states the limitations, and Section~\ref{sec:conclusions} concludes.

% sec_methods.tex -- 2 方法 (paper/outline.md): C1-C3, M1-M7.
% Written from the code, not from the logs or the README: every paragraph also carries
%   % src: <file relative to pca24/> <function or -> @<checksum>   (or  % src: -)
% 2.1 written texts and the large language models that generated them; 2.2 language models used to
% analyse the written texts (tokenization settings, log-probabilities); 2.3 l, l_omega, m, Delta_omega, sigma and
% the four parts; 2.4 S_4 components and first-order contrasts; 2.5 PCA; 2.6 contrasts (cyclic,
% adjacency, A at the ends, per-sentence contributions, word overlap); 2.7 statistics,
% pre-specified analyses and exploration.
\section{Methods}
\label{sec:methods}

\subsection{Written texts and the large language models that generated them}
\label{sec:texts}

% para: texts.n
% claim: M1 @152c4c7b
% src: R/pca24_run.R build_meta @2751cc62
% src: R/pca24_sigma_l2r_r2l.R extract_dirs @0898cdcd
We used the \V{n.texts} written texts of \citet{taguchi2026}: \V{n.sagawa} written texts in the corpora of \citet{sagawa2026}, \V{n.ours} in the Claude--Gemini corpus and \V{n.chatgpt} in the ChatGPT corpus.
Of these, \V{n.causal} are causal texts and \V{n.noncausal} are non-causal texts.
Every written text consists of four sentences, which we call sentences A, B, C and D in the order in which they appear in the written text.

% para: texts.sagawa
% claim: M1 @152c4c7b
% src: R/pca24_run.R build_meta @2751cc62
The corpora of \citet{sagawa2026} are five corpora, labelled Opus46, GPT54, GPT56, Gemini31 and Fable5, each generated by a different large language model~\citep{sagawa2026}.
Each of them contains \V{n.sagawa.per} causal texts and \V{n.sagawa.per} non-causal texts, labelled as such in \citet{sagawa2026}.

% para: texts.ref1
% claim: M1 @152c4c7b
% src: R/pca24_run.R build_meta @2751cc62
\citet{taguchi2026} made the other two corpora, the Claude--Gemini corpus and the ChatGPT corpus, in the same way.
For each written text, \citet{taguchi2026} fixed a causal graph over sentences A, B, C and D before generation: the chain graph $A \to B \to C \to D$ for a causal text and the empty graph for a non-causal text.
A large language model then generated the written text from this causal graph: Claude or Gemini for the Claude--Gemini corpus, and ChatGPT for the ChatGPT corpus.
\citet{taguchi2026} kept a written text only when two judge models confirmed that it agrees with the causal graph; the two judge models came from companies whose large language models did not generate the written text.
The Claude--Gemini corpus has \V{n.ours.causal} causal texts and \V{n.ours.noncausal} non-causal texts (\V{n.ours.claude} generated by Claude and \V{n.ours.gemini} by Gemini), and the ChatGPT corpus has \V{n.chatgpt.causal} causal texts and \V{n.chatgpt.noncausal} non-causal texts.

\subsection{Language models used to analyse the written texts}
\label{sec:models}

% para: models
% claim: M2 @9afca17b, M3
% src: sources.tsv - @185df5b5
To analyse the written texts, we used five autoregressive models, GPT-2 in four sizes (gpt2, gpt2-medium, gpt2-large and gpt2-xl)~\citep{gpt2} and Qwen3-4B-Base~\citep{qwen3}, and three masked language models, LLaDA-8B-Base~\citep{llada} and iLLaDA-8B-Base~\citep{illada}, which are masked diffusion language models, and bert-base-uncased~\citep{bert}.
None of these models generated any of the written texts.

% para: proc
% claim: M2 @9afca17b, M3
% src: ../order-intervention/block_order_pll.py main @3b728d11
% src: ../order-intervention/aoar_core.py split_into_blocks @813a51c5
For each written text, the token sequence of the written text is split into four sentence token sequences after every token whose text ends with ``.'', ``!'' or ``?''.
The four sentences have 24 ($= 4!$) arrangements.
We write an arrangement by listing the letters of the sentences in the order of the places they take: ABCD, the written arrangement, is the order of the written text, and BCDA, for example, has B at the first place and A at the fourth.
For each arrangement, $\pi$, the token sequence $x_\pi$ is made by one of the two procedures of \citet{taguchi2026}.
Procedure 2-T joins the four sentence token sequences in the order $\pi$.
Procedure 2-S decodes each sentence token sequence into a sentence character string, joins the four sentence character strings in the order $\pi$ with single spaces into the arranged sentence character string, and tokenizes it afresh.

% para: settings
% claim: M2 @9afca17b, M3, M5 @2367e613
% src: ../order-intervention/block_order_pll.py main @3b728d11
% src: ../order-intervention/pll_sigma.py scoring_text @6128c9ed
Following \citet{taguchi2026}, we used three settings, which differ in the procedure and in whether a leading space is added.
A leading space is one space added at the start of the written text and of the arranged sentence character string before tokenization.
Setting 1 uses procedure 2-T with a leading space, as \citet{sagawa2026} does; setting 2A uses procedure 2-T without a leading space; and setting 2B uses procedure 2-S without a leading space.
With a leading space, the two procedures give the same token sequence for every arrangement~\citep{taguchi2026}, and every computation in setting 1 used procedure 2-S.
We write $L$ for the number of tokens of the written text (with a leading space in setting 1).
In setting 1 and setting 2A, every $x_\pi$ has $L$ tokens, whereas in setting 2B the number of tokens of $x_\pi$ can differ from $L$~\citep{taguchi2026}.

% para: ar.calc
% claim: M2 @9afca17b
% src: ../order-intervention/pll_sigma.py CausalScorer @6393e85a
% src: blkord_perms.patch - @cb143cbf
% src: arlogp/blkord_logp.patch - @588bf0ee
% src: arlogp/rented_run_arlogp.sh - @7ed1e0de
For an autoregressive model, $\log P(x_\pi) = \sum_k \log p(x_k \mid x_{<k})$, summed over all tokens of $x_\pi$, with a fixed initial context token placed before $x_\pi$ (the BOS token of the model, or its EOS token when it has no BOS token).
In setting 1, we recomputed $\log P(x_\pi)$ for all \V{n.texts} written texts and all \V{ar.n.models} autoregressive models with the script of \citet{taguchi2026}, changed only so that it stores $\log P(x_\pi)$ for every arrangement, in single precision.

% para: ar.ab
% claim: M5 @2367e613, C22 @b0f50244
% src: R/pca24_arlogp.R main_ar @d6781777
% src: ../correction/data/runpod_ab/code/block_order_pll.py main @4ee1935f
% src: ../correction/data/runpod_ab/code/rented_run_delta_ab.sh - @5ae14f75
In setting 2A and setting 2B, we did not recompute the autoregressive models.
Instead, we used the values of $\Delta_{\mathrm{block}}(\pi)$ stored for every arrangement by the computation of \citet{taguchi2026}, where $\Delta_{\mathrm{block}}(\pi) = [\log P(x_\pi) - \log P(x_{\bar{\pi}})]/L$ and $\bar{\pi}$ is the reversed arrangement.
That computation ran the script of \citet{taguchi2026}, changed only so that it stores $\Delta_{\mathrm{block}}(\pi)$ for every arrangement, in single precision.
These values exist for all \V{set.n.models} autoregressive models for the \V{set.n.texts} written texts of the Claude--Gemini corpus and the ChatGPT corpus, and, for Qwen3-4B-Base in setting 2B, for all \V{set.n.2B.qwen} written texts.
Because only the values of $\Delta_{\mathrm{block}}(\pi)$ were stored, settings 2A and 2B enter only the analyses of these values.
For setting 1, the same computation also stored $\Delta_{\mathrm{block}}(\pi)$, and the values obtained from our recomputed $\log P(x_\pi)$ agreed with them: over all the written texts and arrangements, the median of the absolute difference was between \V{acmp.median.min} and \V{acmp.median.max} for the autoregressive models.

% para: mlm.def
% claim: M3
% src: ../order-intervention/aoar_core.py aoar_logprob @af6943f5
% src: ../order-intervention/block_sigma_fb.py sigma_fb @a138f80a
For a masked language model, the log-probability depends on the unmasking order $\omega$, the order $o_1, o_2, \ldots$ in which the positions of $x_\pi$ are unmasked.
Starting from $x_\pi$ with every token masked, the tokens are unmasked one at a time, and $\log P_\omega(x_\pi) = \sum_k \log p(x_{o_k} \mid x_{o_{<k}})$, where $x_{o_{<k}}$ are the tokens already unmasked, at the positions $o_1, \ldots, o_{k-1}$, and the other positions stay masked.
The positions are taken from left to right ($o_k = k$; left-to-right unmasking, $P_{\mathrm{l2r}}$) or from right to left (right-to-left unmasking, $P_{\mathrm{r2l}}$).
With left-to-right unmasking, each token is thus conditioned on the tokens to its left, as in an autoregressive model, while the positions to its right are present as masked tokens.
With right-to-left unmasking, each token is conditioned on the tokens to its right, and the positions to its left are masked; an autoregressive model that generates from left to right has no counterpart of this.

% para: mlm.stored
% claim: M3, M5 @2367e613
% src: ../order-intervention/block_sigma_fb.py run_one_text @eb9fbaa0
% src: ../order-intervention/order_intervention.py HFMaskedProvider @d04d2f9d
% src: ../correction/data/runpod_prefix/code/rented_run_prefix_all.sh - @ce3595ab
% src: ../correction/data/runpod_illada/code/run_illada_prefix.sh - @d83fe85a
% src: ../correction/data/runpod_illada/code/rented_run_prefix_all.sh - @3a5b01dd
We did not recompute these values: $\log P_{\mathrm{l2r}}(x_\pi)$ and $\log P_{\mathrm{r2l}}(x_\pi)$ were stored for every arrangement by the computation of \citet{taguchi2026} for the masked language models, which used setting 1 only.
That computation used bfloat16 for LLaDA-8B-Base and iLLaDA-8B-Base, and single precision for bert-base-uncased~\citep{taguchi2026}.
The tokenizer of bert-base-uncased removes the spaces before tokenization, so that its token sequences are the same in the three settings~\citep{taguchi2026}.

% para: mlm.tokens
% claim: M4 @6293bb70, C14a @f2d6835a
% src: sigblk/sigfb_tokens.patch - @023d1aea
% src: sigblk/rented_run_sigblk.sh - @32c50d23
For the per-sentence contributions (described below), we recomputed the three masked language models with the same script and in the same precisions, changed only so that it also stores, for every arrangement, the token log-probability of every token in both unmasking orders and the number of tokens of each sentence token sequence.
The recomputation covered all \V{n.texts} written texts and all \V{blk.n.models} masked language models.
The recomputed values agreed with the stored ones: over all the written texts and arrangements, the median of the absolute difference between the recomputed and the stored $\log P_{\mathrm{l2r}}(x_\pi)/L$ was \V{blk.l2r.median.bert} for bert-base-uncased, computed in single precision, and \V{blk.l2r.median.illada} and \V{blk.l2r.median.llada} for iLLaDA-8B-Base and LLaDA-8B-Base, computed in bfloat16.

\subsection{Arrangement profiles and their four parts}
\label{sec:parts}

% para: vec.ell
% claim: -
% src: R/pca24_arlogp.R read_logp @a837a649
% src: R/pca24_sigma_l2r_r2l.R extract_dirs @0898cdcd
For each written text, we divide every log-probability by $L$ and call the result the log-probability per token: $\ell(\pi) = \log P(x_\pi)/L$ for an autoregressive model, and $\ell_\omega(\pi) = \log P_\omega(x_\pi)/L$ for a masked language model, with $\omega = \mathrm{l2r}, \mathrm{r2l}$.
The same $L$ divides all 24 arrangements of a written text.
We call the 24 values of such a quantity for one written text, ordered by arrangement, its arrangement profile, and treat it as a 24-dimensional vector, written in bold: $\bm{\ell}$ has the 24 components $\ell(\pi)$, and $\bm{\ell}_\omega$ has the 24 components $\ell_\omega(\pi)$.
In general, we write an arrangement profile as $\bm{f}$ and its component for arrangement $\pi$ as $f(\pi)$; an arrangement profile may also hold weights, one for each arrangement, rather than the values of a quantity (Sections~\ref{sec:isotypic}--\ref{sec:contrasts}).
An autoregressive model thus gives one arrangement profile, $\bm{\ell}$, of 24 values, and a masked language model gives two, $\bm{\ell}_{\mathrm{l2r}}$ and $\bm{\ell}_{\mathrm{r2l}}$, of 24 values each, 48 values in all.

% para: vec.msigma
% claim: -
% src: R/pca24_identities.R data_rows @8a63f370
% src: ../order-intervention/block_sigma_fb.py sigma_fb @a138f80a
We recombine the two arrangement profiles of a masked language model according to the exchange of the unmasking order, $\omega \to \bar{\omega}$, which swaps $\mathrm{l2r}$ and $\mathrm{r2l}$.
The mean over the two unmasking orders, $\bm{m} = (\bm{\ell}_{\mathrm{l2r}} + \bm{\ell}_{\mathrm{r2l}})/2$, is unchanged by the exchange.
The difference $\bm{\sigma} = \bm{\ell}_{\mathrm{l2r}} - \bm{\ell}_{\mathrm{r2l}}$ changes sign under the exchange; its component $\sigma(\pi)$ is the quantity $\sigma(x) = [\log P_{\mathrm{l2r}}(x) - \log P_{\mathrm{r2l}}(x)]/L$ of \citet{taguchi2026} at $x = x_\pi$.
Since $\bm{\ell}_{\mathrm{l2r}} = \bm{m} + \bm{\sigma}/2$ and $\bm{\ell}_{\mathrm{r2l}} = \bm{m} - \bm{\sigma}/2$, the 24 values of $\bm{m}$ and the 24 values of $\bm{\sigma}$ together determine the 48 values of $\bm{\ell}_{\mathrm{l2r}}$ and $\bm{\ell}_{\mathrm{r2l}}$, and are determined by them.

% para: vec.delta
% claim: -
% src: R/pca24_identities.R data_rows @8a63f370
For each unmasking order, we write $\bm{\Delta}_\omega$ for the arrangement profile with the components $\Delta_\omega(\pi) = \ell_\omega(\pi) - \ell_\omega(\bar{\pi})$.
For a masked language model, \citet{taguchi2026} computed $\Delta_{\mathrm{block}}(\pi)$ with $\log P_{\mathrm{l2r}}$ in place of $\log P$, so that its arrangement profile $\bm{\Delta}_{\mathrm{block}}$ is $\bm{\Delta}_{\mathrm{l2r}}$; for an autoregressive model, $\Delta_{\mathrm{block}}(\pi) = \ell(\pi) - \ell(\bar{\pi})$ (Section~\ref{sec:models}).
$\bm{\Delta}_{\mathrm{r2l}}$ is the same difference for right-to-left unmasking, which has no counterpart in a left-to-right autoregressive model (Section~\ref{sec:models}); it is therefore not a $\bm{\Delta}_{\mathrm{block}}$.

% para: parts.sa
% claim: -
% src: R/pca24_identities.R projectors @017aeae0
For any arrangement profile $\bm{f}$, we write $\bm{f}^{\mathrm{s}}$ for its reversal-symmetric part and $\bm{f}^{\mathrm{a}}$ for its reversal-antisymmetric part, the arrangement profiles with the components $f^{\mathrm{s}}(\pi) = [f(\pi) + f(\bar{\pi})]/2$ and $f^{\mathrm{a}}(\pi) = [f(\pi) - f(\bar{\pi})]/2$, so that $\bm{f} = \bm{f}^{\mathrm{s}} + \bm{f}^{\mathrm{a}}$.
In matrix form, $\bm{f}^{\mathrm{s}} = S\bm{f}$ and $\bm{f}^{\mathrm{a}} = A\bm{f}$ with $S = (I + R)/2$ and $A = (I - R)/2$, where $I$ is the $24 \times 24$ identity matrix and $R$ is the $24 \times 24$ matrix of reversal, $(R\bm{f})(\pi) = f(\bar{\pi})$.
Reversal pairs every arrangement with a different one, so each of the two parts ranges over a 12-dimensional subspace of the 24-dimensional space of arrangement profiles.

% para: parts.four
% claim: C1 @238770ac
% src: R/pca24_identities.R projectors @017aeae0
% src: R/pca24_identities.R algebra_rows @8ab2af4d
% src: R/pca24_identities.R data_rows @8a63f370
Splitting $\bm{m}$ and $\bm{\sigma}$ in this way divides the 48 values of a masked language model into four parts, the arrangement profiles $\bm{m}^{\mathrm{s}}$, $\bm{m}^{\mathrm{a}}$, $\bm{\sigma}^{\mathrm{s}}$ and $\bm{\sigma}^{\mathrm{a}}$.
To see that the split is exact, we stack the two arrangement profiles of a masked language model into one 48-dimensional column vector; since $\bm{\ell}_{\mathrm{l2r}} = \bm{m} + \bm{\sigma}/2$ and $\bm{\ell}_{\mathrm{r2l}} = \bm{m} - \bm{\sigma}/2$,
\begin{equation}
\begin{pmatrix} \bm{\ell}_{\mathrm{l2r}} \\ \bm{\ell}_{\mathrm{r2l}} \end{pmatrix}
= \begin{pmatrix} \bm{m}^{\mathrm{s}} \\ \bm{m}^{\mathrm{s}} \end{pmatrix}
+ \begin{pmatrix} \bm{m}^{\mathrm{a}} \\ \bm{m}^{\mathrm{a}} \end{pmatrix}
+ \frac{1}{2} \begin{pmatrix} \bm{\sigma}^{\mathrm{s}} \\ -\bm{\sigma}^{\mathrm{s}} \end{pmatrix}
+ \frac{1}{2} \begin{pmatrix} \bm{\sigma}^{\mathrm{a}} \\ -\bm{\sigma}^{\mathrm{a}} \end{pmatrix}.
\label{eq:fourparts}
\end{equation}
The four terms are obtained from the left-hand side by the $48 \times 48$ matrices
\begin{equation}
P_{m\mathrm{s}} = \frac{1}{2} \begin{pmatrix} S & S \\ S & S \end{pmatrix}, \quad
P_{m\mathrm{a}} = \frac{1}{2} \begin{pmatrix} A & A \\ A & A \end{pmatrix}, \quad
P_{\sigma\mathrm{s}} = \frac{1}{2} \begin{pmatrix} S & -S \\ -S & S \end{pmatrix}, \quad
P_{\sigma\mathrm{a}} = \frac{1}{2} \begin{pmatrix} A & -A \\ -A & A \end{pmatrix},
\label{eq:projectors}
\end{equation}
in that order.
Since $S$ and $A$ are symmetric, $S^2 = S$, $A^2 = A$, $SA = 0$ and $S + A = I$, each of these matrices is a projector: it is symmetric and idempotent with trace \V{id.dim}, the product of any two of them is zero, and the four sum to the $48 \times 48$ identity matrix.
The four parts therefore range over four mutually orthogonal \V{id.dim}-dimensional subspaces of the 48-dimensional space, the images of the projectors, which together make up the whole space; for each written text, the four terms of Eq.~\eqref{eq:fourparts} are mutually orthogonal 48-dimensional vectors.
Numerically, the largest deviation from these identities was \V{id.algebra.dev}.
On the stored values of the three masked language models for all \V{id.n.texts} written texts, the 48 values rebuilt from the four terms of Eq.~\eqref{eq:fourparts} differed from the stored values by at most \V{id.recon.max} in every component, and the inner products between the four terms for a written text were at most \V{id.inner.max} in absolute value.

% para: parts.delta
% claim: C2 @031b1767
% src: R/pca24_identities.R projectors @017aeae0
% src: R/pca24_identities.R algebra_rows @8ab2af4d
% src: R/pca24_identities.R data_rows @8a63f370
Since $\Delta_\omega(\pi) = \ell_\omega(\pi) - \ell_\omega(\bar{\pi}) = 2\ell_\omega^{\mathrm{a}}(\pi)$, that is, $\bm{\Delta}_\omega = 2\bm{\ell}_\omega^{\mathrm{a}}$, the two $\bm{\Delta}_\omega$ contain only reversal-antisymmetric parts: $\bm{m}^{\mathrm{a}} = (\bm{\Delta}_{\mathrm{l2r}} + \bm{\Delta}_{\mathrm{r2l}})/4$ and $\bm{\sigma}^{\mathrm{a}} = (\bm{\Delta}_{\mathrm{l2r}} - \bm{\Delta}_{\mathrm{r2l}})/2$.
In the stacked form,
\begin{equation}
\begin{pmatrix} \bm{\Delta}_{\mathrm{l2r}} \\ \bm{\Delta}_{\mathrm{r2l}} \end{pmatrix}
= \begin{pmatrix} 2A & 0 \\ 0 & 2A \end{pmatrix}
\begin{pmatrix} \bm{\ell}_{\mathrm{l2r}} \\ \bm{\ell}_{\mathrm{r2l}} \end{pmatrix};
\label{eq:deltamap}
\end{equation}
the matrix has rank \V{id.rank} and maps the terms of $\bm{m}^{\mathrm{s}}$ and $\bm{\sigma}^{\mathrm{s}}$ in Eq.~\eqref{eq:fourparts} to zero (largest value \V{id.kernel.dev}), so no $\bm{\Delta}_\omega$ determines $\bm{m}^{\mathrm{s}}$ or $\bm{\sigma}^{\mathrm{s}}$.
On the stored values, $\bm{m}^{\mathrm{a}}$ and $(\bm{\Delta}_{\mathrm{l2r}} + \bm{\Delta}_{\mathrm{r2l}})/4$ differed by at most \V{id.ma.max} in every component, and $\bm{\sigma}^{\mathrm{a}}$ and $(\bm{\Delta}_{\mathrm{l2r}} - \bm{\Delta}_{\mathrm{r2l}})/2$ by at most \V{id.sa.max}, for all \V{id.n.texts} written texts and the three masked language models.
$\bm{\Delta}_{\mathrm{l2r}}$ also agreed with the $\bm{\Delta}_{\mathrm{block}}$ computed from the same stored values in the way of \citet{taguchi2026} to within \V{id.delta.pca.max} in every component, which comes from writing the latter to ten significant digits.

% para: parts.ar
% claim: C3
% src: -
For an autoregressive model, the same split gives $\bm{\ell} = \bm{\ell}^{\mathrm{s}} + \bm{\ell}^{\mathrm{a}}$ with $\bm{\ell}^{\mathrm{a}} = \bm{\Delta}_{\mathrm{block}}/2$.
The block-level entropy production of \citet{sagawa2026} is $L\,\Delta_{\mathrm{block}}(\mathrm{ABCD})$, the value at the written arrangement ABCD, and therefore depends only on $\bm{\ell}^{\mathrm{a}}$; the reversal-symmetric part $\bm{\ell}^{\mathrm{s}}$ does not enter it.
Table~\ref{tab:parts} lists the parts of the arrangement profiles of both kinds of model and the sections in which they are studied.

% para: tab.parts
% claim: -
% src: -
\begin{table}[t]
\centering
\caption{The parts of the arrangement profiles. For a masked language model, the exchange of the unmasking order splits $\bm{\ell}_{\mathrm{l2r}}$ and $\bm{\ell}_{\mathrm{r2l}}$ into $\bm{m}$, which is unchanged by the exchange, and $\bm{\sigma}$, which changes sign under it (rows); reversal splits each arrangement profile into its reversal-symmetric and reversal-antisymmetric parts (columns). An autoregressive model has no unmasking order, so that only reversal applies. For a masked language model, $\bm{\Delta}_{\mathrm{block}} = \bm{\Delta}_{\mathrm{l2r}} = 2\bm{m}^{\mathrm{a}} + \bm{\sigma}^{\mathrm{a}}$ mixes the two reversal-antisymmetric parts.}
\label{tab:parts}
\small
\begin{tabular}{p{4.0cm}p{5.0cm}p{5.0cm}}
\hline
 & reversal-symmetric part & reversal-antisymmetric part \\
\hline
$\bm{m} = (\bm{\ell}_{\mathrm{l2r}} + \bm{\ell}_{\mathrm{r2l}})/2$ \newline (masked language model) & $\bm{m}^{\mathrm{s}}$ \newline not determined by any $\bm{\Delta}_\omega$ \newline Section~\ref{sec:res-msym} & $\bm{m}^{\mathrm{a}} = (\bm{\Delta}_{\mathrm{l2r}} + \bm{\Delta}_{\mathrm{r2l}})/4$ \newline Section~\ref{sec:res-dirs} \\
$\bm{\sigma} = \bm{\ell}_{\mathrm{l2r}} - \bm{\ell}_{\mathrm{r2l}}$ \newline (masked language model) & $\bm{\sigma}^{\mathrm{s}}$ \newline not determined by any $\bm{\Delta}_\omega$ \newline Section~\ref{sec:res-sigma-split} & $\bm{\sigma}^{\mathrm{a}} = (\bm{\Delta}_{\mathrm{l2r}} - \bm{\Delta}_{\mathrm{r2l}})/2$ \newline Sections~\ref{sec:res-dirs-cyc} and~\ref{sec:res-sigma-ho} \\
$\bm{\ell}$ \newline (autoregressive model) & $\bm{\ell}^{\mathrm{s}}$ \newline not determined by $\bm{\Delta}_{\mathrm{block}}$ \newline Section~\ref{sec:res-ar} & $\bm{\ell}^{\mathrm{a}} = \bm{\Delta}_{\mathrm{block}}/2$ \newline Sections~\ref{sec:res-cyclic} and~\ref{sec:res-ar} \\
\hline
\end{tabular}
\end{table}

\subsection{Isotypic components and first-order contrasts}
\label{sec:isotypic}

% para: s4.def
% claim: -
% src: R/pca24_sigma_direction.R right_mat @6bcd3735
% src: R/pca24_sigma_direction.R proj_iso @471d0bc9
% src: R/pca24_sigma_direction.R - @5b43bb62
We regard an arrangement $\pi$ as the map that assigns to each place $p = 1, 2, 3, 4$ the sentence $\pi(p)$ that comes at that place; for example, the written arrangement ABCD has $\pi(1) = \mathrm{A}$, $\pi(2) = \mathrm{B}$, $\pi(3) = \mathrm{C}$ and $\pi(4) = \mathrm{D}$.
The symmetric group $S_4$, the group of all bijections of $\{1, 2, 3, 4\}$ onto itself, acts on the places: for $\tau \in S_4$, $\pi \circ \tau$ is the arrangement with $(\pi \circ \tau)(p) = \pi(\tau(p))$, which puts at place $p$ the sentence that $\pi$ puts at place $\tau(p)$.
For example, if $\pi = \mathrm{ABCD}$ and $\tau$ exchanges the first and second places, then $\pi \circ \tau = \mathrm{BACD}$.
Each $\tau$ thus defines a $24 \times 24$ matrix $R_\tau$ by $(R_\tau \bm{f})(\pi) = f(\pi \circ \tau)$, which rearranges the 24 components of an arrangement profile.
Under this action the 24-dimensional space of arrangement profiles splits into five isotypic components $V_\lambda$, labelled by the five partitions of four, $\lambda = (4)$, $(3,1)$, $(2,2)$, $(2,1,1)$ and $(1,1,1,1)$, which no relabelling mixes~\citep{diaconis1988}.
The projector onto $V_\lambda$ is $P_\lambda = (d_\lambda/24) \sum_{\tau \in S_4} \chi_\lambda(\tau) R_\tau$, where the character $\chi_\lambda(\tau)$ is a number that depends only on the cycle type of $\tau$, that is, on whether $\tau$ is the identity, one swap of two places, two swaps of two disjoint pairs of places, a three-cycle or a four-cycle; it is listed in Table~\ref{tab:isotypic}~\citep{diaconis1988}, and $d_\lambda = \chi_\lambda(e)$ is its value at the identity $e$.
Since $R_\tau$ only rearranges the components, $R_\tau^{\mathsf{T}} = R_\tau^{-1} = R_{\tau^{-1}}$, and since $\chi_\lambda(\tau^{-1}) = \chi_\lambda(\tau)$, $P_\lambda$ is symmetric; by the orthogonality relations of the characters, $P_\lambda^2 = P_\lambda$, $P_\lambda P_\mu = 0$ for $\lambda \neq \mu$, and $\sum_\lambda P_\lambda = I$~\citep{diaconis1988}.
Each $P_\lambda$ is thus an orthogonal projector, symmetric and idempotent, and the five components are mutually orthogonal.
The component $V_\lambda$ has dimension $d_\lambda^2$ (Table~\ref{tab:isotypic}).
Relabelling the sentences instead of the places gives the same five components.

% para: tab.s4
% claim: -
% src: R/pca24_sigma_direction.R - @5b43bb62
\begin{table}[t]
\centering
\caption{The isotypic components $V_\lambda$ of $S_4$ on the space of arrangement profiles: $d_\lambda$, the dimension of $V_\lambda$, the dimensions of its reversal-symmetric and reversal-antisymmetric parts, and the character $\chi_\lambda(\tau)$ for each cycle type of $\tau$; the number of $\tau$ of each cycle type is given in parentheses~\citep{diaconis1988}.}
\label{tab:isotypic}
\small
\setlength{\tabcolsep}{3pt}
\begin{tabular}{ccccc|ccccc}
\hline
 & & & \multicolumn{2}{c|}{reversal-} & \multicolumn{5}{c}{$\chi_\lambda(\tau)$ by the cycle type of $\tau$} \\
$\lambda$ & $d_\lambda$ & $\dim V_\lambda$ & symmetric & antisymmetric & identity & one swap & two swaps & three-cycle & four-cycle \\
 & & & & & $(1)$ & $(6)$ & $(3)$ & $(8)$ & $(6)$ \\
\hline
$(4)$ & $1$ & $1$ & $1$ & $0$ & $1$ & $1$ & $1$ & $1$ & $1$ \\
$(3,1)$ & $3$ & $9$ & $3$ & $6$ & $3$ & $1$ & $-1$ & $0$ & $-1$ \\
$(2,2)$ & $2$ & $4$ & $4$ & $0$ & $2$ & $0$ & $2$ & $-1$ & $0$ \\
$(2,1,1)$ & $3$ & $9$ & $3$ & $6$ & $3$ & $-1$ & $-1$ & $0$ & $1$ \\
$(1,1,1,1)$ & $1$ & $1$ & $1$ & $0$ & $1$ & $-1$ & $1$ & $1$ & $-1$ \\
\hline
\end{tabular}
\end{table}

% para: s4.meaning
% claim: -
% src: R/pca24_sigma_direction.R first_order_table @45841a17
% src: R/pca24_sigma_direction.R proj_iso @471d0bc9
The components have simple meanings~\citep{diaconis1988}.
$V_{(4)}$ consists of the constant arrangement profiles and carries the mean over the 24 arrangements.
$V_{(3,1)}$, the first-order component, is the part of an arrangement profile that is determined by which sentence comes at which place: it is fixed by the $4 \times 4$ table whose entry for sentence $i$ and place $p$ is the mean of $f(\pi)$ over the six arrangements that put sentence $i$ at place $p$, minus the mean over the 24 arrangements.
Since every sentence comes at some place and every place holds some sentence, the rows and the columns of this table sum to zero, so that it has $(4-1)^2 = 9$ free entries, the dimension of $V_{(3,1)}$.
$V_{(2,2)}$ and $V_{(2,1,1)}$, the second-order components, are what pairs of sentences at pairs of places add to the first-order component: $V_{(2,2)}$ is the part that unordered pairs add, and $V_{(2,1,1)}$ the further part that ordered pairs add.
$V_{(1,1,1,1)}$ is spanned by the arrangement profile whose component is $+1$ for the arrangements obtained from the written arrangement by an even number of swaps of two sentences and $-1$ for those obtained by an odd number.

% para: s4.rev
% claim: -
% src: R/pca24_sigma_direction.R proj_iso @471d0bc9
% src: R/pca24_identities.R projectors @017aeae0
Reversal relabels the places by $p \to 5 - p$, so the matrix $R$ of Section~\ref{sec:parts} is one of the $R_\tau$, and every $V_\lambda$ is closed under reversal.
$V_{(4)}$, $V_{(2,2)}$ and $V_{(1,1,1,1)}$ lie entirely in the reversal-symmetric subspace, whereas $V_{(3,1)}$ and $V_{(2,1,1)}$ each split into a 3-dimensional reversal-symmetric part and a 6-dimensional reversal-antisymmetric part (Table~\ref{tab:isotypic}).
Every $\bm{\Delta}_\omega$, and hence $\bm{m}^{\mathrm{a}}$ and $\bm{\sigma}^{\mathrm{a}}$ (Section~\ref{sec:parts}), therefore lies in the sum $V_{(3,1)} \oplus V_{(2,1,1)}$.

% para: s4.share
% claim: -
% src: R/pca24_sigma_direction.R iso_rows @8f4a5d47
For a quantity and a model, let $\bm{f}_t$ be the arrangement profile of written text $t$ and $\bar{\bm{f}}$ the mean of $\bm{f}_t$ over the written texts.
The variance share of a component $V_\lambda$ is $\sum_t \| P_\lambda (\bm{f}_t - \bar{\bm{f}}) \|^2 / \sum_t \| \bm{f}_t - \bar{\bm{f}} \|^2$, the fraction of the spread of the arrangement profiles around their mean that falls in that component.
The mean-difference share of a component $V_\lambda$ is $\| P_\lambda \bm{d} \|^2 / \| \bm{d} \|^2$, where $\bm{d}$ is the mean arrangement profile of the causal texts minus that of the non-causal texts.
Since the five projectors are orthogonal and sum to the identity, the five shares of each kind add up to one.

% para: fo.basis
% claim: -
% src: R/pca24_sigma_direction.R poly_rows @ae9c1db0
% src: R/pca24_sigma_direction.R - @5b43bb62
The first-order component has an orthogonal basis that can be read directly.
Let $q_1$, $q_2$ and $q_3$ be the linear, quadratic and cubic contrasts on $1, 2, 3, 4$, normalized to unit length:
\begin{equation*}
q_1 = (-3, -1, 1, 3)/\sqrt{20}, \quad q_2 = (1, -1, -1, 1)/2, \quad q_3 = (-1, 3, -3, 1)/\sqrt{20}.
\end{equation*}
For $a, b = 1, 2, 3$, the first-order contrast $\bm{\phi}_{ab}$ is the arrangement profile with the components $\phi_{ab}(\pi) = \sum_{i=1}^{4} q_a(i)\, q_b(p_\pi(i))$, where $i = 1, \ldots, 4$ stands for sentences A, B, C and D and $p_\pi(i)$ is the place of sentence $i$ in $\pi$; $q_a$ thus acts on the sentences and $q_b$ on the places.
The nine $\bm{\phi}_{ab}$ are mutually orthogonal, each has squared length $8$, and together they span $V_{(3,1)}$.
The first-order component of an arrangement profile $\bm{f}$ is therefore $\sum_{a,b} c_{ab} \bm{\phi}_{ab}$ with the coefficients $c_{ab} = \langle \bm{f}, \bm{\phi}_{ab} \rangle / 8$.

% para: fo.meaning
% claim: -
% src: R/pca24_sigma_direction.R - @5b43bb62
The contrasts over the four places have simple meanings: the quadratic one ($b = 2$) compares the two ends, the first and fourth places, with the middle, the second and third places, and is reversal-symmetric, whereas the linear and cubic ones ($b = 1, 3$) are reversal-antisymmetric.
Likewise, the quadratic contrast over sentences A--D ($a = 2$) compares the outer sentences, A and D, with the inner sentences, B and C.
A positive coefficient $c_{22}$ therefore means that $f(\pi)$ is larger, on average, when the outer sentences come at the two ends and the inner sentences in the middle.
The contrast $\phi_{11}(\pi)$ is Spearman's rank correlation between the written order of the sentences and their order in $\pi$: it is $1$ for ABCD, $-1$ for DCBA, and changes sign under reversal.
A positive coefficient $c_{11}$ therefore means that $f(\pi)$ is larger for the arrangements close to the written order than for those close to its reversal; $\bm{\phi}_{11}$ lies in the reversal-antisymmetric subspace of $V_{(3,1)}$.

\subsection{Principal component analysis}
\label{sec:pca}

% para: pca.rows
% claim: -
% src: sources.tsv - @185df5b5
% src: R/pca24_run.R extract_source @0f606d92
We ran principal component analysis (PCA) on the arrangement profiles once for each quantity, model and setting: on $\bm{\sigma}$ and on $\bm{\Delta}_{\mathrm{block}}$ ($= \bm{\Delta}_{\mathrm{l2r}}$) for each of the three masked language models, and on $\bm{\Delta}_{\mathrm{block}}$ for each of the five autoregressive models in each of settings 1, 2A and 2B.
Each PCA used the arrangement profiles of all the written texts for which the values exist (Section~\ref{sec:models}).

% para: pca.proc
% claim: -
% src: R/pca24_run.R run_pca @693f40eb
In each PCA, the arrangement profiles of the written texts are the rows of a data matrix with 24 columns, one for each arrangement.
We subtracted from each column its mean over the written texts, did not rescale the columns, and did not subtract from an arrangement profile the mean of its own 24 components.
The principal components are the eigenvectors of the covariance matrix of the columns, in decreasing order of their eigenvalues; the eigenvalue of a principal component is its variance, and we call the $k$th principal component PC$k$.
The loadings of a principal component are the 24 components of its eigenvector, normalized to unit length, that is, its weights on the 24 arrangements; the score of a written text on it is the inner product of the loadings with the arrangement profile of the written text minus the column means.
Since $\Delta_{\mathrm{block}}(\bar{\pi}) = -\Delta_{\mathrm{block}}(\pi)$, every $\bm{\Delta}_{\mathrm{block}}$ lies in the 12-dimensional reversal-antisymmetric subspace (Section~\ref{sec:parts}), so that at most $12$ principal components of $\bm{\Delta}_{\mathrm{block}}$ have nonzero variance, whereas all 24 principal components of $\bm{\sigma}$ can have nonzero variance; we count a variance as nonzero when it exceeds $10^{-10}$ times the sum of all the variances.
The sign of a principal component, which PCA leaves open, was chosen so that its loading on the written arrangement ABCD is positive, or, if that loading is smaller than $10^{-8}$ in absolute value, so that its loading of largest absolute value is positive.

% para: pca.cyc
% claim: -
% src: R/pca24_cyclic.R - @f856668b
% src: R/pca24_cyclic.R pc4_rows @e997c0d7
In the PCA of $\bm{\Delta}_{\mathrm{block}}$, we noticed that, for most models and settings, the loadings of PC4 were large and positive for the four arrangements in which the sentences follow the written order cyclically, with A coming after D (ABCD, BCDA, CDAB and DABC), and large and negative for their reversed arrangements (DCBA, ADCB, BADC and CBAD).
To look for this shape in every principal component of every quantity, model and setting, we fixed it, after running the PCA, as the cyclic pattern $\bm{\gamma}$, the arrangement profile whose component $\gamma(\pi)$ is $+1$ for the former four arrangements, $-1$ for the latter four and $0$ for the other $16$ arrangements.
For each PCA, we computed the Pearson correlation coefficient between the 24 loadings of each principal component with nonzero variance and the 24 components of $\bm{\gamma}$.
We report this correlation for PC4 and for the principal component with the largest absolute correlation; when the scores of the latter are compared between causal and non-causal texts, they are first multiplied by the sign of its correlation.

\subsection{Contrasts between arrangements, per-sentence contributions and word overlap}
\label{sec:contrasts}

% para: con.cyc
% claim: -
% src: R/pca24_cyclic.R cyclic_contrast @474bb3b3
% src: R/pca24_cyclic_dirs.R quantities @d880b70e
For any arrangement profile $\bm{f}$, the cyclic contrast is $c = \langle \bm{f}, \bm{\gamma} \rangle$, the inner product of $\bm{f}$ with the cyclic pattern (Section~\ref{sec:pca}); that is, $c$ is the sum of the values of $\bm{f}$ at ABCD, BCDA, CDAB and DABC minus the sum of its values at their reversed arrangements, DCBA, ADCB, BADC and CBAD.
In the four arrangements ABCD, BCDA, CDAB and DABC, every sentence comes at every place exactly once, and the same holds for their reversed arrangements, so that any effect of which sentence comes at which place cancels in $c$.
What remains concerns adjacent sentence pairs, where a sentence pair is two of the sentences A, B, C and D, and two sentences are adjacent when they come at consecutive places: across ABCD, BCDA, CDAB and DABC, the four orderings A followed by B, B followed by C, C followed by D and D followed by A each occur three times, and across the reversed arrangements, the opposite orderings each occur three times.
The cyclic contrast therefore measures directed adjacency, in which one sentence followed by another is distinguished from the other way round; accordingly, the cyclic pattern lies entirely in the reversal-antisymmetric subspace of $V_{(2,1,1)}$ (Section~\ref{sec:isotypic}).
For a reversal-antisymmetric arrangement profile, such as $\bm{\Delta}_{\mathrm{block}}$, $c$ is twice the sum of its values at ABCD, BCDA, CDAB and DABC.

% para: con.adj
% claim: -
% src: R/pca24_meanlogp.R adjacency_per_text @9c2d2bfe
% src: R/pca24_meanlogp.R - @34d0d9af
For a sentence pair $ij$, the adjacency effect is
\begin{equation*}
\theta_{ij}(\bm{f}) = \frac{1}{12} \sum_{\pi:\, |\pi^{-1}(i) - \pi^{-1}(j)| = 1} f(\pi) \; - \; \frac{1}{12} \sum_{\pi:\, |\pi^{-1}(i) - \pi^{-1}(j)| \ge 2} f(\pi),
\end{equation*}
where $\pi^{-1}(i)$ is the place of sentence $i$ in $\pi$: the mean of $f(\pi)$ over the $12$ arrangements in which the two sentences are adjacent minus the mean over the other $12$ arrangements.
It measures undirected adjacency: whether the two sentences are adjacent, in either order.
Of the six sentence pairs, AB, BC and CD are the consecutive pairs, which follow each other in the written order, and AC, BD and AD are the other pairs.
The consecutive-pair contrast is the mean of the adjacency effects of the consecutive pairs minus that of the other pairs,
\begin{equation*}
\kappa(\bm{f}) = \tfrac{1}{3} \bigl[ \theta_{\mathrm{AB}}(\bm{f}) + \theta_{\mathrm{BC}}(\bm{f}) + \theta_{\mathrm{CD}}(\bm{f}) \bigr] - \tfrac{1}{3} \bigl[ \theta_{\mathrm{AC}}(\bm{f}) + \theta_{\mathrm{BD}}(\bm{f}) + \theta_{\mathrm{AD}}(\bm{f}) \bigr].
\end{equation*}

% para: con.second
% claim: C17 @12772c2a
% src: R/pca24_meanlogp.R adjacency_rows @680f856e
% src: R/pca24_sigma_direction.R proj_iso @471d0bc9
% src: R/pca24_identities.R kappa_weights @c9fa18e6
% src: R/pca24_identities.R algebra_rows @8ab2af4d
An adjacency effect $\theta_{ij}(\bm{f})$ is a weighted sum of the 24 values $f(\pi)$, and its weights, taken as an arrangement profile, are reversal-symmetric and lie in $V_{(3,1)} \oplus V_{(2,2)}$.
Therefore $\theta_{ij}(\bm{\Delta}_\omega) = 0$ for any $\bm{\Delta}_\omega$, and an adjacency effect depends on $\bm{f}$ only through its first-order component and its component in $V_{(2,2)}$.
The second-order part of an adjacency effect is $\theta_{ij}(P_{(2,2)} \bm{f})$, the adjacency effect computed from $P_{(2,2)} \bm{f}$ instead of $\bm{f}$; it contains no effect of which sentence comes at which place.
In the second-order part, a sentence pair and the pair of the other two sentences have the same value, $\theta_{\mathrm{AB}}(P_{(2,2)} \bm{f}) = \theta_{\mathrm{CD}}(P_{(2,2)} \bm{f})$, $\theta_{\mathrm{BC}}(P_{(2,2)} \bm{f}) = \theta_{\mathrm{AD}}(P_{(2,2)} \bm{f})$ and $\theta_{\mathrm{AC}}(P_{(2,2)} \bm{f}) = \theta_{\mathrm{BD}}(P_{(2,2)} \bm{f})$, so that only the three ways of dividing the four sentences into two pairs are distinguished.
For the consecutive-pair contrast, the first-order part of the weights is $\bm{\phi}_{22}/18$, so that
\begin{equation*}
\kappa(\bm{f}) = \tfrac{4}{9}\, c_{22} + \kappa(P_{(2,2)} \bm{f}),
\end{equation*}
where $c_{22}$ is the coefficient of $\bm{f}$ (Section~\ref{sec:isotypic}): the consecutive-pair contrast is the sum of a first-order part, which is larger when the outer sentences A and D come at the two ends and the inner sentences B and C in the middle, and a second-order part, which depends only on which pairs are adjacent.
Numerically, the identity held to within \V{id.kappa.lim}.

% para: con.ends
% claim: -
% src: R/pca24_sigma_direction.R sentence_effects_per_text @4d3c3007
% src: R/pca24_sigma_l2r_r2l.R pos_effects @4414ff58
The ends-minus-middle effect of sentence A is
\begin{equation*}
\psi_{\mathrm{A}}(\bm{f}) = \frac{1}{12} \sum_{\pi:\, \pi^{-1}(\mathrm{A}) \in \{1, 4\}} f(\pi) \; - \; \frac{1}{12} \sum_{\pi:\, \pi^{-1}(\mathrm{A}) \in \{2, 3\}} f(\pi),
\end{equation*}
the mean of $f(\pi)$ over the $12$ arrangements in which A comes at one of the two ends minus the mean over the $12$ arrangements in which A comes in the middle.
When A comes at one of the two ends, the sentences B, C and D occupy three consecutive places; when A comes in the middle, it separates them, one on one side and two on the other.
$\psi_{\mathrm{A}}(\bm{f})$ is therefore also the mean over the arrangements in which B, C and D stay together minus the mean over those in which A splits them.
Its weights, taken as an arrangement profile, depend only on the place of A and are unchanged by reversal, which maps the two ends to each other and the middle to itself; they therefore lie in the reversal-symmetric subspace of the first-order component $V_{(3,1)}$.
Hence $\psi_{\mathrm{A}}(\bm{\Delta}_\omega) = 0$ for any $\bm{\Delta}_\omega$, and $\psi_{\mathrm{A}}(\bm{\sigma}) = \psi_{\mathrm{A}}(\bm{\sigma}^{\mathrm{s}})$.
The ends-minus-middle effect $\psi_s(\bm{f})$ of each of the other sentences $s = \mathrm{B}, \mathrm{C}, \mathrm{D}$ is defined in the same way, with A replaced by $s$.
Since every arrangement places two sentences at the ends and two in the middle, the four effects add up to zero: $\psi_{\mathrm{A}}(\bm{f}) + \psi_{\mathrm{B}}(\bm{f}) + \psi_{\mathrm{C}}(\bm{f}) + \psi_{\mathrm{D}}(\bm{f}) = 0$.

% para: con.tok
% claim: C14a @f2d6835a
% src: R/pca24_sigblk_decomp.R comp_matrix @99e70ef9
% src: R/pca24_sigblk_decomp.R effects_A @e5f860b8
% src: sigblk/sigfb_tokens.patch - @023d1aea
For a masked language model, $\log P_\omega(x_\pi)$ is the sum of the token log-probabilities of all tokens of $x_\pi$ (Section~\ref{sec:models}); we write $\log p_{\omega,k}(\pi)$ for the token log-probability of the $k$th token of $x_\pi$.
We split $x_\pi$ into four sentence token sequences by the rule of Section~\ref{sec:models}, let $\mathcal{K}_s(\pi)$ be the set of indices $k$ of the tokens of sentence $s$, and call
\begin{equation*}
\ell^{(s)}_\omega(\pi) = \frac{1}{L} \sum_{k \in \mathcal{K}_s(\pi)} \log p_{\omega,k}(\pi)
\end{equation*}
the per-sentence contribution of sentence $s$; the four per-sentence contributions add up to $\ell_\omega(\pi)$, so that $\bm{\ell}_\omega = \bm{\ell}^{(\mathrm{A})}_\omega + \bm{\ell}^{(\mathrm{B})}_\omega + \bm{\ell}^{(\mathrm{C})}_\omega + \bm{\ell}^{(\mathrm{D})}_\omega$.
Since $\psi_{\mathrm{A}}$ is linear,
\begin{equation*}
\psi_{\mathrm{A}}(\bm{\ell}_\omega) = \psi_{\mathrm{A}}(\bm{\ell}^{(\mathrm{A})}_\omega) + \bigl[ \psi_{\mathrm{A}}(\bm{\ell}^{(\mathrm{B})}_\omega) + \psi_{\mathrm{A}}(\bm{\ell}^{(\mathrm{C})}_\omega) + \psi_{\mathrm{A}}(\bm{\ell}^{(\mathrm{D})}_\omega) \bigr],
\end{equation*}
and we call the first term the part carried by the tokens of sentence A and the term in brackets the part carried by the tokens of the other sentences.
For $\bm{\sigma} = \bm{\ell}_{\mathrm{l2r}} - \bm{\ell}_{\mathrm{r2l}}$, each part is the part for left-to-right unmasking minus that for right-to-left unmasking.
On the values recomputed for the per-sentence contributions (Section~\ref{sec:models}), $\psi_{\mathrm{A}}(\bm{\ell}_{\mathrm{r2l}})$ agreed with that of the stored values: their correlation over the written texts was between \V{blk.endsA.cor.min} and \V{blk.endsA.cor.max} for the three masked language models.

% para: ov.words
% claim: -
% src: R/pca24_overlap.R split_sentences @20daa61d
% src: R/pca24_overlap.R words_of @bde3514e
% src: R/pca24_overlap.R stem_of @8666a40b
A language model might favour the arrangements in which the consecutive pairs are adjacent simply because consecutive sentences of a causal text share words, for example when the result named in one sentence is named again in the next.
To measure this without any language model, we computed the word overlap between the sentences of each written text from the written text alone.
We split the written text into four sentences after every ``.'', ``!'' or ``?'' followed by a space, and took as the set $\mathcal{W}_s$ of words of sentence $s$ the maximal runs of the letters a--z in the lower-cased sentence that have two letters or more, excluding the function words listed in Appendix~\ref{app:fw}.
We used two versions: the word forms as they are, and stemmed words, in which the first of the following endings that a word has is removed, provided that at least three letters remain: -ing; -ed; -ies, replaced by -y; -es after s, x, z, ch or sh; and -s not preceded by s.

% para: ov.contrast
% claim: -
% src: R/pca24_overlap.R jaccard @72e11cbd
% src: R/pca24_overlap.R overlap_matrix @c7ce89da
For a sentence pair $ij$, the word overlap is the Jaccard index of the two sets of words,
\begin{equation*}
J_{ij} = \frac{|\mathcal{W}_i \cap \mathcal{W}_j|}{|\mathcal{W}_i \cup \mathcal{W}_j|},
\end{equation*}
with $J_{ij} = 0$ when neither sentence has a word.
The overlap contrast of a written text is the mean word overlap of the consecutive pairs minus that of the other pairs,
\begin{equation*}
\kappa_{\mathrm{ov}} = \tfrac{1}{3} (J_{\mathrm{AB}} + J_{\mathrm{BC}} + J_{\mathrm{CD}}) - \tfrac{1}{3} (J_{\mathrm{AC}} + J_{\mathrm{BD}} + J_{\mathrm{AD}});
\end{equation*}
it has the same form as the consecutive-pair contrast $\kappa(\bm{f})$, but uses no language model.

\subsection{Statistics, and pre-specified and exploratory analyses}
\label{sec:stats}

% para: st.groups
% claim: -
% src: R/pca24_sigma_direction.R detail_rows @a9e4b156
% src: R/pca24_run.R CORPUS_SET @b6606f4c
We compared causal texts with non-causal texts over all the written texts and within each of three corpus groups: the five corpora of \citet{sagawa2026} together, the Claude--Gemini corpus and the ChatGPT corpus.
For some quantities, we also compared them within the written texts of each generating large language model, that is, of each of the five large language models of \citet{sagawa2026}, of Claude, of Gemini and of ChatGPT.

% para: st.diff
% claim: M6 @ec0b0ae5
% src: R/pca24_sigma_direction.R welch @581f1c25
% src: R/pca24_cyclic.R auc_of @2e586412
For a quantity with one value per written text, such as a contrast, an effect, a coefficient $c_{ab}$ or a score on a principal component, the causal minus non-causal difference is the mean over the causal texts minus the mean over the non-causal texts; we tested it with Welch's t-test and give its 95\% confidence interval.
The AUC of such a quantity is the probability that its value for a causal text exceeds its value for a non-causal text, with ties counted as one half; it is $1/2$ when the quantity does not separate the two kinds of written texts, and below $1/2$ when the quantity tends to be smaller for causal texts.

% para: st.boot
% claim: M6 @ec0b0ae5
% src: R/pca24_cyclic.R boot_ci @6f2be5f2
% src: R/pca24_cyclic_dirs.R boot_auc @c3341da7
% src: R/pca24_cyclic_dirs.R direction_rows @99e39df3
For the AUC of a contrast, we give a 95\% interval from a stratified bootstrap: the causal texts and the non-causal texts were resampled with replacement separately, each keeping its number of written texts, \V{st.boot.B} times, and the interval is the central 95\% of the resampled AUCs.
For the difference between two AUCs on the same written texts, such as the AUCs of the cyclic contrasts of $\bm{m}$ and of $\bm{\ell}_{\mathrm{l2r}}$, both AUCs were computed on the same resamples, and the interval is that of their difference.

% para: st.ref1
% claim: M6 @ec0b0ae5
% src: R/pca24_run.R midrank @1a5093fe
% src: R/pca24_cyclic.R settings_rows @381eb808
\citet{taguchi2026} reported the rank-biserial correlation $r$ between a quantity and the kind of written text, which is related to the AUC by $r = 2\,\mathrm{AUC} - 1$.
The quantity of \citet{taguchi2026} for a written text is the midrank of the written arrangement: the fraction of the 24 values of $\bm{\Delta}_{\mathrm{block}}$ that are smaller than the value at ABCD, with the values equal to it, including itself, counted as one half.

% para: st.lda
% claim: M6 @ec0b0ae5
% src: R/pca24_sigma_direction.R lda_fit @fbd95ab4
% src: R/pca24_sigma_direction.R lda_score @c375d880
We also separated causal texts from non-causal texts with linear discriminant analysis (LDA), fitted to $K$ numbers per written text: the $K = 24$ values of an arrangement profile, or its coordinates in an orthonormal basis of one of the $K$-dimensional subspaces listed below.
For written text $t$, let $\bm{y}_t$ be the $K$-dimensional vector of these numbers, let $\bar{\bm{y}}$ be its mean over the $n$ written texts used in fitting, and let $Y$ be the $n \times K$ matrix whose rows are $(\bm{y}_t - \bar{\bm{y}})^{\mathsf{T}}$, with the singular value decomposition
\begin{equation*}
Y = \sum_{j=1}^{K} \eta_j \bm{a}_j \bm{e}_j^{\mathsf{T}}, \qquad \eta_1 \ge \eta_2 \ge \cdots \ge \eta_K \ge 0,
\end{equation*}
where the $n$-dimensional vectors $\bm{a}_j$ are orthonormal, and so are the $K$-dimensional vectors $\bm{e}_j$.
With $k$ the number of singular values that satisfy $\eta_j^2 > 10^{-10}\, T$, where $T = \sum_t \| \bm{f}_t - \bar{\bm{f}} \|^2$ is the total sum of squares of the arrangement profiles over all the written texts compared (when the LDA is fitted to one corpus group, as described below, $T = \sum_j \eta_j^2$), let $Q = (\bm{e}_1, \ldots, \bm{e}_k)$ be the $K \times k$ matrix of the corresponding right singular vectors.
The projected numbers $\bm{v}_t = Q^{\mathsf{T}} (\bm{y}_t - \bar{\bm{y}})$ then have $k \le K$ components, one for each dimension in which the numbers vary (for the 24 values of $\bm{\Delta}_{\mathrm{block}}$, which is reversal-antisymmetric, $k = 12$).
With $\mathcal{C}$ and $\mathcal{N}$ the sets of causal and non-causal texts used in fitting, and $\bar{\bm{v}}_{\mathcal{C}}$ and $\bar{\bm{v}}_{\mathcal{N}}$ the means of $\bm{v}_t$ over them, the $k$-dimensional vector $\bm{u} = \bar{\bm{v}}_{\mathcal{C}} - \bar{\bm{v}}_{\mathcal{N}}$ and the $k \times k$ pooled within-group covariance matrix
\begin{equation*}
W = \frac{1}{n - 2} \Bigl[ \sum_{t \in \mathcal{C}} (\bm{v}_t - \bar{\bm{v}}_{\mathcal{C}})(\bm{v}_t - \bar{\bm{v}}_{\mathcal{C}})^{\mathsf{T}} + \sum_{t \in \mathcal{N}} (\bm{v}_t - \bar{\bm{v}}_{\mathcal{N}})(\bm{v}_t - \bar{\bm{v}}_{\mathcal{N}})^{\mathsf{T}} \Bigr]
\end{equation*}
give the $k$-dimensional weight vector of the LDA, $\bm{w} = W^{-1}\bm{u}$, and the score of written text $t$,
\begin{equation*}
g_t = \bm{w}^{\mathsf{T}} \bm{v}_t,
\end{equation*}
whose mean over the causal texts exceeds that over the non-causal texts by $\bm{w}^{\mathsf{T}}\bm{u} = D^2$, where $D = (\bm{u}^{\mathsf{T}} W^{-1} \bm{u})^{1/2}$ is the Mahalanobis distance between the two group means.
When $K = 1$, as for $V_{(4)}$ and $V_{(1,1,1,1)}$, $Q = \pm 1$ and the score is $g_t = (\delta/W)(y_t - \bar{y})$, where $y_t$ is the single coordinate and $\delta = \bar{y}_{\mathcal{C}} - \bar{y}_{\mathcal{N}}$ is the difference of its means over $\mathcal{C}$ and $\mathcal{N}$; fitting the LDA then only decides the sign of $\delta$, so that the AUC of the scores is that of $y_t$ or of $-y_t$, and $D = |\delta|/W^{1/2}$ is the difference of the two group means divided by the pooled within-group standard deviation.

% para: st.cv
% claim: M6 @ec0b0ae5
% src: R/pca24_sigma_direction.R lda_cv_auc @a4773939
The cross-validated AUC of an LDA is the AUC of the scores of written texts that were not used in fitting it.
The written texts were divided at random into \V{st.folds} folds, with the causal texts and the non-causal texts each spread as evenly as possible over the folds; each fold was left out in turn, the LDA was fitted to the other written texts, and the left-out written texts were scored.
The AUC of the scores $g_t$ so obtained for all written texts was averaged over \V{st.reps} such divisions.

% para: st.sub
% claim: -
% src: R/pca24_sigma_direction.R iso_rows @8f4a5d47
% src: R/pca24_sigma_direction.R - @5b43bb62
The subspaces used for the LDA are each isotypic component $V_\lambda$ alone ($V_\lambda$ only), unless the arrangement profiles have no variance in $V_\lambda$; the sum of the other four components ($V_\lambda$ removed); the reversal-symmetric subspace; the 11-dimensional subspace orthogonal to $V_{(4)}$ within it, which leaves out the mean over the 24 arrangements; and the reversal-antisymmetric subspace.
Their orthogonal projectors are $P_\lambda$, $I - P_\lambda$, $S$, $S - P_{(4)}$ and $A$: $S$ and $A$ are symmetric and idempotent (Section~\ref{sec:parts}), and $S - P_{(4)}$ is an orthogonal projector because $V_{(4)}$, which consists of the constant arrangement profiles, lies in the reversal-symmetric subspace.
An orthogonal projector $P$ onto a $K$-dimensional subspace has only the eigenvalues $1$ and $0$, the eigenvalue $1$ with multiplicity $K$, and since $P$ is symmetric, it has $K$ orthonormal eigenvectors with eigenvalue $1$, which form an orthonormal basis $\bm{b}_1, \ldots, \bm{b}_K$ of the subspace:
\begin{equation*}
P \bm{b}_j = \bm{b}_j, \qquad \langle \bm{b}_i, \bm{b}_j \rangle = \delta_{ij} \qquad (i, j = 1, \ldots, K).
\end{equation*}
We computed them by the eigendecomposition of $P$ for each subspace except the sum of four components, whose basis consists of the basis vectors of those four components, orthonormal because the components are mutually orthogonal.
The coordinates of an arrangement profile $\bm{f}$ in the subspace are the $K$ inner products $\langle \bm{f}, \bm{b}_j \rangle$.
Another orthonormal basis of the same subspace changes the coordinates by an orthogonal matrix, which leaves $k$, $D$ and the scores $g_t$ of the LDA unchanged, so that the results do not depend on the choice of the basis.

% para: st.cross
% claim: M6 @ec0b0ae5
% src: R/pca24_sigma_direction.R detail_rows @a9e4b156
In the cross-group evaluation, the LDA was fitted to the written texts of one corpus group, the corpora of \citet{sagawa2026} or the Claude--Gemini corpus, and its scores were used, unchanged, on each of the other corpus groups; we give the AUC there and the $p$-value of the one-sided Wilcoxon rank-sum test of whether the scores of the causal texts are larger.

% para: st.len
% claim: -
% src: R/pca24_sigma_direction.R detail_rows @a9e4b156
To see whether the ends-minus-middle effect of sentence A in $\bm{\sigma}$ depends on the length of A, we fitted, for each masked language model and over all written texts, the least-squares regression
\begin{equation*}
\psi_{\mathrm{A}}(\bm{\sigma}_t) = \alpha_{g(t)} + \beta_{\mathrm{causal}}\, \xi_t + \beta_{\mathrm{length}}\, \rho_t + \varepsilon_t,
\end{equation*}
where $\bm{\sigma}_t$ is $\bm{\sigma}$ of written text $t$, $\alpha_{g(t)}$ is an intercept for the corpus group $g(t)$ of written text $t$, $\xi_t$ is $1$ for causal texts and $0$ for non-causal texts, and $\rho_t$ is the relative length of A,
\begin{equation*}
\rho_t = \frac{N_{t,\mathrm{A}}}{(N_{t,\mathrm{A}} + N_{t,\mathrm{B}} + N_{t,\mathrm{C}} + N_{t,\mathrm{D}})/4},
\end{equation*}
with $N_{t,s}$ the number of words of sentence $s$ of written text $t$; the written text is split into sentences as in Section~\ref{sec:contrasts}, and the words are the strings separated by spaces.
We give the $t$-value of $\beta_{\mathrm{causal}}$.

% para: st.ov
% claim: -
% src: R/pca24_overlap.R versus_rows @173696c7
For a contrast $h_t$ of written text $t$ computed with a language model, such as the consecutive-pair contrast $\kappa(\bm{m}_t)$ of $\bm{m}$ of written text $t$, we fitted over all written texts the least-squares regression
\begin{equation*}
h_t = \mu_{g(t)} + \nu_{g(t)}\, \kappa_{\mathrm{ov},t} + \varepsilon_t,
\end{equation*}
with an intercept $\mu_g$ and a slope $\nu_g$ for each corpus group $g$, where $\kappa_{\mathrm{ov},t}$ is the overlap contrast of written text $t$; the AUC with the overlap contrast regressed out is the AUC of the residuals $\hat{\varepsilon}_t$.
We also fitted, within each set of written texts compared, the logistic regression
\begin{equation*}
\log \frac{\Pr(\xi_t = 1)}{\Pr(\xi_t = 0)} = \zeta_0 + \zeta_h\, \tilde{h}_t + \zeta_{\mathrm{ov}}\, \tilde{\kappa}_{\mathrm{ov},t},
\end{equation*}
where a tilde denotes standardization to zero mean and unit variance within that set, and $\zeta_0$ is replaced by an intercept $\zeta_{g(t)}$ for each corpus group when all written texts are used; we give the $z$-values of $\zeta_h$ and $\zeta_{\mathrm{ov}}$.

% para: st.prereg
% claim: M7
% src: -
We call an analysis a pre-specified analysis when its procedure and its contrasts were fixed before its results were seen, and an exploratory analysis when they were chosen after its results were seen.
The pre-specified analyses are the following, where $\bm{f}$ is $\bm{m}$ or $\bm{\ell}$ of an autoregressive model:
\begin{itemize}
\item the LDA of $\bm{f}$ on the coordinates in each $V_\lambda$ ($V_\lambda$ only and $V_\lambda$ removed), in the reversal-symmetric subspace and the 11-dimensional subspace orthogonal to $V_{(4)}$ within it, and in the reversal-antisymmetric subspace, with the cross-group evaluation;
\item the consecutive-pair contrast $\kappa(\bm{f})$, the same contrast $\kappa(P_{(2,2)} \bm{f})$ of the second-order part, and the coefficients $c_{ab}$ of $\bm{m}$;
\item the cyclic contrasts $\langle \bm{\ell}_{\mathrm{l2r}}, \bm{\gamma} \rangle$, $\langle \bm{\ell}_{\mathrm{r2l}}, \bm{\gamma} \rangle$, $\langle \bm{\sigma}, \bm{\gamma} \rangle$ and $\langle \bm{m}, \bm{\gamma} \rangle$, and the difference between the AUCs of $\langle \bm{m}, \bm{\gamma} \rangle$ and $\langle \bm{\ell}_{\mathrm{l2r}}, \bm{\gamma} \rangle$, computed after $\bm{\gamma}$ had been fixed;
\item the split of $\psi_{\mathrm{A}}(\bm{\ell}_\omega)$ into the part carried by the tokens of sentence A and the part carried by the tokens of the other sentences.
\end{itemize}
The exploratory analyses are the following:
\begin{itemize}
\item the PCA of $\bm{\sigma}$ and of $\bm{\Delta}_{\mathrm{block}}$, the cyclic pattern $\bm{\gamma}$ read off from it, and the cyclic contrast $\langle \bm{\Delta}_{\mathrm{block}}, \bm{\gamma} \rangle$ in every model and setting;
\item the LDA of $\bm{\sigma}$ and of $\bm{\Delta}_{\mathrm{block}}$ on the coordinates in each $V_\lambda$, and of $\bm{\sigma}$ in the reversal-symmetric subspace, the 11-dimensional subspace orthogonal to $V_{(4)}$ within it and the reversal-antisymmetric subspace, with the cross-group evaluation;
\item $\psi_{\mathrm{A}}(\bm{\sigma})$, $\psi_{\mathrm{B}}(\bm{\sigma})$, $\psi_{\mathrm{C}}(\bm{\sigma})$, $\psi_{\mathrm{D}}(\bm{\sigma})$, $\psi_{\mathrm{A}}(\bm{\ell}_{\mathrm{l2r}})$ and $\psi_{\mathrm{A}}(\bm{\ell}_{\mathrm{r2l}})$, the regression of $\psi_{\mathrm{A}}(\bm{\sigma}_t)$ that includes the relative length of A, and the sizes of the two parts of $\psi_{\mathrm{A}}(\bm{\sigma})$;
\item $\kappa(\bm{\sigma})$ and $\kappa(\bm{\ell}_{\mathrm{l2r}})$, and the choice of $c_{11}$ and $c_{22}$ among the coefficients $c_{ab}$ of $\bm{m}$;
\item the word overlap $J_{ij}$, the overlap contrast $\kappa_{\mathrm{ov}}$ and the regressions that include it.
\end{itemize}
The results of the pre-specified analyses that Section~\ref{sec:results} does not discuss, such as the LDA on each $V_\lambda$ of $\bm{m}$ and of $\bm{\ell}$, are in the output files distributed with the code.
We did not correct the $p$-values for multiple comparisons, and we mark each result in Section~\ref{sec:results} as pre-specified or exploratory.

% sec_results.tex -- 3 結果 (paper/outline.md)
% 3.1 C5-C7   3.2 C8   3.3 C9-C10   3.4 C11-C14a   3.5 C15-C18   3.6 C19-C22   3.7 C23   3.8 C24-C28
\section{Results}
\label{sec:results}

\subsection{The PCA of \texorpdfstring{$\bm{\Delta}_{\mathrm{block}}$}{Delta block} and the cyclic contrast}
\label{sec:res-cyclic}

% para: res.pc4
% claim: C5 @f5ff35ad
The cyclic pattern $\bm{\gamma}$, read off the loadings of PC4 of $\bm{\Delta}_{\mathrm{block}}$ (Section~\ref{sec:pca}), describes PC4 in almost every model and setting (exploratory).
For the five autoregressive models in each of settings 1, 2A and 2B and for LLaDA-8B-Base and iLLaDA-8B-Base, the correlation between the loadings of PC4 and $\bm{\gamma}$ was between \V{pc4.cor.min} and \V{pc4.cor.max}, and PC4 was the principal component with the largest absolute correlation.
There were two exceptions.
For gpt2, gpt2-medium and gpt2-large in setting 2B, the correlation for PC4 was between \V{pc4.cor.2B.min} and \V{pc4.cor.2B.max}, and $\bm{\gamma}$ appeared instead in PC\V{pc4.best.2B}, with correlations between \V{pc4.best.2B.cor.min} and \V{pc4.best.2B.cor.max}.
For bert-base-uncased, the correlation for PC4 was \V{pc4.cor.bert}, and $\bm{\gamma}$ appeared in PC\V{pc4.best.bert}, with a correlation of \V{pc4.best.bert.cor}.

% para: res.cyc
% claim: C6 @859fe687
The cyclic contrast $\langle \bm{\Delta}_{\mathrm{block}}, \bm{\gamma} \rangle$ separated causal texts from non-causal texts over all the written texts in setting 1 (Table~\ref{tab:cyclic}; exploratory, since $\bm{\gamma}$ was chosen after the PCA).
Its AUC was between \V{cyc.auc.ar.min} and \V{cyc.auc.ar.max} for the five autoregressive models, \V{cyc.auc.LLaDA} for LLaDA-8B-Base and \V{cyc.auc.iLLaDA} for iLLaDA-8B-Base, but only \V{cyc.auc.bert} for bert-base-uncased.
All eight 95\% intervals lie above $1/2$; the lowest lower end, \V{cyc.lo.min}, is that of bert-base-uncased.

% para: tab.cyc
% claim: C6 @859fe687
\begin{table}[t]
\centering
\caption{AUC of the cyclic contrast $\langle \bm{\Delta}_{\mathrm{block}}, \bm{\gamma} \rangle$ over all the written texts in setting 1, with the 95\% interval from the stratified bootstrap (Section~\ref{sec:stats}). For the masked language models, $\bm{\Delta}_{\mathrm{block}} = \bm{\Delta}_{\mathrm{l2r}}$.}
\label{tab:cyclic}
\begin{tabular}{lcc}
\hline
Model & AUC & 95\% interval \\
\hline
gpt2 & \V{cyc.auc.gpt2} & \V{cyc.lo.gpt2}--\V{cyc.hi.gpt2} \\
gpt2-medium & \V{cyc.auc.gpt2-medium} & \V{cyc.lo.gpt2-medium}--\V{cyc.hi.gpt2-medium} \\
gpt2-large & \V{cyc.auc.gpt2-large} & \V{cyc.lo.gpt2-large}--\V{cyc.hi.gpt2-large} \\
gpt2-xl & \V{cyc.auc.gpt2-xl} & \V{cyc.lo.gpt2-xl}--\V{cyc.hi.gpt2-xl} \\
Qwen3-4B-Base & \V{cyc.auc.Qwen3-4B} & \V{cyc.lo.Qwen3-4B}--\V{cyc.hi.Qwen3-4B} \\
LLaDA-8B-Base & \V{cyc.auc.LLaDA} & \V{cyc.lo.LLaDA}--\V{cyc.hi.LLaDA} \\
iLLaDA-8B-Base & \V{cyc.auc.iLLaDA} & \V{cyc.lo.iLLaDA}--\V{cyc.hi.iLLaDA} \\
bert-base-uncased & \V{cyc.auc.bert} & \V{cyc.lo.bert}--\V{cyc.hi.bert} \\
\hline
\end{tabular}
\end{table}

% para: res.set
% claim: C7 @0dc27f5b
On the \V{set.n.texts} written texts of the Claude--Gemini corpus and the ChatGPT corpus, the AUC of the cyclic contrast of each autoregressive model changed little between settings 1, 2A and 2B (exploratory).
Within each model and corpus group, the largest difference between the three settings was \V{set.spread.max}, for Qwen3-4B-Base on the ChatGPT corpus, and the difference was at most \V{set.spread.over.halfwidth} times the half-width of the narrowest of the three 95\% intervals.
In contrast, the quantity of \citet{taguchi2026}, the midrank of the written arrangement (Section~\ref{sec:stats}), changed with the setting.
Over the five models and the two corpus groups, its median over the non-causal texts minus $1/2$ was between \V{set.mid.1.min} and \V{set.mid.1.max} in setting 1 but between \V{set.mid.2A.min} and \V{set.mid.2A.max} in setting 2A, so that in setting 2A the value of $\bm{\Delta}_{\mathrm{block}}$ at the written arrangement exceeded most of its other values even for non-causal texts.

\subsection{Which isotypic components separate the written texts}
\label{sec:res-iso}

% para: res.iso.delta
% claim: C8 @8b1f5f7b
Since $\bm{\Delta}_{\mathrm{block}}$ is reversal-antisymmetric, it has components only in the reversal-antisymmetric subspaces of $V_{(3,1)}$ and $V_{(2,1,1)}$, each 6-dimensional (Table~\ref{tab:isotypic}).
For the five autoregressive models in setting 1 and the three masked language models, the variance share of $V_{(3,1)}$ was between \V{iso.delta.var31.min} and \V{iso.delta.var31.max} and its mean-difference share between \V{iso.delta.d31.min} and \V{iso.delta.d31.max}, but $V_{(3,1)}$ separated causal texts from non-causal texts less well than $V_{(2,1,1)}$ (Table~\ref{tab:iso-delta}; exploratory).
For Qwen3-4B-Base, for example, the cross-validated AUC was \V{iso.31.cv.Qwen3-4B} with $V_{(3,1)}$ only and \V{iso.211.cv.Qwen3-4B} with $V_{(2,1,1)}$ only, against \V{iso.full.cv.Qwen3-4B} with all 24 values.
Both $D$ and the cross-validated AUC were larger with $V_{(2,1,1)}$ only than with $V_{(3,1)}$ only for \V{iso.delta.211gt31.n} of the \V{iso.delta.n} models, all except bert-base-uncased.
Since the cyclic pattern $\bm{\gamma}$ lies in $V_{(2,1,1)}$ (Section~\ref{sec:contrasts}), this agrees with Section~\ref{sec:res-cyclic}.

% para: tab.iso
% claim: C8 @8b1f5f7b
\begin{table}[t]
\centering
\caption{Isotypic components of $\bm{\Delta}_{\mathrm{block}}$ in setting 1: the variance share and the mean-difference share of $V_{(3,1)}$ (those of $V_{(2,1,1)}$ are the remainders to one), the Mahalanobis distance $D$ and the cross-validated AUC of the LDA on $V_{(3,1)}$ only and on $V_{(2,1,1)}$ only, and the cross-validated AUC of the LDA on all 24 values (Section~\ref{sec:stats}). For the masked language models, $\bm{\Delta}_{\mathrm{block}} = \bm{\Delta}_{\mathrm{l2r}}$.}
\label{tab:iso-delta}
\small
\setlength{\tabcolsep}{4pt}
\begin{tabular}{lccccccc}
\hline
 & \multicolumn{2}{c}{share of $V_{(3,1)}$} & \multicolumn{2}{c}{$D$} & \multicolumn{3}{c}{cross-validated AUC} \\
Model & variance & mean difference & $V_{(3,1)}$ & $V_{(2,1,1)}$ & $V_{(3,1)}$ & $V_{(2,1,1)}$ & all \\
\hline
gpt2 & \V{iso.t3.gpt2.var31} & \V{iso.t3.gpt2.d31} & \V{iso.t3.gpt2.D31} & \V{iso.t3.gpt2.D211} & \V{iso.t3.gpt2.cv31} & \V{iso.t3.gpt2.cv211} & \V{iso.t3.gpt2.cvfull} \\
gpt2-medium & \V{iso.t3.gpt2-medium.var31} & \V{iso.t3.gpt2-medium.d31} & \V{iso.t3.gpt2-medium.D31} & \V{iso.t3.gpt2-medium.D211} & \V{iso.t3.gpt2-medium.cv31} & \V{iso.t3.gpt2-medium.cv211} & \V{iso.t3.gpt2-medium.cvfull} \\
gpt2-large & \V{iso.t3.gpt2-large.var31} & \V{iso.t3.gpt2-large.d31} & \V{iso.t3.gpt2-large.D31} & \V{iso.t3.gpt2-large.D211} & \V{iso.t3.gpt2-large.cv31} & \V{iso.t3.gpt2-large.cv211} & \V{iso.t3.gpt2-large.cvfull} \\
gpt2-xl & \V{iso.t3.gpt2-xl.var31} & \V{iso.t3.gpt2-xl.d31} & \V{iso.t3.gpt2-xl.D31} & \V{iso.t3.gpt2-xl.D211} & \V{iso.t3.gpt2-xl.cv31} & \V{iso.t3.gpt2-xl.cv211} & \V{iso.t3.gpt2-xl.cvfull} \\
Qwen3-4B-Base & \V{iso.t3.Qwen3-4B.var31} & \V{iso.t3.Qwen3-4B.d31} & \V{iso.t3.Qwen3-4B.D31} & \V{iso.t3.Qwen3-4B.D211} & \V{iso.t3.Qwen3-4B.cv31} & \V{iso.t3.Qwen3-4B.cv211} & \V{iso.t3.Qwen3-4B.cvfull} \\
LLaDA-8B-Base & \V{iso.t3.LLaDA.var31} & \V{iso.t3.LLaDA.d31} & \V{iso.t3.LLaDA.D31} & \V{iso.t3.LLaDA.D211} & \V{iso.t3.LLaDA.cv31} & \V{iso.t3.LLaDA.cv211} & \V{iso.t3.LLaDA.cvfull} \\
iLLaDA-8B-Base & \V{iso.t3.iLLaDA.var31} & \V{iso.t3.iLLaDA.d31} & \V{iso.t3.iLLaDA.D31} & \V{iso.t3.iLLaDA.D211} & \V{iso.t3.iLLaDA.cv31} & \V{iso.t3.iLLaDA.cv211} & \V{iso.t3.iLLaDA.cvfull} \\
bert-base-uncased & \V{iso.t3.bert.var31} & \V{iso.t3.bert.d31} & \V{iso.t3.bert.D31} & \V{iso.t3.bert.D211} & \V{iso.t3.bert.cv31} & \V{iso.t3.bert.cv211} & \V{iso.t3.bert.cvfull} \\
\hline
\end{tabular}
\end{table}

% para: res.iso.sigma
% claim: C8 @8b1f5f7b
For $\bm{\sigma}$ of the three masked language models, the mean difference between causal and non-causal texts lay mostly in $V_{(4)}$, the mean over the 24 arrangements, and in $V_{(3,1)}$: the sum of the mean-difference shares of the two components was at least \V{iso.sigma.dshare.4.31.min} (Table~\ref{tab:iso-sigma}; exploratory).
These components, however, separated causal texts from non-causal texts only moderately: the cross-validated AUC with $V_{(4)}$ or $V_{(3,1)}$ alone was at most \V{iso.sigma.cv.4.31.max}.
Of the single components, $V_{(4)}$ or $V_{(3,1)}$ gave the largest cross-validated AUC for all \V{iso.sigma.best.n} masked language models, although for iLLaDA-8B-Base $V_{(2,1,1)}$ alone gave nearly the same value, \V{iso.sigma.211.cv.illada}, as $V_{(3,1)}$ alone, \V{iso.sigma.31.cv.illada}.

% para: tab.iso.sigma
% claim: C8 @8b1f5f7b
\begin{table}[t]
\centering
\caption{Isotypic components of $\bm{\sigma}$: for each component $V_\lambda$ and each masked language model, the mean-difference share and the cross-validated AUC of the LDA on $V_\lambda$ only; the last row gives the cross-validated AUC of the LDA on all 24 values (Section~\ref{sec:stats}). $V_{(4)}$ and $V_{(1,1,1,1)}$ are one-dimensional, so that for them the LDA only decides whether the single coordinate or its negative is used as the score.}
\label{tab:iso-sigma}
\small
\setlength{\tabcolsep}{4pt}
\begin{tabular}{lcccccc}
\hline
 & \multicolumn{2}{c}{LLaDA-8B-Base} & \multicolumn{2}{c}{iLLaDA-8B-Base} & \multicolumn{2}{c}{bert-base-uncased} \\
Component & share & AUC & share & AUC & share & AUC \\
\hline
$V_{(4)}$ & \V{iso.t4.LLaDA.4.d} & \V{iso.t4.LLaDA.4.cv} & \V{iso.t4.iLLaDA.4.d} & \V{iso.t4.iLLaDA.4.cv} & \V{iso.t4.bert.4.d} & \V{iso.t4.bert.4.cv} \\
$V_{(3,1)}$ & \V{iso.t4.LLaDA.31.d} & \V{iso.t4.LLaDA.31.cv} & \V{iso.t4.iLLaDA.31.d} & \V{iso.t4.iLLaDA.31.cv} & \V{iso.t4.bert.31.d} & \V{iso.t4.bert.31.cv} \\
$V_{(2,2)}$ & \V{iso.t4.LLaDA.22.d} & \V{iso.t4.LLaDA.22.cv} & \V{iso.t4.iLLaDA.22.d} & \V{iso.t4.iLLaDA.22.cv} & \V{iso.t4.bert.22.d} & \V{iso.t4.bert.22.cv} \\
$V_{(2,1,1)}$ & \V{iso.t4.LLaDA.211.d} & \V{iso.t4.LLaDA.211.cv} & \V{iso.t4.iLLaDA.211.d} & \V{iso.t4.iLLaDA.211.cv} & \V{iso.t4.bert.211.d} & \V{iso.t4.bert.211.cv} \\
$V_{(1,1,1,1)}$ & \V{iso.t4.LLaDA.1111.d} & \V{iso.t4.LLaDA.1111.cv} & \V{iso.t4.iLLaDA.1111.d} & \V{iso.t4.iLLaDA.1111.cv} & \V{iso.t4.bert.1111.d} & \V{iso.t4.bert.1111.cv} \\
\hline
all 24 values & --- & \V{iso.t4.LLaDA.full} & --- & \V{iso.t4.iLLaDA.full} & --- & \V{iso.t4.bert.full} \\
\hline
\end{tabular}
\end{table}

\subsection{The cyclic contrast and closeness to the written order}
\label{sec:res-dirs}

\subsubsection{The cyclic contrast in the two unmasking orders}
\label{sec:res-dirs-cyc}

% para: res.dir
% claim: C9 @4a9a80f7
For LLaDA-8B-Base and iLLaDA-8B-Base, the cyclic contrast separated causal texts from non-causal texts in both unmasking orders (Table~\ref{tab:dirs}; pre-specified, since $\bm{\gamma}$ had been fixed before this comparison).
The AUC of $\langle \bm{\ell}_{\mathrm{l2r}}, \bm{\gamma} \rangle$ was \V{cbd.auc.llada.l2r} and \V{cbd.auc.illada.l2r}, and that of $\langle \bm{\ell}_{\mathrm{r2l}}, \bm{\gamma} \rangle$ was \V{cbd.auc.llada.r2l} and \V{cbd.auc.illada.r2l}, for LLaDA-8B-Base and iLLaDA-8B-Base respectively.
The two cyclic contrasts were also of nearly the same size: for LLaDA-8B-Base, the mean of $\langle \bm{\ell}_{\mathrm{l2r}}, \bm{\gamma} \rangle$ over the causal texts was \V{cbd.meancausal.llada.l2r} and that of $\langle \bm{\ell}_{\mathrm{r2l}}, \bm{\gamma} \rangle$ was \V{cbd.meancausal.llada.r2l}, against \V{cbd.t5.llada.l2r.mn} and \V{cbd.t5.llada.r2l.mn} over the non-causal texts, all in units of the log-probability per token.
Since $\bm{\sigma} = \bm{\ell}_{\mathrm{l2r}} - \bm{\ell}_{\mathrm{r2l}}$, its cyclic contrast $\langle \bm{\sigma}, \bm{\gamma} \rangle = \langle \bm{\ell}_{\mathrm{l2r}}, \bm{\gamma} \rangle - \langle \bm{\ell}_{\mathrm{r2l}}, \bm{\gamma} \rangle$ largely cancels: the AUC of $\langle \bm{\sigma}, \bm{\gamma} \rangle$ was only \V{cbd.auc.llada.sigma} for LLaDA-8B-Base and \V{cbd.auc.illada.sigma} for iLLaDA-8B-Base.

% para: tab.dirs
% claim: C9 @4a9a80f7
\begin{table}[t]
\centering
\caption{The cyclic contrast of $\bm{\ell}_{\mathrm{l2r}}$, $\bm{\ell}_{\mathrm{r2l}}$, $\bm{\sigma}$ and $\bm{m}$ over all the written texts: the AUC with the 95\% interval from the stratified bootstrap (Section~\ref{sec:stats}), and the means over the causal texts and over the non-causal texts.}
\label{tab:dirs}
\begin{tabular}{lcccc}
\hline
 & AUC & 95\% interval & mean, causal & mean, non-causal \\
\hline
\multicolumn{5}{l}{LLaDA-8B-Base} \\
\quad $\langle \bm{\ell}_{\mathrm{l2r}}, \bm{\gamma} \rangle$ & \V{cbd.auc.llada.l2r} & \V{cbd.t5.llada.l2r.lo}--\V{cbd.t5.llada.l2r.hi} & \V{cbd.t5.llada.l2r.mc} & \V{cbd.t5.llada.l2r.mn} \\
\quad $\langle \bm{\ell}_{\mathrm{r2l}}, \bm{\gamma} \rangle$ & \V{cbd.auc.llada.r2l} & \V{cbd.t5.llada.r2l.lo}--\V{cbd.t5.llada.r2l.hi} & \V{cbd.t5.llada.r2l.mc} & \V{cbd.t5.llada.r2l.mn} \\
\quad $\langle \bm{\sigma}, \bm{\gamma} \rangle$ & \V{cbd.auc.llada.sigma} & \V{cbd.t5.llada.sigma.lo}--\V{cbd.t5.llada.sigma.hi} & \V{cbd.t5.llada.sigma.mc} & \V{cbd.t5.llada.sigma.mn} \\
\quad $\langle \bm{m}, \bm{\gamma} \rangle$ & \V{cbd.auc.llada.mean} & \V{cbd.t5.llada.mean.lo}--\V{cbd.t5.llada.mean.hi} & \V{cbd.t5.llada.mean.mc} & \V{cbd.t5.llada.mean.mn} \\
\multicolumn{5}{l}{iLLaDA-8B-Base} \\
\quad $\langle \bm{\ell}_{\mathrm{l2r}}, \bm{\gamma} \rangle$ & \V{cbd.auc.illada.l2r} & \V{cbd.t5.illada.l2r.lo}--\V{cbd.t5.illada.l2r.hi} & \V{cbd.t5.illada.l2r.mc} & \V{cbd.t5.illada.l2r.mn} \\
\quad $\langle \bm{\ell}_{\mathrm{r2l}}, \bm{\gamma} \rangle$ & \V{cbd.auc.illada.r2l} & \V{cbd.t5.illada.r2l.lo}--\V{cbd.t5.illada.r2l.hi} & \V{cbd.t5.illada.r2l.mc} & \V{cbd.t5.illada.r2l.mn} \\
\quad $\langle \bm{\sigma}, \bm{\gamma} \rangle$ & \V{cbd.auc.illada.sigma} & \V{cbd.t5.illada.sigma.lo}--\V{cbd.t5.illada.sigma.hi} & \V{cbd.t5.illada.sigma.mc} & \V{cbd.t5.illada.sigma.mn} \\
\quad $\langle \bm{m}, \bm{\gamma} \rangle$ & \V{cbd.auc.illada.mean} & \V{cbd.t5.illada.mean.lo}--\V{cbd.t5.illada.mean.hi} & \V{cbd.t5.illada.mean.mc} & \V{cbd.t5.illada.mean.mn} \\
\hline
\end{tabular}
\end{table}

% para: res.spca
% claim: C9a @e020cd43
The PCA of $\bm{\sigma}$ shows the same (exploratory).
For the three masked language models, PC1 accounted for \V{spca.pc1.pct.min}\% to \V{spca.pc1.pct.max}\% of the variance, and its loadings were nearly constant, so that PC1 points along $V_{(4)}$: the cosine between the loadings and the constant arrangement profile was \V{spca.pc1.const.LLaDA}, \V{spca.pc1.const.iLLaDA} and \V{spca.pc1.const.bert} for LLaDA-8B-Base, iLLaDA-8B-Base and bert-base-uncased.
The correlation between the loadings of PC4 and $\bm{\gamma}$ was at most \V{spca.pc4.cor.max} in absolute value.
The principal component closest to $\bm{\gamma}$ had a correlation between \V{spca.best.cor.min} and \V{spca.best.cor.max}, but it accounted for at most \V{spca.best.pct.max}\% of the variance, and its scores did not separate causal texts from non-causal texts (AUC between \V{spca.best.auc.min} and \V{spca.best.auc.max}).

% para: res.mean
% claim: C10 @e2d07219
The cyclic contrast of $\bm{m} = (\bm{\ell}_{\mathrm{l2r}} + \bm{\ell}_{\mathrm{r2l}})/2$ separated the written texts better than that of $\bm{\ell}_{\mathrm{l2r}}$ alone (pre-specified).
Its AUC was \V{cbd.auc.llada.mean} for LLaDA-8B-Base and \V{cbd.auc.illada.mean} for iLLaDA-8B-Base, and its difference from the AUC of $\langle \bm{\ell}_{\mathrm{l2r}}, \bm{\gamma} \rangle$, computed on the same bootstrap resamples (Section~\ref{sec:stats}), was \V{mvl.diff.llada} (95\% interval \V{mvl.ci_lo.llada} to \V{mvl.ci_hi.llada}) and \V{mvl.diff.illada} (\V{mvl.ci_lo.illada} to \V{mvl.ci_hi.illada}), respectively.
Within each of the three corpus groups, the intervals of both models were also above zero, the lowest lower end being \V{mvl.ci_lo.sets.min}.

\subsubsection{Closeness to the written order}
\label{sec:res-dirs-c11}

% para: res.c11
% claim: C10a @8fa90a5b
Besides the cyclic contrast, which lies in $V_{(2,1,1)}$, the reversal-antisymmetric part of $\bm{m}$ separated the written texts through the first-order coefficient $c_{11}$, which is positive when the arrangements close to the written order are more probable than those close to its reversal (Section~\ref{sec:isotypic}; the coefficients are pre-specified, the choice of $c_{11}$ is exploratory).
The mean of $c_{11}$ was \V{mpc.c11.c.llada} over the causal texts and \V{mpc.c11.n.llada} over the non-causal texts for LLaDA-8B-Base, and \V{mpc.c11.c.illada} and \V{mpc.c11.n.illada} for iLLaDA-8B-Base: both kinds of written text were somewhat more probable in arrangements close to the written order, and the causal texts much more so.
The causal minus non-causal difference, \V{mpc.c11.diff.llada} ($t = \V{mpc.c11.t.llada}$) and \V{mpc.c11.diff.illada} ($t = \V{mpc.c11.t.illada}$), was the largest of the nine first-order coefficients, and it was positive in all \V{mpc.c11.sets.npos} combinations of the two models and the three corpus groups, with $t$ at least \V{mpc.c11.sets.tmin}.
The autoregressive models showed the same: the causal minus non-causal difference of $c_{11}$ of $\bm{\ell}$ was positive for all \V{apc.c11.npos} models, with $t$ between \V{apc.c11.tmin} and \V{apc.c11.tmax}.

\subsection{The reversal-symmetric and reversal-antisymmetric parts of \texorpdfstring{$\bm{\sigma}$}{sigma}}
\label{sec:res-ends}

\subsubsection{Separation across corpus groups}
\label{sec:res-sigma-ho}

% para: res.ho
% claim: C11 @54063b6d
We split $\bm{\sigma}$ into three orthogonal parts, its component in $V_{(4)}$ (the mean over the 24 arrangements), its component in the 11-dimensional subspace orthogonal to $V_{(4)}$ within the reversal-symmetric subspace, which we call its 11-dimensional part, and $\bm{\sigma}^{\mathrm{a}}$, fitted the LDA to each of them and evaluated it across corpus groups (exploratory; Table~\ref{tab:holdout}).
Since $V_{(4)}$ is one-dimensional, the LDA on it scores a written text by its mean over the 24 arrangements up to a constant factor and shift, and fitting only decides the sign of the factor (Section~\ref{sec:stats}).
Of the three, only the 11-dimensional part separated causal texts from non-causal texts between the corpora of \citet{sagawa2026} and the Claude--Gemini corpus in both directions for all three masked language models, with $p \le \V{ho.11.p.max}$ in all \V{ho.sc.n} of these cases; $p$ was below 0.05 in \V{ho.sc.nsig.level} of them for $V_{(4)}$ and in none for $\bm{\sigma}^{\mathrm{a}}$ (the smallest $p$ was \V{ho.anti.sc.pmin}).
On the ChatGPT corpus, the results were mixed even for the 11-dimensional part: of the \V{ho.ch.n} cases (three models, each fitted to either of the other two corpus groups), $p$ was below 0.05 in \V{ho.ch.nsig.11} for the 11-dimensional part, in \V{ho.ch.nsig.level} for $V_{(4)}$ and in \V{ho.ch.nsig.anti} for $\bm{\sigma}^{\mathrm{a}}$.
For bert-base-uncased, $V_{(4)}$ separated the written texts between the corpora of \citet{sagawa2026} and the Claude--Gemini corpus in both directions, but on the ChatGPT corpus its AUC was \V{ho.level.bert.sag2chatgpt} whichever group it was fitted to, both fits having given the same sign, so that there the mean over the 24 arrangements separated the written texts the other way round.

% para: tab.ho
% claim: C11 @54063b6d
\begin{table}[t]
\centering
\caption{Cross-group evaluation of the LDA on the three parts of $\bm{\sigma}$: the AUC on the corpus group after the arrow of the LDA fitted to the corpus group before it, with the $p$-value of the one-sided Wilcoxon rank-sum test in parentheses (Section~\ref{sec:stats}). \citet{sagawa2026} stands for the corpora of \citet{sagawa2026}, Claude--Gemini for the Claude--Gemini corpus and ChatGPT for the ChatGPT corpus. For $V_{(4)}$, which is one-dimensional, the LDA only decides the sign of the single coordinate.}
\label{tab:holdout}
\small
\setlength{\tabcolsep}{3pt}
\begin{tabular}{llccc}
\hline
part & fitted $\to$ evaluated & LLaDA-8B-Base & iLLaDA-8B-Base & bert-base-uncased \\
\hline
$V_{(4)}$ & \citet{sagawa2026} $\to$ Claude--Gemini & \V{ho.t.level.s2o.llada.auc} (\V{ho.t.level.s2o.llada.p}) & \V{ho.t.level.s2o.illada.auc} (\V{ho.t.level.s2o.illada.p}) & \V{ho.t.level.s2o.bert.auc} (\V{ho.t.level.s2o.bert.p}) \\
 & Claude--Gemini $\to$ \citet{sagawa2026} & \V{ho.t.level.o2s.llada.auc} (\V{ho.t.level.o2s.llada.p}) & \V{ho.t.level.o2s.illada.auc} (\V{ho.t.level.o2s.illada.p}) & \V{ho.t.level.o2s.bert.auc} (\V{ho.t.level.o2s.bert.p}) \\
 & \citet{sagawa2026} $\to$ ChatGPT & \V{ho.t.level.s2c.llada.auc} (\V{ho.t.level.s2c.llada.p}) & \V{ho.t.level.s2c.illada.auc} (\V{ho.t.level.s2c.illada.p}) & \V{ho.t.level.s2c.bert.auc} (\V{ho.t.level.s2c.bert.p}) \\
 & Claude--Gemini $\to$ ChatGPT & \V{ho.t.level.o2c.llada.auc} (\V{ho.t.level.o2c.llada.p}) & \V{ho.t.level.o2c.illada.auc} (\V{ho.t.level.o2c.illada.p}) & \V{ho.t.level.o2c.bert.auc} (\V{ho.t.level.o2c.bert.p}) \\
\hline
11-dimensional part & \citet{sagawa2026} $\to$ Claude--Gemini & \V{ho.t.11.s2o.llada.auc} (\V{ho.t.11.s2o.llada.p}) & \V{ho.t.11.s2o.illada.auc} (\V{ho.t.11.s2o.illada.p}) & \V{ho.t.11.s2o.bert.auc} (\V{ho.t.11.s2o.bert.p}) \\
 & Claude--Gemini $\to$ \citet{sagawa2026} & \V{ho.t.11.o2s.llada.auc} (\V{ho.t.11.o2s.llada.p}) & \V{ho.t.11.o2s.illada.auc} (\V{ho.t.11.o2s.illada.p}) & \V{ho.t.11.o2s.bert.auc} (\V{ho.t.11.o2s.bert.p}) \\
 & \citet{sagawa2026} $\to$ ChatGPT & \V{ho.t.11.s2c.llada.auc} (\V{ho.t.11.s2c.llada.p}) & \V{ho.t.11.s2c.illada.auc} (\V{ho.t.11.s2c.illada.p}) & \V{ho.t.11.s2c.bert.auc} (\V{ho.t.11.s2c.bert.p}) \\
 & Claude--Gemini $\to$ ChatGPT & \V{ho.t.11.o2c.llada.auc} (\V{ho.t.11.o2c.llada.p}) & \V{ho.t.11.o2c.illada.auc} (\V{ho.t.11.o2c.illada.p}) & \V{ho.t.11.o2c.bert.auc} (\V{ho.t.11.o2c.bert.p}) \\
\hline
$\bm{\sigma}^{\mathrm{a}}$ & \citet{sagawa2026} $\to$ Claude--Gemini & \V{ho.t.anti.s2o.llada.auc} (\V{ho.t.anti.s2o.llada.p}) & \V{ho.t.anti.s2o.illada.auc} (\V{ho.t.anti.s2o.illada.p}) & \V{ho.t.anti.s2o.bert.auc} (\V{ho.t.anti.s2o.bert.p}) \\
 & Claude--Gemini $\to$ \citet{sagawa2026} & \V{ho.t.anti.o2s.llada.auc} (\V{ho.t.anti.o2s.llada.p}) & \V{ho.t.anti.o2s.illada.auc} (\V{ho.t.anti.o2s.illada.p}) & \V{ho.t.anti.o2s.bert.auc} (\V{ho.t.anti.o2s.bert.p}) \\
 & \citet{sagawa2026} $\to$ ChatGPT & \V{ho.t.anti.s2c.llada.auc} (\V{ho.t.anti.s2c.llada.p}) & \V{ho.t.anti.s2c.illada.auc} (\V{ho.t.anti.s2c.illada.p}) & \V{ho.t.anti.s2c.bert.auc} (\V{ho.t.anti.s2c.bert.p}) \\
 & Claude--Gemini $\to$ ChatGPT & \V{ho.t.anti.o2c.llada.auc} (\V{ho.t.anti.o2c.llada.p}) & \V{ho.t.anti.o2c.illada.auc} (\V{ho.t.anti.o2c.illada.p}) & \V{ho.t.anti.o2c.bert.auc} (\V{ho.t.anti.o2c.bert.p}) \\
\hline
\end{tabular}
\end{table}

\subsubsection{Sentences B, C and D split by A}
\label{sec:res-sigma-split}

% para: res.ends
% claim: C12 @3661a3fc
Within the reversal-symmetric part of $\bm{\sigma}$, the largest causal minus non-causal difference among the ends-minus-middle effects of the four sentences was that of sentence A (exploratory).
Since A at one of the two ends leaves B, C and D in three consecutive places and A in the middle separates them (Section~\ref{sec:contrasts}), $\psi_{\mathrm{A}}(\bm{\sigma})$ compares the arrangements in which the other three sentences stay together with those in which A splits them.
$\psi_{\mathrm{A}}(\bm{\sigma})$ was smaller for the causal texts: the difference was \V{se.A.diff.llada} ($t = \V{se.A.t.llada}$) for LLaDA-8B-Base, \V{se.A.diff.illada} ($t = \V{se.A.t.illada}$) for iLLaDA-8B-Base and \V{se.A.diff.bert} ($t = \V{se.A.t.bert}$) for bert-base-uncased, in units of the log-probability per token (Table~\ref{tab:ends}).
It was negative in all \V{se.A.sets.nneg} combinations of the three models and the three corpus groups, and in \V{se.A.gen.nneg} of the \V{se.A.gen.n} combinations of the three models and the generating large language models; the exceptions were GPT54 with LLaDA-8B-Base and with bert-base-uncased.
Since the four effects add up to zero (Section~\ref{sec:contrasts}), the difference for A is balanced by those of the other sentences.
The largest of these was that of sentence C, \V{se.C.diff.llada} ($t = \V{se.C.t.llada}$), \V{se.C.diff.illada} ($t = \V{se.C.t.illada}$) and \V{se.C.diff.bert} ($t = \V{se.C.t.bert}$), smaller in size than that of A for all three models.
The difference for A remained when the relative length of A was included in the regression (Section~\ref{sec:stats}): the $t$-value of $\beta_{\mathrm{causal}}$ was \V{lc.causal.t.llada}, \V{lc.causal.t.illada} and \V{lc.causal.t.bert}.

% para: tab.ends
% claim: C12 @3661a3fc, C13 @32128073, C14 @9cd046db
\begin{table}[t]
\centering
\caption{Causal minus non-causal differences of the ends-minus-middle effects over all the written texts, in units of the log-probability per token, with the $t$-value of Welch's $t$-test in parentheses. The upper rows use the stored values and the lower rows the values recomputed token by token (Section~\ref{sec:models}); in the lower rows, the two parts add up to $\psi_{\mathrm{A}}(\bm{\sigma})$ (Section~\ref{sec:contrasts}).}
\label{tab:ends}
\small
\begin{tabular}{lccc}
\hline
 & LLaDA-8B-Base & iLLaDA-8B-Base & bert-base-uncased \\
\hline
\multicolumn{4}{l}{stored values} \\
\quad $\psi_{\mathrm{A}}(\bm{\sigma})$ & \V{se.A.diff.llada} (\V{se.A.t.llada}) & \V{se.A.diff.illada} (\V{se.A.t.illada}) & \V{se.A.diff.bert} (\V{se.A.t.bert}) \\
\quad $\psi_{\mathrm{C}}(\bm{\sigma})$ & \V{se.C.diff.llada} (\V{se.C.t.llada}) & \V{se.C.diff.illada} (\V{se.C.t.illada}) & \V{se.C.diff.bert} (\V{se.C.t.bert}) \\
\quad $\psi_{\mathrm{A}}(\bm{\ell}_{\mathrm{l2r}})$ & \V{de.l2r.diff.llada} (\V{de.l2r.t.llada}) & \V{de.l2r.diff.illada} (\V{de.l2r.t.illada}) & \V{de.l2r.diff.bert} (\V{de.l2r.t.bert}) \\
\quad $\psi_{\mathrm{A}}(\bm{\ell}_{\mathrm{r2l}})$ & \V{de.r2l.diff.llada} (\V{de.r2l.t.llada}) & \V{de.r2l.diff.illada} (\V{de.r2l.t.illada}) & \V{de.r2l.diff.bert} (\V{de.r2l.t.bert}) \\
\multicolumn{4}{l}{recomputed values} \\
\quad $\psi_{\mathrm{A}}(\bm{\sigma})$ & \V{dc.total.diff.llada} (\V{dc.total.t.llada}) & \V{dc.total.diff.illada} (\V{dc.total.t.illada}) & \V{dc.total.diff.bert} (\V{dc.total.t.bert}) \\
\quad part carried by the tokens of & & & \\
\qquad A & \V{dc.A.diff.llada} (\V{dc.A.t.llada}) & \V{dc.A.diff.illada} (\V{dc.A.t.illada}) & \V{dc.A.diff.bert} (\V{dc.A.t.bert}) \\
\qquad the other sentences & \V{dc.others.diff.llada} (\V{dc.others.t.llada}) & \V{dc.others.diff.illada} (\V{dc.others.t.illada}) & \V{dc.others.diff.bert} (\V{dc.others.t.bert}) \\
\hline
\end{tabular}
\end{table}

% para: res.dir3
% claim: C13 @32128073
Since $\psi_{\mathrm{A}}$ is linear, $\psi_{\mathrm{A}}(\bm{\sigma}) = \psi_{\mathrm{A}}(\bm{\ell}_{\mathrm{l2r}}) - \psi_{\mathrm{A}}(\bm{\ell}_{\mathrm{r2l}})$, and the two terms show from which unmasking order the difference comes (exploratory; Table~\ref{tab:ends}).
For LLaDA-8B-Base and iLLaDA-8B-Base, it came from right-to-left unmasking: the causal minus non-causal difference of $\psi_{\mathrm{A}}(\bm{\ell}_{\mathrm{r2l}})$ was \V{de.r2l.diff.llada} ($t = \V{de.r2l.t.llada}$) and \V{de.r2l.diff.illada} ($t = \V{de.r2l.t.illada}$), whereas that of $\psi_{\mathrm{A}}(\bm{\ell}_{\mathrm{l2r}})$ was \V{de.l2r.diff.llada} ($t = \V{de.l2r.t.llada}$) and \V{de.l2r.diff.illada} ($t = \V{de.l2r.t.illada}$).
For bert-base-uncased, both unmasking orders contributed: the difference was \V{de.r2l.diff.bert} ($t = \V{de.r2l.t.bert}$) for $\psi_{\mathrm{A}}(\bm{\ell}_{\mathrm{r2l}})$ and \V{de.l2r.diff.bert} ($t = \V{de.l2r.t.bert}$) for $\psi_{\mathrm{A}}(\bm{\ell}_{\mathrm{l2r}})$.
The difference of $\psi_{\mathrm{A}}(\bm{\ell}_{\mathrm{r2l}})$ was positive in all \V{de.r2l.sets.npos} combinations of the three models and the three corpus groups, with $t$ between \V{de.r2l.sets.tmin} and \V{de.r2l.sets.tmax}.

% para: res.tok
% claim: C14 @9cd046db
Splitting $\psi_{\mathrm{A}}$ into the part carried by the tokens of sentence A and the part carried by the tokens of the other sentences (Section~\ref{sec:contrasts}) shows that what matters is not where A comes but whether A splits B, C and D (the split is pre-specified; the sizes of the two parts are exploratory; Table~\ref{tab:tok}).
For both unmasking orders and for both causal and non-causal texts, the part of the other sentences in $\psi_{\mathrm{A}}(\bm{\ell}_\omega)$ was large and positive, between \V{dc.lv.oth.min} and \V{dc.lv.oth.max}, and the part of A was negative by about as much, between \V{dc.lv.A.min} and \V{dc.lv.A.max}, so that their sum was at most \V{dc.lv.cancel.max} in size: the tokens of B, C and D were much more probable when the three sentences stayed together than when A split them, and the tokens of A were less probable when A came at one of the two ends.
What separated causal texts from non-causal texts was a small difference on top of this.
Under right-to-left unmasking, the part of the other sentences was larger for the causal texts, by \V{dc.lv.llada.r2l.oth.diff} ($t = \V{dc.lv.llada.r2l.oth.t}$), \V{dc.lv.illada.r2l.oth.diff} ($t = \V{dc.lv.illada.r2l.oth.t}$) and \V{dc.lv.bert.r2l.oth.diff} ($t = \V{dc.lv.bert.r2l.oth.t}$) for LLaDA-8B-Base, iLLaDA-8B-Base and bert-base-uncased, so that B, C and D of a causal text lost more when A split them; under left-to-right unmasking, the difference was \V{dc.lv.llada.l2r.oth.diff} ($t = \V{dc.lv.llada.l2r.oth.t}$), \V{dc.lv.illada.l2r.oth.diff} ($t = \V{dc.lv.illada.l2r.oth.t}$) and \V{dc.lv.bert.l2r.oth.diff} ($t = \V{dc.lv.bert.l2r.oth.t}$).
In $\bm{\sigma}$, the part of the other sentences therefore carried the difference: its causal minus non-causal difference was \V{dc.others.diff.llada} ($t = \V{dc.others.t.llada}$), \V{dc.others.diff.illada} ($t = \V{dc.others.t.illada}$) and \V{dc.others.diff.bert} ($t = \V{dc.others.t.bert}$), larger in size than that of $\psi_{\mathrm{A}}(\bm{\sigma})$ itself, \V{dc.total.diff.llada}, \V{dc.total.diff.illada} and \V{dc.total.diff.bert} (Table~\ref{tab:ends}), while the part of A had the opposite sign, \V{dc.A.diff.llada} ($t = \V{dc.A.t.llada}$), \V{dc.A.diff.illada} ($t = \V{dc.A.t.illada}$) and \V{dc.A.diff.bert} ($t = \V{dc.A.t.bert}$).
Within the three corpus groups, the part of the other sentences in $\bm{\sigma}$ was negative in all \V{dc.others.sets.nneg} combinations, with $t$ between \V{dc.others.sets.tstrong} and \V{dc.others.sets.tweak}, and no $t$-value of the part of A was below \V{dc.A.tmin}.

% para: tab.tok
% claim: C14 @9cd046db
\begin{table}[t]
\centering
\caption{The two parts of $\psi_{\mathrm{A}}(\bm{\ell}_\omega)$ on the recomputed values, in units of the log-probability per token: the means over the causal texts and over the non-causal texts, and their difference with the $t$-value of Welch's $t$-test in parentheses. The part of the other sentences compares the tokens of B, C and D when the three sentences stay together with the same tokens when A splits them (Section~\ref{sec:contrasts}).}
\label{tab:tok}
\small
\setlength{\tabcolsep}{3pt}
\begin{tabular}{llcccccc}
\hline
 & & \multicolumn{3}{c}{tokens of the other sentences} & \multicolumn{3}{c}{tokens of A} \\
 & & causal & non-causal & difference & causal & non-causal & difference \\
\hline
LLaDA-8B-Base & $\psi_{\mathrm{A}}(\bm{\ell}_{\mathrm{l2r}})$ & \V{dc.lv.llada.l2r.oth.c} & \V{dc.lv.llada.l2r.oth.n} & \V{dc.lv.llada.l2r.oth.diff} (\V{dc.lv.llada.l2r.oth.t}) & \V{dc.lv.llada.l2r.A.c} & \V{dc.lv.llada.l2r.A.n} & \V{dc.lv.llada.l2r.A.diff} (\V{dc.lv.llada.l2r.A.t}) \\
 & $\psi_{\mathrm{A}}(\bm{\ell}_{\mathrm{r2l}})$ & \V{dc.lv.llada.r2l.oth.c} & \V{dc.lv.llada.r2l.oth.n} & \V{dc.lv.llada.r2l.oth.diff} (\V{dc.lv.llada.r2l.oth.t}) & \V{dc.lv.llada.r2l.A.c} & \V{dc.lv.llada.r2l.A.n} & \V{dc.lv.llada.r2l.A.diff} (\V{dc.lv.llada.r2l.A.t}) \\
iLLaDA-8B-Base & $\psi_{\mathrm{A}}(\bm{\ell}_{\mathrm{l2r}})$ & \V{dc.lv.illada.l2r.oth.c} & \V{dc.lv.illada.l2r.oth.n} & \V{dc.lv.illada.l2r.oth.diff} (\V{dc.lv.illada.l2r.oth.t}) & \V{dc.lv.illada.l2r.A.c} & \V{dc.lv.illada.l2r.A.n} & \V{dc.lv.illada.l2r.A.diff} (\V{dc.lv.illada.l2r.A.t}) \\
 & $\psi_{\mathrm{A}}(\bm{\ell}_{\mathrm{r2l}})$ & \V{dc.lv.illada.r2l.oth.c} & \V{dc.lv.illada.r2l.oth.n} & \V{dc.lv.illada.r2l.oth.diff} (\V{dc.lv.illada.r2l.oth.t}) & \V{dc.lv.illada.r2l.A.c} & \V{dc.lv.illada.r2l.A.n} & \V{dc.lv.illada.r2l.A.diff} (\V{dc.lv.illada.r2l.A.t}) \\
bert-base-uncased & $\psi_{\mathrm{A}}(\bm{\ell}_{\mathrm{l2r}})$ & \V{dc.lv.bert.l2r.oth.c} & \V{dc.lv.bert.l2r.oth.n} & \V{dc.lv.bert.l2r.oth.diff} (\V{dc.lv.bert.l2r.oth.t}) & \V{dc.lv.bert.l2r.A.c} & \V{dc.lv.bert.l2r.A.n} & \V{dc.lv.bert.l2r.A.diff} (\V{dc.lv.bert.l2r.A.t}) \\
 & $\psi_{\mathrm{A}}(\bm{\ell}_{\mathrm{r2l}})$ & \V{dc.lv.bert.r2l.oth.c} & \V{dc.lv.bert.r2l.oth.n} & \V{dc.lv.bert.r2l.oth.diff} (\V{dc.lv.bert.r2l.oth.t}) & \V{dc.lv.bert.r2l.A.c} & \V{dc.lv.bert.r2l.A.n} & \V{dc.lv.bert.r2l.A.diff} (\V{dc.lv.bert.r2l.A.t}) \\
\hline
\end{tabular}
\end{table}

\subsection{The reversal-symmetric part of \texorpdfstring{$\bm{m}$}{m}}
\label{sec:res-msym}

\subsubsection{Separation across corpus groups}
\label{sec:res-m-ho}

% para: res.m.ho
% claim: C15 @16f429bd
The 11-dimensional part of $\bm{m}$, that is, $\bm{m}^{\mathrm{s}}$ without its mean over the 24 arrangements, separated causal texts from non-causal texts almost as well as $\bm{m}^{\mathrm{a}}$ (pre-specified; Table~\ref{tab:m-holdout}).
The cross-validated AUC of the LDA was \V{msa.sym_no_level.cv.llada} and \V{msa.sym_no_level.cv.illada} for LLaDA-8B-Base and iLLaDA-8B-Base on the 11-dimensional part, against \V{msa.antisymmetric.cv.llada} and \V{msa.antisymmetric.cv.illada} on $\bm{m}^{\mathrm{a}}$ and \V{msa.full.cv.llada} and \V{msa.full.cv.illada} on all 24 values.
Unlike that of $\bm{\sigma}$ (Section~\ref{sec:res-sigma-ho}), the 11-dimensional part of $\bm{m}$ separated the written texts across corpus groups in all four directions for both models, with an AUC between \V{mho.11.min} and \V{mho.11.max} and $p \le \V{mho.11.pmax}$.

% para: tab.m.ho
% claim: C15 @16f429bd
\begin{table}[t]
\centering
\caption{Cross-group evaluation of the LDA on the 11-dimensional part of $\bm{m}$ and on $\bm{m}^{\mathrm{a}}$, written as in Table~\ref{tab:holdout}: the AUC on the corpus group after the arrow of the LDA fitted to the corpus group before it, with the $p$-value of the one-sided Wilcoxon rank-sum test in parentheses.}
\label{tab:m-holdout}
\small
\begin{tabular}{llcc}
\hline
part & fitted $\to$ evaluated & LLaDA-8B-Base & iLLaDA-8B-Base \\
\hline
11-dimensional part & \citet{sagawa2026} $\to$ Claude--Gemini & \V{mho.t.11.s2o.llada.auc} (\V{mho.t.11.s2o.llada.p}) & \V{mho.t.11.s2o.illada.auc} (\V{mho.t.11.s2o.illada.p}) \\
 & Claude--Gemini $\to$ \citet{sagawa2026} & \V{mho.t.11.o2s.llada.auc} (\V{mho.t.11.o2s.llada.p}) & \V{mho.t.11.o2s.illada.auc} (\V{mho.t.11.o2s.illada.p}) \\
 & \citet{sagawa2026} $\to$ ChatGPT & \V{mho.t.11.s2c.llada.auc} (\V{mho.t.11.s2c.llada.p}) & \V{mho.t.11.s2c.illada.auc} (\V{mho.t.11.s2c.illada.p}) \\
 & Claude--Gemini $\to$ ChatGPT & \V{mho.t.11.o2c.llada.auc} (\V{mho.t.11.o2c.llada.p}) & \V{mho.t.11.o2c.illada.auc} (\V{mho.t.11.o2c.illada.p}) \\
\hline
$\bm{m}^{\mathrm{a}}$ & \citet{sagawa2026} $\to$ Claude--Gemini & \V{mho.t.anti.s2o.llada.auc} (\V{mho.t.anti.s2o.llada.p}) & \V{mho.t.anti.s2o.illada.auc} (\V{mho.t.anti.s2o.illada.p}) \\
 & Claude--Gemini $\to$ \citet{sagawa2026} & \V{mho.t.anti.o2s.llada.auc} (\V{mho.t.anti.o2s.llada.p}) & \V{mho.t.anti.o2s.illada.auc} (\V{mho.t.anti.o2s.illada.p}) \\
 & \citet{sagawa2026} $\to$ ChatGPT & \V{mho.t.anti.s2c.llada.auc} (\V{mho.t.anti.s2c.llada.p}) & \V{mho.t.anti.s2c.illada.auc} (\V{mho.t.anti.s2c.illada.p}) \\
 & Claude--Gemini $\to$ ChatGPT & \V{mho.t.anti.o2c.llada.auc} (\V{mho.t.anti.o2c.llada.p}) & \V{mho.t.anti.o2c.illada.auc} (\V{mho.t.anti.o2c.illada.p}) \\
\hline
\end{tabular}
\end{table}

\subsubsection{Consecutive sentences kept adjacent}
\label{sec:res-m-adj}

% para: res.adj
% claim: C16 @b11837a4
Within the reversal-symmetric part of $\bm{m}$, the causal texts preferred the arrangements in which the sentences that follow each other in the written order are adjacent, in either order, and the non-causal texts had no such preference (pre-specified; Table~\ref{tab:adj}).
The consecutive-pair contrast $\kappa(\bm{m})$ had a mean of \V{madj.tab.m.llada.c} over the causal texts and \V{madj.tab.m.llada.n} over the non-causal texts for LLaDA-8B-Base, and \V{madj.tab.m.illada.c} and \V{madj.tab.m.illada.n} for iLLaDA-8B-Base; over the non-causal texts it was at most \V{madj.nc.absmax} in size.
Its causal minus non-causal difference, \V{madj.diff.llada} ($t = \V{madj.t.llada}$) and \V{madj.diff.illada} ($t = \V{madj.t.illada}$), was positive in all \V{madj.sets.npos} combinations of the two models and the three corpus groups and for every generating large language model (\V{madj.gen.npos.llada} of \V{madj.gen.n.llada} for each model), and $\kappa(\bm{m})$ alone separated the written texts with an AUC of \V{madj.auc.llada} and \V{madj.auc.illada}.
Pair by pair, the adjacency effect $\theta_{ij}(\bm{m})$ of the causal texts was positive for each consecutive pair, at least \V{madj.pair.cons.cmin}, and negative for each of the other pairs, at most \V{madj.pair.oth.cmax}, and its causal minus non-causal difference had $t \ge \V{madj.pair.cons.tmin}$ for the consecutive pairs and $t \le \V{madj.pair.oth.tmax}$ for the other pairs.

% para: tab.adj
% claim: C16 @b11837a4, C17 @12772c2a, C18 @e2862968
\begin{table}[t]
\centering
\caption{The consecutive-pair contrast and its parts over all the written texts, in units of the log-probability per token: the means over the causal texts and over the non-causal texts, their difference with the $t$-value of Welch's $t$-test in parentheses, and the AUC of the contrast alone. The first-order part and the second-order part add up to $\kappa(\bm{m})$ (Section~\ref{sec:contrasts}); the AUC of the first-order part was not computed.}
\label{tab:adj}
\small
\begin{tabular}{llcccc}
\hline
 & & causal & non-causal & difference & AUC \\
\hline
LLaDA-8B-Base & $\kappa(\bm{m})$ & \V{madj.tab.m.llada.c} & \V{madj.tab.m.llada.n} & \V{madj.tab.m.llada.diff} (\V{madj.tab.m.llada.t}) & \V{madj.tab.m.llada.auc} \\
 & \quad first-order part, $\tfrac{4}{9} c_{22}$ & \V{madj.tab.fo.llada.c} & \V{madj.tab.fo.llada.n} & \V{madj.tab.fo.llada.diff} (\V{madj.tab.fo.llada.t}) & --- \\
 & \quad second-order part, $\kappa(P_{(2,2)} \bm{m})$ & \V{madj.tab.so.llada.c} & \V{madj.tab.so.llada.n} & \V{madj.tab.so.llada.diff} (\V{madj.tab.so.llada.t}) & \V{madj.tab.so.llada.auc} \\
 & $\kappa(\bm{\ell}_{\mathrm{l2r}})$ & \V{madj.tab.l2r.llada.c} & \V{madj.tab.l2r.llada.n} & \V{madj.tab.l2r.llada.diff} (\V{madj.tab.l2r.llada.t}) & \V{madj.tab.l2r.llada.auc} \\
 & $\kappa(\bm{\sigma})$ & \V{madj.tab.sig.llada.c} & \V{madj.tab.sig.llada.n} & \V{madj.tab.sig.llada.diff} (\V{madj.tab.sig.llada.t}) & \V{madj.tab.sig.llada.auc} \\
\hline
iLLaDA-8B-Base & $\kappa(\bm{m})$ & \V{madj.tab.m.illada.c} & \V{madj.tab.m.illada.n} & \V{madj.tab.m.illada.diff} (\V{madj.tab.m.illada.t}) & \V{madj.tab.m.illada.auc} \\
 & \quad first-order part, $\tfrac{4}{9} c_{22}$ & \V{madj.tab.fo.illada.c} & \V{madj.tab.fo.illada.n} & \V{madj.tab.fo.illada.diff} (\V{madj.tab.fo.illada.t}) & --- \\
 & \quad second-order part, $\kappa(P_{(2,2)} \bm{m})$ & \V{madj.tab.so.illada.c} & \V{madj.tab.so.illada.n} & \V{madj.tab.so.illada.diff} (\V{madj.tab.so.illada.t}) & \V{madj.tab.so.illada.auc} \\
 & $\kappa(\bm{\ell}_{\mathrm{l2r}})$ & \V{madj.tab.l2r.illada.c} & \V{madj.tab.l2r.illada.n} & \V{madj.tab.l2r.illada.diff} (\V{madj.tab.l2r.illada.t}) & \V{madj.tab.l2r.illada.auc} \\
 & $\kappa(\bm{\sigma})$ & \V{madj.tab.sig.illada.c} & \V{madj.tab.sig.illada.n} & \V{madj.tab.sig.illada.diff} (\V{madj.tab.sig.illada.t}) & \V{madj.tab.sig.illada.auc} \\
\hline
\end{tabular}
\end{table}

% para: res.adj.split
% claim: C17 @12772c2a
The consecutive-pair contrast is the sum of a first-order part, $\tfrac{4}{9} c_{22}$, and a second-order part, $\kappa(P_{(2,2)} \bm{m})$ (Section~\ref{sec:contrasts}), and both were larger for the causal texts (the coefficients $c_{ab}$ and the second-order part are pre-specified; the choice of $c_{22}$ is exploratory).
The first-order part, which is larger when the outer sentences A and D come at the two ends and the inner sentences B and C in the middle, had a causal minus non-causal difference of \V{madj.tab.fo.llada.diff} ($t = \V{madj.tab.fo.llada.t}$) and \V{madj.tab.fo.illada.diff} ($t = \V{madj.tab.fo.illada.t}$); the second-order part, which depends only on which pairs are adjacent, had \V{madj.so.diff.llada} ($t = \V{madj.so.t.llada}$) and \V{madj.so.diff.illada} ($t = \V{madj.so.t.illada}$).
The first-order part thus made up \V{madj.share.fo.llada} and \V{madj.share.fo.illada} of the difference of $\kappa(\bm{m})$, and the second-order part \V{madj.share.so.llada} and \V{madj.share.so.illada}, for LLaDA-8B-Base and iLLaDA-8B-Base.

% para: res.adj.dir
% claim: C18 @e2862968
The preference for adjacent consecutive sentences was shared by the two unmasking orders (exploratory).
The causal minus non-causal difference of $\kappa(\bm{\ell}_{\mathrm{l2r}})$ was \V{madj.tab.l2r.llada.diff} and \V{madj.tab.l2r.illada.diff} for LLaDA-8B-Base and iLLaDA-8B-Base, and that of $\kappa(\bm{\ell}_{\mathrm{r2l}}) = \kappa(\bm{m}) - \kappa(\bm{\sigma})/2$ was \V{madj.r2l.diff.llada} and \V{madj.r2l.diff.illada}, so that the difference of $\kappa(\bm{\sigma})$ was small, \V{madj.tab.sig.llada.diff} ($t = \V{madj.tab.sig.llada.t}$) and \V{madj.tab.sig.illada.diff} ($t = \V{madj.tab.sig.illada.t}$), and $\kappa(\bm{\sigma})$ did not separate the written texts (AUC \V{madj.sigma.auc.llada} and \V{madj.sigma.auc.illada}).
As with the cyclic contrast (Section~\ref{sec:res-dirs-cyc}), averaging the two unmasking orders sharpened the separation: the AUC of $\kappa(\bm{m})$, \V{madj.auc.llada} and \V{madj.auc.illada}, was larger than that of $\kappa(\bm{\ell}_{\mathrm{l2r}})$, \V{madj.l2r.auc.llada} and \V{madj.l2r.auc.illada}.

\subsection{The reversal-symmetric part of \texorpdfstring{$\bm{\ell}$}{l} in the autoregressive models}
\label{sec:res-ar}

\subsubsection{Separation across corpus groups}
\label{sec:res-ar-ho}

% para: res.ar.ho
% claim: C19 @269db28e, C21 @e5466e68
Since $\bm{\ell}^{\mathrm{a}} = \bm{\Delta}_{\mathrm{block}}/2$, $\bm{\Delta}_{\mathrm{block}}$, and with it the block-level entropy production of \citet{sagawa2026}, uses only the reversal-antisymmetric part of $\bm{\ell}$; the reversal-symmetric part $\bm{\ell}^{\mathrm{s}}$ is not contained in it (Table~\ref{tab:parts}).
Yet the 11-dimensional part of $\bm{\ell}$, that is, $\bm{\ell}^{\mathrm{s}}$ without its mean over the 24 arrangements, separated causal texts from non-causal texts with a cross-validated AUC between \V{asa.11.cv.min} and \V{asa.11.cv.max}, and it separated them across corpus groups in all four directions for every model, with an AUC between \V{aho.11.min} and \V{aho.11.max} and $p \le \V{aho.11.pmax}$ (pre-specified; Table~\ref{tab:ar}).
Adding $\bm{\ell}^{\mathrm{s}}$ to $\bm{\ell}^{\mathrm{a}}$ improved the separation for every model: the cross-validated AUC of the LDA was between \V{asa.full.cv.min} and \V{asa.full.cv.max} on all 24 values, against between \V{asa.anti.cv.min} and \V{asa.anti.cv.max} on $\bm{\ell}^{\mathrm{a}}$ alone.

% para: tab.ar
% claim: C19 @269db28e, C21 @e5466e68
\begin{table}[t]
\centering
\caption{The LDA on the parts of $\bm{\ell}$ of the autoregressive models: the cross-validated AUC on all 24 values, on the 11-dimensional part and on $\bm{\ell}^{\mathrm{a}}$, and, for the 11-dimensional part, the smallest AUC and the largest $p$-value of the cross-group evaluation over the four directions (Section~\ref{sec:stats}).}
\label{tab:ar}
\small
\begin{tabular}{lccccc}
\hline
 & \multicolumn{3}{c}{cross-validated AUC} & \multicolumn{2}{c}{across corpus groups} \\
 & all 24 values & 11-dimensional part & $\bm{\ell}^{\mathrm{a}}$ & smallest AUC & largest $p$ \\
\hline
gpt2 & \V{asa.t.gpt2.full} & \V{asa.t.gpt2.11} & \V{asa.t.gpt2.anti} & \V{aho.t.gpt2.min} & \V{aho.t.gpt2.pmax} \\
gpt2-medium & \V{asa.t.gpt2m.full} & \V{asa.t.gpt2m.11} & \V{asa.t.gpt2m.anti} & \V{aho.t.gpt2m.min} & \V{aho.t.gpt2m.pmax} \\
gpt2-large & \V{asa.t.gpt2l.full} & \V{asa.t.gpt2l.11} & \V{asa.t.gpt2l.anti} & \V{aho.t.gpt2l.min} & \V{aho.t.gpt2l.pmax} \\
gpt2-xl & \V{asa.t.gpt2xl.full} & \V{asa.t.gpt2xl.11} & \V{asa.t.gpt2xl.anti} & \V{aho.t.gpt2xl.min} & \V{aho.t.gpt2xl.pmax} \\
Qwen3-4B-Base & \V{asa.t.qwen.full} & \V{asa.t.qwen.11} & \V{asa.t.qwen.anti} & \V{aho.t.qwen.min} & \V{aho.t.qwen.pmax} \\
\hline
\end{tabular}
\end{table}

\subsubsection{Consecutive sentences kept adjacent}
\label{sec:res-ar-adj}

% para: res.ar.adj
% claim: C20 @0a71151b
The autoregressive models had the same preference as the masked language models (Section~\ref{sec:res-m-adj}): the causal texts preferred the arrangements in which consecutive sentences are adjacent, and the non-causal texts had no such preference (pre-specified; Table~\ref{tab:ar-adj}).
The mean of $\kappa(\bm{\ell})$ was between \V{aadj.c.min} and \V{aadj.c.max} over the causal texts and at most \V{aadj.nc.absmax} in size over the non-causal texts, and its causal minus non-causal difference, between \V{aadj.diff.min} and \V{aadj.diff.max} with $t$ between \V{aadj.t.min} and \V{aadj.t.max}, was positive in all \V{aadj.sets.npos} combinations of the five models and the three corpus groups and for every generating large language model (\V{aadj.gen.npos} of \V{aadj.gen.n}).
Pair by pair, the adjacency effect $\theta_{ij}(\bm{\ell})$ of the causal texts was positive for each consecutive pair and negative for each of the other pairs, and the $t$-value of its causal minus non-causal difference was between \V{aadj.pair.cons.tmin} and \V{aadj.pair.cons.tmax} for the consecutive pairs and between \V{aadj.pair.oth.tmin} and \V{aadj.pair.oth.tmax} for the other pairs.
The second-order part made up between \V{aadj.soshare.min} and \V{aadj.soshare.max} of the difference of $\kappa(\bm{\ell})$, and it too was larger for the causal texts in all \V{aadj.so.sets.npos} combinations.

% para: tab.ar.adj
% claim: C20 @0a71151b
\begin{table}[t]
\centering
\caption{The consecutive-pair contrast $\kappa(\bm{\ell})$ of the autoregressive models over all the written texts, in units of the log-probability per token: the means over the causal texts and over the non-causal texts, their difference with the $t$-value of Welch's $t$-test in parentheses, the AUC of the contrast alone, and the share of the second-order part in the difference.}
\label{tab:ar-adj}
\small
\begin{tabular}{lccccc}
\hline
 & causal & non-causal & difference & AUC & second-order share \\
\hline
gpt2 & \V{aadj.t.gpt2.c} & \V{aadj.t.gpt2.n} & \V{aadj.t.gpt2.diff} (\V{aadj.t.gpt2.t}) & \V{aadj.t.gpt2.auc} & \V{aadj.t.gpt2.soshare} \\
gpt2-medium & \V{aadj.t.gpt2m.c} & \V{aadj.t.gpt2m.n} & \V{aadj.t.gpt2m.diff} (\V{aadj.t.gpt2m.t}) & \V{aadj.t.gpt2m.auc} & \V{aadj.t.gpt2m.soshare} \\
gpt2-large & \V{aadj.t.gpt2l.c} & \V{aadj.t.gpt2l.n} & \V{aadj.t.gpt2l.diff} (\V{aadj.t.gpt2l.t}) & \V{aadj.t.gpt2l.auc} & \V{aadj.t.gpt2l.soshare} \\
gpt2-xl & \V{aadj.t.gpt2xl.c} & \V{aadj.t.gpt2xl.n} & \V{aadj.t.gpt2xl.diff} (\V{aadj.t.gpt2xl.t}) & \V{aadj.t.gpt2xl.auc} & \V{aadj.t.gpt2xl.soshare} \\
Qwen3-4B-Base & \V{aadj.t.qwen.c} & \V{aadj.t.qwen.n} & \V{aadj.t.qwen.diff} (\V{aadj.t.qwen.t}) & \V{aadj.t.qwen.auc} & \V{aadj.t.qwen.soshare} \\
\hline
\end{tabular}
\end{table}

\subsection{bert-base-uncased}
\label{sec:res-bert}

% para: res.bert
% claim: C23 @0baa2660
Of the three masked language models, bert-base-uncased separated the written texts least through the parts of $\bm{m}$ that concern the order of the sentences, but it showed in $\bm{\sigma}$ the largest effect of A splitting B, C and D (exploratory).
Its cyclic contrast hardly separated the written texts, with an AUC between \V{cbd.auc.bert.min} and \V{cbd.auc.bert.max} for $\bm{\ell}_{\mathrm{l2r}}$, $\bm{\ell}_{\mathrm{r2l}}$, $\bm{\sigma}$ and $\bm{m}$, and the LDA on $\bm{m}^{\mathrm{a}}$ did not separate them, with a cross-validated AUC of \V{msa.antisymmetric.cv.bert}.
The 11-dimensional part of $\bm{m}$ separated them only weakly, with a cross-validated AUC of \V{msa.sym_no_level.cv.bert} and an AUC between \V{mho.bert.11.min} and \V{mho.bert.11.max} across corpus groups, and the causal minus non-causal difference of $\kappa(\bm{m})$ was \V{madj.diff.bert} ($t = \V{madj.t.bert}$; AUC \V{madj.auc.bert}).
In $\bm{\sigma}$, by contrast, the causal minus non-causal difference of $\psi_{\mathrm{A}}(\bm{\sigma})$ was \V{se.A.diff.bert} ($t = \V{se.A.t.bert}$), larger in size than for the other two models, and that of its part carried by the tokens of the other sentences was \V{dc.others.diff.bert} ($t = \V{dc.others.t.bert}$; Table~\ref{tab:ends}); the effect came from both unmasking orders (Section~\ref{sec:res-sigma-split}).
bert-base-uncased thus departed from LLaDA-8B-Base and iLLaDA-8B-Base in both respects.
One possible reason is that it was trained with a single mask rate of 15\%~\citep{bert}, so that computing $\log P_\omega$ by unmasking one token at a time asks it for conditional probabilities at mask rates it never saw in training~\citep{taguchi2026}.

\subsection{Word overlap between sentences}
\label{sec:res-ov}

% para: res.ov
% claim: C24 @72ad84ef
A language model might favour the arrangements in which consecutive sentences are adjacent simply because consecutive sentences of a causal text share words (Section~\ref{sec:contrasts}); this section asks whether the consecutive-pair contrast is more than such word overlap.
It is, except on the ChatGPT corpus.
The overlap contrast had the same shape as the consecutive-pair contrast: consecutive sentences of a causal text shared more words than the other pairs, with a mean of \V{ov.c.all} over the causal texts against \V{ov.n.all} over the non-causal texts (exploratory; Table~\ref{tab:ov}).
The overlap contrast alone separated the written texts with an AUC of \V{ov.auc.all}, but its strength depended strongly on the corpus group and on the generating large language model: the AUC was \V{ov.auc.chatgpt} on the ChatGPT corpus, whose causal texts repeated words between consecutive sentences far more than those of the other corpora (mean \V{ov.c.chatgpt}, against between \V{ov.c.gen.min} and \V{ov.c.gen.max} for the other generating large language models), \V{ov.auc.gen.claude} for the written texts generated by Claude, and \V{ov.auc.gen.GPT54} for GPT54.
The stemmed words gave nearly the same results: the AUC of the overlap contrast was \V{ov.stem.auc.all} over all the written texts and \V{ov.stem.auc.chatgpt} on the ChatGPT corpus, and the AUCs changed by at most \V{ov.stem.maxdiff} for the overlap contrast and \V{vl.stem.maxdiff} for the contrasts of the language models with the overlap contrast regressed out.

% para: tab.ov
% claim: C24 @72ad84ef, C25 @7532129e
\begin{table}[t]
\centering
\caption{The AUC of the overlap contrast and of $\kappa(\bm{m})$, and that of $\kappa(\bm{m})$ with the overlap contrast regressed out (Section~\ref{sec:stats}), for all the written texts, each corpus group and each generating large language model.}
\label{tab:ov}
\small
\setlength{\tabcolsep}{3pt}
\begin{tabular}{lccccc}
\hline
 & overlap & \multicolumn{2}{c}{$\kappa(\bm{m})$} & \multicolumn{2}{c}{$\kappa(\bm{m})$, overlap regressed out} \\
 & contrast & LLaDA-8B-Base & iLLaDA-8B-Base & LLaDA-8B-Base & iLLaDA-8B-Base \\
\hline
all written texts & \V{ov.tab.all.auc} & \V{vl.tab.all.llada.lm} & \V{vl.tab.all.illada.lm} & \V{vl.tab.all.llada.rem} & \V{vl.tab.all.illada.rem} \\
corpora of \citet{sagawa2026} & \V{ov.tab.sagawa.auc} & \V{vl.tab.sagawa.llada.lm} & \V{vl.tab.sagawa.illada.lm} & \V{vl.tab.sagawa.llada.rem} & \V{vl.tab.sagawa.illada.rem} \\
Claude--Gemini corpus & \V{ov.tab.ours.auc} & \V{vl.tab.ours.llada.lm} & \V{vl.tab.ours.illada.lm} & \V{vl.tab.ours.llada.rem} & \V{vl.tab.ours.illada.rem} \\
ChatGPT corpus & \V{ov.tab.chatgpt.auc} & \V{vl.tab.chatgpt.llada.lm} & \V{vl.tab.chatgpt.illada.lm} & \V{vl.tab.chatgpt.llada.rem} & \V{vl.tab.chatgpt.illada.rem} \\
\multicolumn{6}{l}{generating large language model} \\
\quad Fable5 & \V{ov.tab.Fable5.auc} & \V{vl.tab.Fable5.llada.lm} & \V{vl.tab.Fable5.illada.lm} & \V{vl.tab.Fable5.llada.rem} & \V{vl.tab.Fable5.illada.rem} \\
\quad GPT54 & \V{ov.tab.GPT54.auc} & \V{vl.tab.GPT54.llada.lm} & \V{vl.tab.GPT54.illada.lm} & \V{vl.tab.GPT54.llada.rem} & \V{vl.tab.GPT54.illada.rem} \\
\quad GPT56 & \V{ov.tab.GPT56.auc} & \V{vl.tab.GPT56.llada.lm} & \V{vl.tab.GPT56.illada.lm} & \V{vl.tab.GPT56.llada.rem} & \V{vl.tab.GPT56.illada.rem} \\
\quad Gemini31 & \V{ov.tab.Gemini31.auc} & \V{vl.tab.Gemini31.llada.lm} & \V{vl.tab.Gemini31.illada.lm} & \V{vl.tab.Gemini31.llada.rem} & \V{vl.tab.Gemini31.illada.rem} \\
\quad Opus46 & \V{ov.tab.Opus46.auc} & \V{vl.tab.Opus46.llada.lm} & \V{vl.tab.Opus46.illada.lm} & \V{vl.tab.Opus46.llada.rem} & \V{vl.tab.Opus46.illada.rem} \\
\quad Claude & \V{ov.tab.claude.auc} & \V{vl.tab.claude.llada.lm} & \V{vl.tab.claude.illada.lm} & \V{vl.tab.claude.llada.rem} & \V{vl.tab.claude.illada.rem} \\
\quad Gemini & \V{ov.tab.gemini.auc} & \V{vl.tab.gemini.llada.lm} & \V{vl.tab.gemini.illada.lm} & \V{vl.tab.gemini.llada.rem} & \V{vl.tab.gemini.illada.rem} \\
\hline
\end{tabular}
\end{table}

% para: res.ov.lm
% claim: C25 @7532129e, C26 @421665b0, C28 @ccf52f8b
The consecutive-pair contrast of the language models was not a measure of word overlap (exploratory).
Within the causal texts and within the non-causal texts, $\kappa(\bm{m})$ and the overlap contrast were hardly correlated, with correlation coefficients at most \V{vl.cor.absmax} in size for LLaDA-8B-Base and iLLaDA-8B-Base.
With the overlap contrast regressed out, $\kappa(\bm{m})$ still separated the written texts, with an AUC of \V{vl.removed.llada} and \V{vl.removed.illada}, and in the logistic regression with both contrasts the $z$-value of $\zeta_h$ was \V{vl.z_lm.llada} and \V{vl.z_lm.illada}, against \V{vl.z_overlap.llada} and \V{vl.z_overlap.illada} for $\zeta_{\mathrm{ov}}$.
For the autoregressive models, the correlation coefficients were between \V{vl.ar.cor.min} and \V{vl.ar.cor.max}, the AUC of $\kappa(\bm{\ell})$ with the overlap contrast regressed out was between \V{vl.ar.removed.min} and \V{vl.ar.removed.max}, and the $z$-value of $\zeta_h$ was between \V{vl.ar.z_lm.min} and \V{vl.ar.z_lm.max}.
For GPT54, Gemini31 and Gemini, where the overlap contrast hardly separated the written texts, $\kappa(\bm{m})$ still did, with an AUC between \V{vl.weak.min} and \V{vl.weak.max}, and so did $\kappa(\bm{\ell})$ of the autoregressive models, with an AUC between \V{vl.ar.weak.min} and \V{vl.ar.weak.max}.
The cyclic contrast was not explained by the overlap either: with the overlap contrast regressed out, its AUC was \V{vl.cyc.removed.llada} and \V{vl.cyc.removed.illada} for $\bm{m}$ and between \V{vl.ar.cyc.removed.min} and \V{vl.ar.cyc.removed.max} for $\bm{\ell}$ of the autoregressive models.

% para: res.ov.chatgpt
% claim: C27 @10054567
On the ChatGPT corpus, where the overlap contrast separated the written texts almost perfectly, the language models added little (exploratory).
With the overlap contrast regressed out, the AUC of $\kappa(\bm{m})$ was \V{vl.chatgpt.removed.llada} and \V{vl.chatgpt.removed.illada}, with $z$-values of $\zeta_h$ of \V{vl.chatgpt.z_lm.llada} and \V{vl.chatgpt.z_lm.illada}, and that of $\kappa(\bm{\ell})$ of the autoregressive models was between \V{vl.ar.chatgpt.removed.min} and \V{vl.ar.chatgpt.removed.max}, with $z$-values between \V{vl.ar.chatgpt.z_lm.min} and \V{vl.ar.chatgpt.z_lm.max}, so that the autoregressive models carried nothing beyond the overlap.

% sec_discussion.tex -- 4 議論 (paper/outline.md): C4, D1-D7.
% Every paragraph carries  % claim: <ids> @<fingerprint>  (or  % claim: -); see paper/paper_lib.R.
\section{Discussion}
\label{sec:discussion}

% para: disc.parts
% claim: D1
Every quantity made from $\bm{\Delta}_{\mathrm{block}}$ uses only the reversal-antisymmetric parts of the arrangement profiles, be it the block-level entropy production $L\,\Delta_{\mathrm{block}}(\mathrm{ABCD})$ of \citet{sagawa2026}, the 24 values of $\bm{\Delta}_{\mathrm{block}}$ or their cyclic contrast: $\bm{\ell}^{\mathrm{a}}$ for the autoregressive models, and $\bm{m}^{\mathrm{a}}$ and $\bm{\sigma}^{\mathrm{a}}$ for the masked language models, which $\bm{\Delta}_{\mathrm{block}}$ contains only in the combination $2\bm{m}^{\mathrm{a}} + \bm{\sigma}^{\mathrm{a}}$ (Table~\ref{tab:parts}).
Two of the effects that separated causal texts from non-causal texts lie in the reversal-symmetric parts instead: the adjacency of consecutive sentences, measured by the consecutive-pair contrast of $\bm{m}$ and $\bm{\ell}$ (Sections~\ref{sec:res-m-adj} and \ref{sec:res-ar-adj}), and the splitting of sentences B, C and D by sentence A, measured by the ends-minus-middle effect of sentence A in $\bm{\sigma}$ (Section~\ref{sec:res-sigma-split}).
The weights of both contrasts are unchanged by reversal (Section~\ref{sec:contrasts}), so that both contrasts are zero on every $\bm{\Delta}_\omega$; whatever the model, neither effect can appear in $\bm{\Delta}_{\mathrm{block}}$.

% para: disc.frenesy
% claim: C4
In stochastic thermodynamics, the path-space action, the negative logarithm of the probability of a path relative to its probability under a reference process, splits into a part that changes sign under time reversal and a part that does not, and the part that does not is the frenesy~\citep{maes2020}.
In the framework of \citet{sagawa2026}, the reversal of the arrangement plays the role of time reversal, and the block-level entropy production uses only the part that changes sign, $\bm{\ell}^{\mathrm{a}}$.
The reversal-symmetric part $\bm{\ell}^{\mathrm{s}}$ thus corresponds to the frenesy.
The correspondence does not go beyond this split: an arrangement profile has no reference process, and we claim no relation of stochastic thermodynamics, such as a fluctuation theorem, for either part.

% para: disc.sep
% claim: D2
Within the reversal-antisymmetric part, the separation by $\bm{\Delta}_{\mathrm{block}}$ lay more in $V_{(2,1,1)}$ than in $V_{(3,1)}$, and for every model except bert-base-uncased the cyclic contrast alone separated the written texts about as well as the LDA on $V_{(2,1,1)}$ (Tables~\ref{tab:cyclic} and \ref{tab:iso-delta}); the first-order coefficient $c_{11}$ of $\bm{m}^{\mathrm{a}}$ also separated them (Section~\ref{sec:res-dirs-c11}).
The reversal-symmetric parts, which the entropy production does not use, separated them too.
The 11-dimensional parts of $\bm{m}$ and $\bm{\ell}$ did so with a cross-validated AUC somewhat below but close to that of the reversal-antisymmetric parts, and across corpus groups (Sections~\ref{sec:res-m-ho} and \ref{sec:res-ar-ho}); for $\bm{\sigma}$, only the 11-dimensional part separated them both when fitted to the corpora of \citet{sagawa2026} and evaluated on the Claude–Gemini corpus and the other way round, for all three masked language models (Table~\ref{tab:holdout}).
The causal texts thus differ from the non-causal texts in the adjacency of their sentences in both parts: as directed adjacency in the reversal-antisymmetric part (the cyclic contrast) and as undirected adjacency of the consecutive pairs in the reversal-symmetric part (the consecutive-pair contrast).
Separating causal texts from non-causal texts is therefore not specific to the part of the arrangement profile that the entropy production uses, in line with the conclusion of \citet{taguchi2026}.

% para: disc.split
% claim: D7
The ends-minus-middle effect of sentence A is an effect of splitting sentences B, C and D rather than an effect of the place of sentence A.
On the recomputed values, the tokens of the other sentences contributed more to the log-probability per token when B, C and D stayed together, in each of the three masked language models, for both unmasking orders and for the causal and the non-causal texts alike (Table~\ref{tab:tok}).
What separated the causal texts was a smaller difference on top of this: for LLaDA-8B-Base and iLLaDA-8B-Base, splitting B, C and D cost the causal texts more than the non-causal texts only under right-to-left unmasking (Section~\ref{sec:res-sigma-split}).
Why this happens only under right-to-left unmasking is not known (Section~\ref{sec:limitations}).

% para: disc.ov
% claim: D4, D5
The consecutive-pair contrast of the language models is not explained by word overlap: within the causal texts and within the non-causal texts it was hardly correlated with the overlap contrast, it still separated the written texts with the overlap contrast regressed out, and it separated them for the generating large language models whose texts the overlap contrast hardly separated (Section~\ref{sec:res-ov}).
The ChatGPT corpus shows, however, that word overlap alone, without any language model, can separate causal texts from non-causal texts almost perfectly (Table~\ref{tab:ov}).
A quantity proposed to separate causal texts from non-causal texts should therefore be shown together with such a control that uses no language model.
The word overlap counts only words with the same spelling; paraphrases and closeness in meaning were not examined (Section~\ref{sec:limitations}).

% para: disc.tok
% claim: D6
The midrank of the written arrangement, the quantity of \citet{taguchi2026}, depended on the tokenization setting: on the non-causal texts its median was far from $1/2$ in setting 2A, whereas the AUC of the cyclic contrast hardly changed between settings 1, 2A and 2B (Section~\ref{sec:res-cyclic}).
A possible reason is that the cyclic contrast is a difference between eight arrangements and does not rest on the value at the written arrangement alone.

% para: disc.prior
% claim: D3 @6916df0e
% src: R/pca24_identities.R mixed_shuffles @13edf562
Earlier uses of rearranged sentences compare the written text with one other arrangement of its sentences.
The shuffle test asks whether a model scores the written text above the same sentences in a random arrangement~\citep{barzilay2008}, and with a language model the scores are the log-probabilities of the two token sequences~\citep{laban2021}.
The Continuous Structure Rate is the increase in perplexity under one random arrangement relative to the perplexity of the written text~\citep{cedro2026}, and features based on the perplexity of a text and of one random arrangement of its sentences have been used to detect machine-generated text~\citep{lacava2026}.
The shuffle test and the Continuous Structure Rate depend on the arrangement profile only through a difference $f(\mathrm{ABCD}) - f(\pi)$ for one arrangement $\pi$.
For every one of the \V{id.shuffle.mixed} arrangements $\pi$ other than ABCD, the weight of this difference has both a first-order component and a second-order component, so that the difference mixes the effect of which sentence comes at which place with the effects of pairs of sentences, among them their adjacency.
The rank of the written arrangement among all arrangements~\citep{barzilay2004} and the midrank of \citet{taguchi2026} use all 24 values but reduce them to the rank of one value.
Decomposing the whole arrangement profile separates these effects from each other, and the reversal-symmetric part from the reversal-antisymmetric part.

% sec_limitations.tex -- 5 限界 (paper/outline.md): L1-L4, L6, L7 (L5 is not stated: the agreement is in Section 2.2).
% Every paragraph carries  % claim: <ids> @<fingerprint>  (or  % claim: -); see paper/paper_lib.R.
\section{Limitations}
\label{sec:limitations}

% para: lim.scope
% claim: L1, L2
The analysis uses every arrangement of the sentences, and so it was carried out only for written texts of four sentences: a written text of $n$ sentences has $n!$ arrangements, and the computation grows quickly with $n$.
All the written texts were generated by large language models, and whether written texts by people show the same regularities is not known.

% para: lim.explore
% claim: L3
Three of the findings come from exploratory analyses and need to be confirmed on new written texts: the cyclic contrast, the splitting of sentences B, C and D by sentence A, measured by the ends-minus-middle effect of sentence A, and the choice of the coefficients $c_{11}$ and $c_{22}$.
The consecutive-pair contrast and the LDA on the parts of $\bm{m}$ and $\bm{\ell}$ were specified before the results were seen (Section~\ref{sec:stats}), and no $p$-value was corrected for multiple comparisons.

% para: lim.mech
% claim: L4, L6
Two observations remain without an explanation.
For LLaDA-8B-Base and iLLaDA-8B-Base, splitting sentences B, C and D cost the causal texts more than the non-causal texts only under right-to-left unmasking, and why this is so is not known (Section~\ref{sec:discussion}).
The model bert-base-uncased departed from these two models both in the parts of $\bm{m}$ that concern the order of the sentences and in the effect of A splitting B, C and D (Section~\ref{sec:res-bert}), and whether its training with a single mask rate of 15\% accounts for this is not known.

% para: lim.overlap
% claim: L7
The control by word overlap counts only words with the same spelling, as word forms or as stemmed words; paraphrases and closeness in meaning between sentences were not examined.

% sec_conclusions.tex -- 6 結論 (paper/outline.md): summarizes C1, C2, D1-D5; no new claim.
% Every paragraph carries  % claim: <ids> @<fingerprint>  (or  % claim: -); see paper/paper_lib.R.
\section{Conclusions}
\label{sec:conclusions}

% para: concl
% claim: C1 @238770ac, C2 @031b1767, D1, D2, D3 @6916df0e, D4, D5
We treated the log-probabilities per token of all 24 arrangements of the four sentences of a written text as one arrangement profile, and the 48 values of a masked language model split exactly into four parts of \V{id.dim} dimensions each, $\bm{m}^{\mathrm{s}}$, $\bm{m}^{\mathrm{a}}$, $\bm{\sigma}^{\mathrm{s}}$ and $\bm{\sigma}^{\mathrm{a}}$, by the exchange of the unmasking order and by reversal.
Every quantity made from $\bm{\Delta}_{\mathrm{block}}$, the block-level entropy production included, uses only the reversal-antisymmetric parts.
Causal texts differed from non-causal texts by directed adjacency in the reversal-antisymmetric parts (the cyclic contrast), and by undirected adjacency of consecutive sentences and by the splitting of sentences B, C and D by sentence A in the reversal-symmetric parts, which separated them nearly as well.
Separating causal texts from non-causal texts is therefore not specific to the part of the arrangement profile that the entropy production uses.
A comparison of the written arrangement with a single other arrangement mixes the effect of which sentence comes at which place with the effects of pairs of sentences, and decomposing the whole arrangement profile separates them.
The consecutive-pair contrast was not explained by word overlap, but word overlap alone separated the causal and the non-causal texts of the ChatGPT corpus almost perfectly, so that a quantity proposed to separate causal texts from non-causal texts should be shown together with a control that uses no language model.

% sec_backmatter.tex -- the sections after the conclusions (paper/outline.md): author contributions (the same
% text as the earlier papers of Taguchi and Turki), acknowledgements with the
% use of AI, funding, conflict of interest, and the availability of data, scripts and code.
% No claim; every paragraph is  % claim: -.

\section*{Author contributions}

% para: back.contrib
% claim: -
Y.-H.T. planned the study and performed the analyses.
Y.-H.T. and T.T. evaluated the results and wrote and reviewed the manuscript.
Conceptualization, data curation, and analysis were performed by Y.-H.T.
All the authors have read and agreed to the published version of the manuscript.

\section*{Acknowledgements}

% para: back.ack
% claim: -
Computation time was provided by the SuperComputer System, Institute for Chemical Research, Kyoto University.

% para: back.ai
% claim: -
During the preparation of this manuscript, the authors used Claude Opus 5.5 (Anthropic) to support the drafting and revision of the English text.
The authors also used Claude Opus 5.5 to support the writing of the analysis and verification scripts.
The authors designed the study and fixed every claim and every term of the paper.
The AI-assisted outputs are the English text of every section and the analysis and verification scripts.
The authors reviewed, validated and critically assessed all AI-assisted outputs, including every sentence, every number and every script.
The authors validated the scripts by running them, together with the self-tests and the checks of the repository (Data, scripts, code, and supplementary information availability).
The authors take full responsibility for the content of the manuscript.
Section~\ref{sec:texts} describes the large language models that generated the written texts and those that judged them.

\section*{Funding}

% para: back.fund
% claim: -
No funding agency supported the research of this paper.

\section*{Conflict of interest disclosure}

% para: back.coi
% claim: -
The authors declare no competing interests.

\section*{Data, scripts, code, and supplementary information availability}

% para: back.data
% claim: -
The code that produces every number of this paper, the values computed for this paper and the output files of every analysis, including the pre-specified analyses that Section~\ref{sec:results} does not discuss, are available at \url{https://github.com/tagtag/arrangement-profiles}.
The releases of the repository are archived on Zenodo under the DOI \url{https://doi.org/10.5281/zenodo.25272552}, which covers all released versions.
The line at the foot of each page gives the commit from which this version of the paper was built.
The Claude--Gemini corpus, the ChatGPT corpus and the values of \citet{taguchi2026} that this paper uses are archived on Zenodo with the DOI \url{https://doi.org/10.5281/zenodo.24975472}.
The corpora of \citet{sagawa2026} are available from \url{https://github.com/taksagawa/Paper2026}.

\appendix
% sec_appendix.tex -- appendices (paper/outline.md, 付録 A).
\section{Function words}
\label{app:fw}

% para: app.fw
% claim: -
% src: R/pca24_overlap.R - @921c5b5a
The following words were excluded from the words of a sentence in computing the word overlap (Section~\ref{sec:contrasts}): a, about, above, across, after, again, against, all, along, also, am, among, an, and, another, any, are, around, as, at, be, because, been, before, behind, being, below, beneath, beside, between, beyond, both, but, by, can, could, did, do, does, down, during, each, every, few, for, from, had, has, have, he, her, here, hers, him, his, if, in, inside, into, is, it, its, itself, just, many, may, might, more, most, much, must, near, no, nor, not, of, off, on, one, only, onto, or, other, out, outside, over, past, shall, she, should, so, some, such, than, that, the, their, theirs, them, then, there, these, they, this, those, though, through, throughout, to, toward, towards, under, until, up, upon, very, was, were, what, when, whereas, which, while, who, whom, whose, will, with, within, without, would, yet.

\bibliography{refs}
\bibliographystyle{tmlr}
\end{document}